\pdfoutput=1
\documentclass[10pt,twocolumn,letterpaper]{article}
\usepackage{preprint}

\usepackage{amsmath, amssymb, amsthm}
\usepackage{bm}
\newtheorem*{theorem}{Theorem}       %
\newtheorem*{proposition}{Proposition}
\newtheorem{lemma}{Lemma}
\newtheorem{sproposition}{Proposition}

\newtheorem*{mainthm}{Theorem of the main paper}
\newtheorem*{mainprop}{Proposition of the main paper}

\usepackage{graphicx}
\usepackage{booktabs}
\usepackage{multirow}
\newcommand{\blockrule}{\specialrule{\lightrulewidth}{2pt}{1.2pt}\specialrule{\lightrulewidth}{0pt}{2pt}}
\newcommand{\titlerule}{\specialrule{\cmidrulewidth}{1pt}{2pt}}
\newcommand{\startrule}{\specialrule{0.2pt}{-0.1pt}{1.0pt}}%
\usepackage{caption}
\usepackage{cuted}      %
\usepackage{algorithm}
\usepackage{algpseudocode}
\renewcommand{\topfraction}{0.92}\renewcommand{\bottomfraction}{0.6}\renewcommand{\textfraction}{0.06}
\renewcommand{\floatpagefraction}{0.85}\renewcommand{\dbltopfraction}{0.92}\renewcommand{\dblfloatpagefraction}{0.85}
\usepackage{xcolor}
\usepackage{xspace}
\usepackage{url}
\usepackage{enumitem}
\setlist[itemize]{leftmargin=1.2em, itemsep=1pt, topsep=2pt, parsep=0pt}

\usepackage{tikz}
\usetikzlibrary{arrows.meta,shapes.geometric,shapes.symbols,positioning,calc,decorations.pathreplacing}
\definecolor{fdblue}{HTML}{2A78D6}%
\definecolor{fdorange}{HTML}{EB6834}%
\definecolor{fdaqua}{HTML}{1BAF7A}
\definecolor{fdink}{HTML}{52514E}
\tikzset{
  fd/box/.style={draw=fdink, rounded corners=2pt, fill=white, align=center, font=\scriptsize, inner sep=2.5pt,
    minimum height=0.62cm},
  fd/arr/.style={-{Stealth[length=4pt]}, draw=fdink, line width=0.6pt},
  fd/net/.style={draw=fdink, fill=fdink!8, trapezium, trapezium angle=72, shape border rotate=270, minimum width=0.95cm,
    minimum height=0.55cm, font=\scriptsize, inner sep=1pt},
  fd/lab/.style={font=\scriptsize\itshape, text=fdink},
  fd/title/.style={font=\footnotesize\bfseries, anchor=north west, inner sep=0pt},
}
\newcommand{\fdperson}[2]{%
  \fill[#2] (#1) ++(0,0.07) circle (0.075);
  \fill[#2] (#1) ++(-0.13,-0.14) arc[start angle=180, end angle=0, radius=0.13] -- cycle;}

\makeatletter
\def\input@path{{./}{./sec/}{./fig/}{./table/}}
\makeatother
\graphicspath{{./fig/images/}}

\newcommand{\method}{FaceDiP\xspace}

\definecolor{linkblue}{rgb}{0.21,0.49,0.74}
\usepackage[pagebackref,breaklinks,colorlinks,allcolors=linkblue]{hyperref}
\usepackage[capitalize]{cleveref}
\crefname{section}{Sec.}{Secs.}
\Crefname{section}{Section}{Sections}
\crefname{table}{Table}{Tables}
\Crefname{table}{Table}{Tables}
\crefname{figure}{Fig.}{Figs.}
\Crefname{figure}{Figure}{Figures}
\crefname{equation}{Eq.}{Eqs.}
\crefname{sproposition}{Proposition}{Propositions}

\DeclareRobustCommand{\maintab}[1]{Tab.~\ref{#1} of the main paper}

\DeclareRobustCommand{\mainfig}[1]{Fig.~\ref{#1} of the main paper}

\makeatletter
\newcommand{\supplementarymaterial}{%
  \twocolumn[{\centering\Large\bfseries Supplementary Material for\\ FaceDiP: Identity-Level Differential Privacy
    for \\ Massive Scale Open-Set Face Recognition\par\vspace{2em}}]%
  \setcounter{section}{0}\setcounter{equation}{0}\setcounter{figure}{0}\setcounter{table}{0}\setcounter{lemma}{0}%
  \renewcommand{\thesection}{S\arabic{section}}%
  \renewcommand{\theequation}{S\arabic{equation}}%
  \renewcommand{\thefigure}{S\arabic{figure}}%
  \renewcommand{\thetable}{S\arabic{table}}%
  \renewcommand{\thelemma}{S\arabic{lemma}}%
  \def\theHsection{S\arabic{section}}%
  \def\theHequation{S\arabic{equation}}%
  \def\theHfigure{S\arabic{figure}}%
  \def\theHtable{S\arabic{table}}%
  \def\theHlemma{S\arabic{lemma}}%
  \renewenvironment{proposition}{\begin{sproposition}}{\end{sproposition}}%
  \crefname{section}{Section}{Sections}%
  \renewcommand{\topfraction}{0.99}\renewcommand{\bottomfraction}{0.99}%
  \setcounter{topnumber}{99}\setcounter{totalnumber}{99}%
  \renewcommand{\dbltopfraction}{0.72}\renewcommand{\dblfloatpagefraction}{0.72}%
  \renewcommand{\floatpagefraction}{0.72}\renewcommand{\textfraction}{0.1}\setcounter{dbltopnumber}{3}%
  \setlength{\@dblfptop}{0pt}\setlength{\@dblfpsep}{2.4em}\setlength{\@dblfpbot}{0pt plus 1fil}%
  \setlength{\@fptop}{0pt}\setlength{\@fpsep}{2.4em}\setlength{\@fpbot}{0pt plus 1fil}%
}
\newcommand{\sectiontopfloat}[1]{\twocolumn[{\renewenvironment{table*}[1][]{\def\@captype{table}}{\par}\renewenvironment{figure*}[1][]{\def\@captype{figure}}{\par}#1\vspace{1.2em}}]}
\newcommand{\clearpagefloats}{\clearpage\global\@colroom\@colht\global\vsize\@colroom}
\makeatother

\title{FaceDiP: Identity-Level Differential Privacy for \\ Massive Scale Open-Set Face Recognition}
\author{\"{U}nsal \"{O}zt\"{u}rk$^{1,}$\thanks{Corresponding author.} \qquad Hatef Otroshi Shahreza$^{1}$ \qquad
S\'ebastien Marcel$^{1,2}$\\
$^{1}$Idiap Research Institute, Martigny, Switzerland\\
$^{2}$University of Lausanne (UNIL), Switzerland\\
{\tt\small \{unsal.ozturk,hatef.otroshi,sebastien.marcel\}@idiap.ch}}

\begin{document}
\maketitle

\begin{abstract}
Face recognition (FR) models are trained on millions of images, which creates potential privacy risks for the people in the training data. Differential privacy (DP) limits how much any single entry of the training data can change the trained model, up to a privacy budget $(\varepsilon, \delta)$. We propose \method, which pretrains an FR backbone on synthetic identities and then fine-tunes this backbone under DP on real identities by forming groups of identities with a public hash and clipping the gradients per group, with a person and all of their images as the unit of privacy accounting. Unlike regular FR training, \method computes margin losses over ad-hoc prototypes estimated from the images of each training step, instead of storing class centers. We pretrain \method on eight synthetic datasets and fine-tune on WebFace42M, to our knowledge the largest FR training under an identity-level DP guarantee. \method raises the true match rate of its pretrained backbone to 90.31\% at a false match rate of $10^{-4}$ on IJB-C at $\varepsilon{=}8$, with an accuracy of 99.37\% on LFW. At equal budget and compute, \method exceeds the best of six prior methods by 3.32\% at this false match rate on IJB-C.
We will release source code.
\end{abstract}

\section{Introduction}
\label{sec:intro}
\begin{figure}[t]
  \centering
  \resizebox{\linewidth}{!}{%
  \begin{tikzpicture}[x=1cm, y=1cm]
    \fill[fdink!6, rounded corners=4pt] (0,0) rectangle (3.9,3.3);
    \node[fd/title] at (0.12,3.18) {Standard training};
    \foreach \c in {0,1,2} {
      \draw[fdink!60, rounded corners=1.5pt] (0.25+1.2*\c,2.05) rectangle ++(1.05,0.8);
      \foreach \j in {0,1,2} { \fdperson{0.45+1.2*\c+0.33*\j, 2.42}{fdink!55} }
    }
    \node[fd/lab] at (1.95,1.85) {real people, several photos each};
    \node[fd/net] (netL) at (1.0,1.15) {$f_\theta$};
    \node[fd/box] (headL) at (2.75,1.15) {one class center\\[-1pt]per person};
    \draw[fd/arr] (1.95,1.7) -- (netL);
    \draw[fd/arr] (netL) -- (headL);
    \node[fd/lab, text=fdorange, align=center] at (1.95,0.4) {stores each person\\[-1pt]no guarantee};
    \fill[fdblue!7, rounded corners=4pt] (4.15,0) rectangle (8.75,3.3);
    \node[fd/title] at (4.27,3.18) {\method};
    \node[inner sep=0pt] at (4.7, 2.5) {\includegraphics[width=0.46cm]{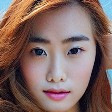}};
    \node[inner sep=0pt] at (5.2, 2.5) {\includegraphics[width=0.46cm]{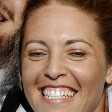}};
    \node[inner sep=0pt] at (5.7, 2.5) {\includegraphics[width=0.46cm]{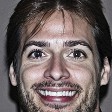}};
    \node[fd/lab, align=center] at (5.2,1.92) {synthetic identities\\[-1pt](no real person)};
    \node[fd/net] (netR0) at (5.2,1.2) {$f_{\theta_0}$};
    \node[fd/lab] [align=center] at (5.2,0.44) {synthetic\\[-1pt]pretraining};
    \fill[fdorange!10, rounded corners=3pt] (6.25,0.12) rectangle (8.7,3.03);
    \draw[fdorange, dashed, rounded corners=3pt, line width=0.5pt] (6.25,0.12) rectangle (8.7,3.03);
    \node[font=\scriptsize\bfseries, text=fdorange, anchor=north] at (7.55,2.97) {private fine-tuning};
    \foreach \c in {0,1,2} {
      \draw[fdorange!80, rounded corners=1.5pt] (6.55+0.68*\c,2.0) rectangle ++(0.58,0.58);
      \foreach \j in {0,1} { \fdperson{6.69+0.68*\c+0.3*\j, 2.28}{fdorange!75} }
    }
    \node[fd/lab] at (7.53,1.78) {accounting per person};
    \node[fd/net] (netR) at (7.53,1.2) {$f_\theta$};
    \node[fd/lab, align=center] at (7.53,0.48) {clipping and noise\\[-1pt]$(\varepsilon,\delta)$-DP per person};
    \draw[fd/arr] (netR0) -- (netR);
  \end{tikzpicture}}\\[2pt]
  \includegraphics[width=\linewidth]{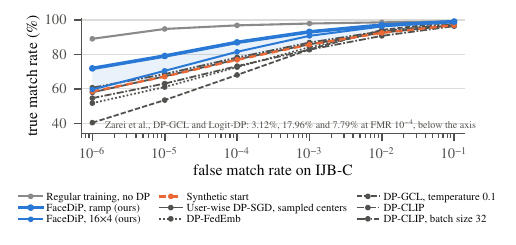}
  \caption{\textbf{\method at a glance.} Top, the information that each method stores about a person. Bottom, the true match rate
  against the false match rate on IJB-C, with the private models fine-tuned from the same synthetic start at $\varepsilon{=}8$. The models are those of \cref{tab:main} and, for \method with the ramp, of \cref{tab:starts}.}
  \label{fig:teaser}
\end{figure}

Face recognition (FR) is an open-set problem~\cite{liu2017sphereface}, in which a model compares the faces of people outside the training set. Accurate models are trained on web-scraped images of millions of identities~\cite{zhu2021webface260m}, typically without the consent of the people shown~\cite{birhane2021large}. An attacker with access to the trained model can test whether the images of a person were used for training, with an accuracy above chance~\cite{ozturk2026quantifying, dealcala2025data, dealcala2024comprehensive}. Such attacks raise several privacy concerns, and the protection of the identities in the training set must therefore be ensured while training FR models.

Differential privacy (DP)~\cite{dwork2006calibrating, dwork2014algorithmic} makes this protection a formal guarantee. DP is defined over pairs of \textit{neighboring} training sets that differ by the addition or removal of one entry, which we call the unit of privacy accounting. Under an $(\varepsilon,\delta)$-DP training algorithm, every membership inference attack on the trained model has a true positive rate of at most $e^{\varepsilon}$ times the false positive rate plus $\delta$~\cite{balle2020hypothesis}. This bound holds for every attack, including attacks unknown at training time~\cite{dwork2014algorithmic}, and therefore a model with DP guarantees does not need a defense against the attacks that appear after its release. This makes DP guarantees desirable for FR models due to privacy concerns in their training data. %

One mechanism to train deep neural networks with DP guarantees is DP-SGD~\cite{abadi2016deep}. DP-SGD clips the norm of each per-sample gradient to a clipping bound, which limits the sensitivity of the summed gradient to the addition or removal of one sample. Furthermore, Rényi DP~\cite{mironov2017renyi, mironov2019renyi} accounts the privacy loss over the steps and converts this loss into $(\varepsilon,\delta)$-DP for the training run~\cite{balle2020hypothesis}. Full training with DP-SGD is shown to be less accurate than DP training on features obtained without the private data~\cite{tramer2021differentially}. Therefore, the common practice is to pretrain a model on public data without DP and then fine-tune the pretrained model with DP-SGD on the private data~\cite{de2022unlocking, mehta2022large, kurakin2022toward}. Such a model has a DP guarantee only for the data it was fine-tuned on, but has higher performance~\cite{tramer2024position}. We therefore pretrain on synthetic identities, so that the data without a guarantee do not contain a real person and the pretrained model leaks no more about a person than the synthetic data do.

DP-SGD is usually applied per image, which protects a single training image. A person appears in many images of an FR training set, and a per-image guarantee becomes weaker with every additional image of the same person~\cite{dwork2014algorithmic}. In FR, we want to protect a person together with all of their images~\cite{chen2023faceauditor, zarei2025privacy}. We therefore need a guarantee that holds per identity, which we refer to as identity-level DP~\cite{mcmahan2018learning, levy2021learning}. Our goal in this paper is to train accurate FR models under identity-level DP.

Prior FR methods under DP~\cite{zarei2025privacy, xu2023learning} fine-tune models pretrained on ImageNet, on fewer than 100k identities. Zarei~\etal~\cite{zarei2025privacy} account the privacy loss per image of 28k real identities and report an LFW accuracy of 91.9\% at $\varepsilon{=}8$, against 99.65\% without DP. DP-FedEmb~\cite{xu2023learning} accounts the privacy loss per identity on synthetic faces only, and the only face budget that DP-FedEmb reports without extrapolation is $\varepsilon{=}24.86$, which can be considered a weak DP guarantee. No prior method gives an FR model an identity-level guarantee on real identities at a budget $\varepsilon \leq 8$ with a reasonable performance, and none has been shown to scale to datasets with more than a million identities~\cite{zhu2023webface260m}.

To fill this gap in the literature, we propose \method (\cref{fig:teaser}), which fine-tunes an FR backbone with identity-level accounting that scales to millions of identities with consistent performance gains. Our contributions are as follows:
\begin{itemize}
\item We introduce three mechanisms for training FR models with an identity-level DP guarantee: (i) a margin loss without stored class centers, which computes the class centers from the images of each training step, (ii) groups of identities that are formed by a public hash, with one clipped gradient per group, and (iii) a schedule that ramps up the size of the groups during training at a fixed privacy budget. We prove that training with these mechanisms satisfies identity-level DP.
\item We fine-tune \method on 2M real identities from eight pretrained models, to our knowledge the largest FR training under an identity-level DP guarantee. \method achieves the state of the art under DP, with a true match rate of 90.31\% at a false match rate of $10^{-4}$ on IJB-C at $\varepsilon{=}8$. With two exceptions, the prior DP methods that we evaluate end below their pretrained model at this rate.
\end{itemize}

\section{Related work}
\label{sec:related}

\noindent\textbf{Differentially private deep learning.} Several works~\cite{de2022unlocking, mehta2022large, kurakin2022toward} fine-tune pretrained image classifiers with DP-SGD~\cite{abadi2016deep} and report that larger batches improve the tradeoff between privacy and accuracy. Li~\etal~\cite{li2022large} report the same trend for language models. McMahan~\etal~\cite{mcmahan2018learning} define user-level DP and train with one clipped update per sampled user. Amin~\etal~\cite{amin2019bounding} cap the number of samples per user and analyze the tradeoff between bias and noise. Other works~\cite{liu2020learning, levy2021learning, ghazi2023user} analyze the number of users that learning under user-level DP requires. Dwork and Roth~\cite{dwork2014algorithmic} show that a per-sample guarantee can also be converted into a per-user guarantee by group privacy, at a cost that grows with the number of samples of the user. Ganesh~\cite{ganesh2024tight} and Schuchardt~\etal~\cite{schuchardt2024unified} tighten this conversion for DP-SGD. Charles~\etal~\cite{charles2025learning} and Chua~\etal~\cite{chua2024mind} compare the two approaches in the fine-tuning of language models and find that sampling users is more accurate at small budgets. Kato~\etal~\cite{kato2024uldpfl} make the same comparison in cross-silo federated learning and report a smaller budget with per-user clipping.

Kong~\etal~\cite{kong2025differentially} and Li~\etal~\cite{li2026differentially} show that a contrastive loss with in-batch negatives couples the samples of a batch, and that the sensitivity of per-sample clipping then grows with the batch size. Kong~\etal~\cite{kong2025differentially} propose Logit-DP, which clips the gradient of every pairwise similarity. Huang~\etal~\cite{huang2023safeguarding} propose DP-CLIP, which clips one gradient per batch, and van Dijk~\etal~\cite{vandijk2022generalizing} clip one update per sub-batch of a batch. Li~\etal~\cite{li2026differentially} propose DP-GCL, which restricts the loss to random disjoint groups of each batch and clips one gradient per group. The unit of privacy accounting of DP-GCL is the positive pair. These works do not train FR models.

\noindent\textbf{Privacy in FR.} Fredrikson~\etal~\cite{fredrikson2015model} show that an attacker with query access to a face classifier can reconstruct recognizable faces of the training identities by model inversion. Chen~\etal~\cite{chen2023faceauditor} infer whether the images of a person were used to train an FR model, and report that the inference stays accurate against models trained with per-sample DP-SGD. Several works~\cite{aggarwal2021fedface, liu2022fedfr, meng2022improving} train FR models with federated learning, in which the images stay on the clients. Ji~\etal~\cite{ji2022privacy} propose DCTDP, which adds noise to the frequency features of each face image sent to the inference server. Chen~\etal~\cite{chen2026private} publish proxy images in place of a private FR training set, and Zareian Jahromi~\etal~\cite{zareianjahromi2026picture} study audits of identity-level privacy from the embeddings of generated face images. These works do not give a DP guarantee for the trained model with respect to a training identity. Zarei~\etal~\cite{zarei2025privacy} train an FR model with a variant of DP-SGD and account the privacy loss per image. Xu~\etal~\cite{xu2023learning} propose DP-FedEmb, which accounts the privacy loss per identity and trains a local head without noise for each random group of the sampled users. Both works train on fewer than 100k identities, and neither work evaluates on relevant FR benchmarks such as IJB-B and IJB-C.

\noindent\textbf{Synthetic face datasets.} To mitigate privacy concerns with web-crawled FR datasets, several papers proposed synthetic datasets. Qiu~\etal~\cite{qiu2021synface} and Bae~\etal~\cite{bae2023digiface} replace the real identities of an FR training set with synthetic identities, generated with a GAN and rendered with a graphics pipeline, respectively. Recent works~\cite{kim2023dcface, boutros2023idiff, sun2024cemiface, lin2025uiface, mi2025morphface, boutros2026idperturb, mi2026steerface, papantoniou2024arc2face, shahreza2025hyperface, wu2025vec2face} use diffusion models or condition the generator on face embeddings. Models trained on these datasets are still less accurate than models trained on real faces.

\noindent\textbf{Prototype and centroid losses.} Several works~\cite{liu2017sphereface, wang2018cosface, deng2019arcface, meng2021magface} propose margin-based losses, which score an embedding against a classifier head with one trainable class center per identity. An~\etal~\cite{an2022killing} sample a subset of the class centers in each step, since the memory and computation of the head grow linearly with the number of identities. Other works~\cite{du2020semisiamese, li2021dynamic, smirnov2022prototype} compute prototypes from embeddings and store the prototypes across training steps. Schroff~\etal~\cite{schroff2015facenet} score an embedding against other embeddings with a triplet loss, and Snell~\etal~\cite{snell2017prototypical} score an embedding against the mean embedding of each class. In speaker verification, several works~\cite{wan2018generalized, chung2020defence, wei2020angular} score an utterance against the speaker centroids of the batch, with the positive centroid formed without the scored utterance.

\section{Preliminaries}
\label{sec:setting}
\begin{figure*}[t]
  \centering
  \resizebox{\textwidth}{!}{%
  \begin{tikzpicture}[x=1cm, y=1cm]
    \fill[fdblue!7, rounded corners=4pt] (0,0) rectangle (3.55,5.0);
    \node[fd/title] at (0.15,4.85) {(a) Synthetic pretraining};
    \node[fd/lab, anchor=north west] at (0.15,4.5) {no access to $D$};
    \node[inner sep=0pt] at (1.0, 3.8) {\includegraphics[width=0.56cm]{fig/faces/hyperface_3_0.jpg}};
    \node[inner sep=0pt] at (1.0, 3.2) {\includegraphics[width=0.56cm]{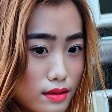}};
    \node[inner sep=0pt] at (1.6, 3.8) {\includegraphics[width=0.56cm]{fig/faces/hyperface_5_0.jpg}};
    \node[inner sep=0pt] at (1.6, 3.2) {\includegraphics[width=0.56cm]{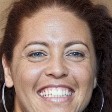}};
    \node[inner sep=0pt] at (2.2, 3.8) {\includegraphics[width=0.56cm]{fig/faces/hyperface_9_0.jpg}};
    \node[inner sep=0pt] at (2.2, 3.2) {\includegraphics[width=0.56cm]{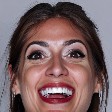}};
    \node[fd/lab] at (1.6,2.78) {synthetic identities};
    \node[fd/net] (bbA) at (1.6,2.05) {$f_{\theta}$};
    \node[fd/box] (clsA) at (1.6,1.2) {classifier head\\[-1pt]one class center per identity};
    \node[fd/box] (lossA) at (1.6,0.38) {CosFace, margin $m$, scale $s$};
    \draw[fd/arr] (1.6,2.62) -- (bbA);
    \draw[fd/arr] (bbA) -- (clsA);
    \draw[fd/arr] (clsA) -- (lossA);
    \fill[fdorange!7, rounded corners=4pt] (3.8,1.3) rectangle (13.45,5.0);
    \draw[fdorange, dashed, rounded corners=4pt, line width=0.6pt] (3.8,1.3) rectangle (13.45,5.0);
    \node[fd/title] at (3.95,4.85) {(b) Private stage: one step on hashed groups of real identities};
    \node[font=\scriptsize\bfseries, text=fdorange, anchor=north east] at (13.3,4.85) {private set $D$};
    \node[fd/box, minimum width=1.35cm, minimum height=1.15cm] (data) at (4.65,3.55) {};
    \foreach \x in {0,1,2} { \foreach \y in {0,1} {
      \fdperson{4.25+0.4*\x, 3.78-0.42*\y}{fdink!55} } }
    \node[fd/lab] at (4.7,2.72) {$N$ identities $D_i$};
    \def\sq{0.2}
    \foreach \r/\col in {0/fdblue, 1/fdorange, 2/fdaqua} {
      \foreach \k in {0,...,3} { \fill[\col!75] (6.85+0.25*\k, 4.2-0.25*\r) rectangle ++(\sq,\sq); } }
    \node[font=\scriptsize] at (7.33,3.5) {$\vdots$};
    \foreach \r in {0,1,2} {
      \foreach \k in {0,...,3} { \fill[fdink!35] (6.85+0.25*\k, 2.95-0.25*\r) rectangle ++(\sq,\sq); } }
    \node[font=\scriptsize, anchor=west] at (7.85,4.22) {group $U_{1,t}$};
    \node[font=\scriptsize, anchor=west] at (7.85,2.8) {$U_{G_t,t}$};
    \node[font=\scriptsize] at (7.1,2.2) {$\approx p$ identities, $k$ images each};
    \draw[fd/arr] (data.east) -- (6.7,3.55);
    \node[font=\scriptsize, align=center] at (6.02,4.0) {sample $B_t$\\[-1pt]rate $q$};
    \node[font=\scriptsize, align=center] at (6.02,3.12) {hash\\[-1pt]$h(i,t,\xi)$};
    \node[fd/net] (bbB) at (9.05,3.55) {$f_{\theta_{t-1}}$};
    \draw[fd/arr] (7.85,3.55) -- (bbB);
    \node[fd/box] (proto) at (10.6,3.55) {PrototypeFace\\[-1pt]loss $L_g$ (c)};
    \draw[fd/arr] (bbB) -- (proto);
    \node[fd/box] (grad) at (12.5,3.55) {group gradient\\[-1pt]$\mathbf{u}_{g,t} = \nabla_{\!\theta} L_g$};
    \draw[fd/arr] (proto) -- (grad);
    \node[fd/box] (clip) at (12.5,2.25) {clipped gradient\\[1pt]$\mathrm{clip}_C(\mathbf{u}_{g,t})$};
    \draw[fd/arr] (grad) -- (clip);
    \node[fd/box, draw=fdorange, line width=0.8pt] (noise) at (9.3,1.3)
      {$\tilde{\mathbf{u}}_t = \dfrac{1}{G}\Bigl(\sum_{g=1}^{G_t} \mathrm{clip}_C(\mathbf{u}_{g,t}) + \mathcal{N}(\mathbf{0}, (2C\sigma)^2 \mathbf{I})\Bigr)$};
    \draw[fd/arr] (clip.south) |- (noise.east);
    \node[fd/box] (update) at (6.3,0.4) {SGD with momentum\\[-1pt]$\theta_{t-1} \rightarrow \theta_t$};
    \draw[fd/arr] (noise.south) |- (update.east);
    \node[fd/lab, anchor=west, align=left] at (9.5,0.4) {budget from $q$, $\sigma$, $T$, $\delta$ only\\[-1pt]$G_t$ decreases by a public schedule};
    \draw[fd/arr, dashed] (bbA.east) -- (3.4,2.05) |- (update.west);
    \node[font=\scriptsize, anchor=south] at (4.35,0.4) {start $\theta_0$};
    \draw[fd/arr] ([xshift=-0.55cm]update.north) -- (5.75,1.86) -| (bbB.south);
    \node[font=\scriptsize, anchor=west] at (9.1,2.5) {$\theta_{t-1}$};
    \fill[fdink!4, rounded corners=4pt] (13.65,0) rectangle (17.65,5.0);
    \node[fd/title] at (13.8,4.85) {(c) PrototypeFace};
    \node[fd/lab, anchor=north west] at (13.8,4.5) {no trainable parameters};
    \node[font=\scriptsize, anchor=north west] at (13.8,4.2)
      {$\boldsymbol{\mu}_j \propto \sum_{\mathbf{x}' \in X_{j,t}} \hat{\mathbf{x}}'$};
    \begin{scope}[shift={(15.55,2.2)}]
      \draw[fdink!45, line width=0.5pt] (0,0) circle (1.35);
      \foreach \a in {48,60,72} { \fill[fdblue] (\a:1.35) circle (0.065); }
      \foreach \a in {150,162,174,186} { \fill[fdorange] (\a:1.35) circle (0.065); }
      \foreach \a in {262,274,286,298} { \fill[fdaqua] (\a:1.35) circle (0.065); }
      \node[star, star points=5, star point ratio=2.2, fill=fdblue, inner sep=0pt, minimum size=0.25cm] at (60:1.35) {};
      \node[star, star points=5, star point ratio=2.2, fill=fdorange, inner sep=0pt, minimum size=0.25cm] at (168:1.35) {};
      \node[star, star points=5, star point ratio=2.2, fill=fdaqua, inner sep=0pt, minimum size=0.25cm] at (280:1.35) {};
      \draw[fdblue, fill=white, line width=0.9pt] (96:1.35) circle (0.08);
      \node[font=\scriptsize, anchor=east] at (100:1.4) {$\hat{\mathbf{x}}$};
      \draw[fdblue, line width=0.7pt, -{Stealth[length=3.5pt]}] (96:1.27) -- (63:1.24);
      \draw[fdink, line width=0.5pt, dashed, -{Stealth[length=3.5pt]}] (96:1.27) -- (165:1.2);
      \draw[fdink, line width=0.5pt, dashed, -{Stealth[length=3.5pt]}] (96:1.27) -- (277:1.2);
      \node[font=\scriptsize, text=fdblue, anchor=west] at (45:1.45) {$\boldsymbol{\mu}_i^{(-\mathbf{x})}$};
      \node[font=\scriptsize, anchor=east] at (170:1.45) {$\boldsymbol{\mu}_{j}$};
      \node[font=\scriptsize, anchor=west] at (292:1.45) {$\boldsymbol{\mu}_{j'}$};
    \end{scope}
    \node[font=\scriptsize, anchor=west] at (13.8,0.5)
      {\tikz[baseline=-0.6ex]\draw[fdblue, line width=0.7pt, -{Stealth[length=3pt]}] (0,0) -- (0.4,0);
       $s(\hat{\mathbf{x}}^{\top}\boldsymbol{\mu}_i^{(-\mathbf{x})} - m)$};
    \node[font=\scriptsize, anchor=west] at (13.8,0.2)
      {\tikz[baseline=-0.6ex]\draw[fdink, line width=0.5pt, dashed, -{Stealth[length=3pt]}] (0,0) -- (0.4,0);
       $s\,\hat{\mathbf{x}}^{\top}\boldsymbol{\mu}_j,\ j \neq i$};
  \end{tikzpicture}}
  \caption{\textbf{Overview of \method.} (a) Pretraining on synthetic identities. (b) One step of the private stage, in
  which each block of rows is one hashed group of sampled identities and the dashed region marks the computation on the
  private set. (c) PrototypeFace on one group.}
  \label{fig:pipeline}
\end{figure*}

Models with DP guarantees are often trained in two stages~\cite{de2022unlocking, mehta2022large, kurakin2022toward}. A model is first pretrained on public data without DP, and the pretrained model is then fine-tuned with DP on the private data. This practice improves the accuracy~\cite{tramer2021differentially}, but comes at the cost of privacy leakage from the pretraining stage, which is regular training without DP~\cite{tramer2024position}.

We denote the backbone by $f_\theta$, which maps a face image $\mathbf{x}$ to a unit embedding $\hat{\mathbf{x}} \in \mathbb{R}^d$. The private training set $D$ contains $N$ identities, and $D_i$ denotes the images of identity $i$. We denote the parameters of the pretrained model by $\theta_0$ (the ``start''), and we call the fine-tuning on $D$ the private stage, which returns $\theta_T$ after $T$ steps. DP is formulated on two neighboring training sets $D$ and $D'$, which differ by one unit of privacy accounting, as a class of randomized algorithms $\mathcal{M}$ with parameters $(\varepsilon,\delta)$ such that, for every pair of neighbors and every set $S$ of parameters,
\begin{equation}
\Pr[\mathcal{M}(D) \in S] \le e^{\varepsilon} \Pr[\mathcal{M}(D') \in S] + \delta .
\label{eq:dp}
\end{equation}
The unit of privacy accounting of identity-level DP is one identity with all of its images.

DP-SGD~\cite{abadi2016deep} gives this guarantee when the sampling and the clipping are done per identity~\cite{mcmahan2018learning}. At step $t$, each identity enters the batch $B_t$ independently with probability $q$, and the parameters are updated with the noisy gradient
\begin{equation}
\tilde{\mathbf{g}}_t = \frac{1}{qN}\Big(\sum_{i \in B_t} \mathrm{clip}_C(\mathbf{g}_{i,t}) + \mathcal{N}(0, (C\sigma)^2 \mathbf{I})\Big) ,
\label{eq:dpsgd}
\end{equation}
where $\mathbf{g}_{i,t}$ is the gradient of the loss over the images of identity $i$, $\mathrm{clip}_C$ limits the norm of a gradient to $C$, and $\sigma$ is the noise multiplier. The budget $\varepsilon$ follows from $q$, $\sigma$, $T$ and $\delta$ through the R\'enyi DP accountant~\cite{mironov2017renyi, mironov2019renyi, balle2020hypothesis}. Each identity is sampled $E = qT$ times in expectation, and we call $E$ the number of epochs.

The noise of \cref{eq:dpsgd} is set for a sum that changes by at most one clipped gradient. The budget is therefore valid only if (C1) one identity changes at most one clipped gradient, and (C2) the parameters depend on $D$ only through the noisy sums. By (C2), a statistic of $D$ that is kept across steps must be updated from the noisy sum, whereas a quantity that is computed and discarded within a step does not need noise. The guarantee holds for every start that is fixed before the first access to $D$, and for everything computed from $\theta_T$.

\section{Methodology}
\label{sec:method} 
\method follows the practice of public pretraining and private fine-tuning. \method mitigates the privacy risk of the pretraining stage by pretraining the FR backbone on synthetic data, so that what is leaked is only synthetic data, which ideally do not contain real people. We then fine-tune the backbone with DP-SGD on real identities (\cref{fig:pipeline}), since models trained only on synthetic identities are less accurate than models trained on real faces. 

\subsection{Regular FR training under DP}
\label{sec:regular}
A regular FR model has batch normalization layers in the backbone and a classifier head that stores one class center per identity. However, batch normalization is not compatible with DP-SGD~\cite{de2022unlocking}, and the classifier head must be trained with noise, which lowers the accuracy~\cite{xu2023learning}. %

Batch normalization~\cite{ioffe2015batch} normalizes each image with the statistics of the batch and keeps running statistics of $D$. The batch statistics violate (C1), since the images of the other identities enter the clipped gradient of an identity, and the running statistics violate (C2). We therefore replace batch normalization in the backbone with group normalization~\cite{wu2018group} on the feature maps, as in prior work~\cite{de2022unlocking, xu2023learning}, and with layer normalization~\cite{ba2016layer} on the embedding. Both layers normalize each image with its own features.

The classifier head of the margin-based FR loss has one trainable class center $\mathbf{w}_i$ per identity $i$, which must be updated from the noisy sum by (C2). The class center of identity $i$ receives the gradient of $i$ in about $E$ steps, the steps in which $i$ is sampled, and noise in all $T = E/q$ steps.
\begin{proposition}[Class centers under identity-level DP]
Train a classifier head with one class center $\mathbf{w}_i \in \mathbb{R}^d$ per identity with the DP-SGD of \cref{eq:dpsgd} for $E$ epochs, with step sizes fixed before training and without rescaling of the noisy gradient. Let $\mathbf{a}_i$ be the part of the total change of $\mathbf{w}_i$ that comes from the clipped gradients of identity $i$, and let $\mathbf{n}_i$ be the part that comes from the noise. Then $\mathbb{E}\lVert \mathbf{a}_i \rVert \le \sigma^{-1}\sqrt{qE/d}\,\bigl(\mathbb{E}\lVert \mathbf{n}_i \rVert^2\bigr)^{1/2}$, with the expectation over the sampling of the identities and the noise.
\end{proposition}
The proof is given in Sec.~S3 of the supplementary material. By the proposition, the gradients of identity $i$ move the class center of $i$ further than the noise only if $\sigma < \sqrt{qE/d}$. This holds for any number of identities and of images per identity. The other identities do not help, since their gradients only push $\mathbf{w}_i$ away from their own embeddings. A noise multiplier below $\sqrt{qE/d}$ corresponds to a budget above $10^4$ at the sampling rate, epochs and embedding dimension of our experiments. \method instead uses a margin loss without stored class centers.

\subsection{PrototypeFace}
\label{sec:head}
We replace the classifier head with PrototypeFace, which approximates CosFace~\cite{wang2018cosface} by estimating the class centers on the fly. At step $t$ we draw $k$ images $X_{i,t}$ of each sampled identity $i$, with replacement for an identity with fewer than $k$ images. We estimate the class center of identity $i$ by the prototype $\boldsymbol{\mu}_i$, the normalized mean of the embeddings of these images. The error of this estimate decreases with increasing $k$. We discard the prototypes immediately after the step, and by (C2) we do not need to add noise to these estimates. We work around the issue presented in the proposition, as the noise is added only to the gradients related to the backbone, whose dimension does not grow with $N$.

For an image $\mathbf{x}$ of identity $i$, the positive prototype $\boldsymbol{\mu}_i^{(-\mathbf{x})}$ is the normalized mean of the embeddings of the other $k-1$ images of $X_{i,t}$, which requires $k \ge 2$. We leave the scored image out, since a mean that contains the embedding of the scored image inflates the positive score, especially for small $k$. Let $U$ be a set of sampled identities that contains $i$. PrototypeFace scores the image against its positive prototype and against the prototypes of the other identities of $U$, with the cosine margin $m$ and the scale $s$ of CosFace~\cite{wang2018cosface},
\begin{equation}
\ell(\mathbf{x}) = -\log \frac{e^{s(\hat{\mathbf{x}}^{\top}\boldsymbol{\mu}_i^{(-\mathbf{x})} - m)}}{e^{s(\hat{\mathbf{x}}^{\top}\boldsymbol{\mu}_i^{(-\mathbf{x})} - m)} + \sum_{j \in U \setminus \{i\}} e^{s\,\hat{\mathbf{x}}^{\top}\boldsymbol{\mu}_j}} .
\label{eq:loss}
\end{equation}
The loss of $U$ is the mean of \cref{eq:loss} over the images of the identities of $U$, in which every identity has the same weight. We backpropagate this loss through the prototypes.

\subsection{Hashed groups of identities}
\label{sec:groups}
\begin{algorithm}[t]
\caption{\textbf{One step of the private stage of \method.}}
\label{alg:step}
\small
\begin{algorithmic}[1]
\Require $\theta_{t-1}$, $D$, public $q, k, G_t, G, C, \sigma, h, \xi$
\Ensure $\theta_t$
\State $B_t \gets \Call{PoissonSample}{D, q}$
\State \textbf{for} $i \in B_t$ \textbf{do} $X_{i,t} \gets \Call{Draw}{D_i, k}$
\For{$g = 1, \dots, G_t$}
  \State $U_{g,t} \gets \Call{Cap}{\{ i \in B_t : h(i,t,\xi) = g \}}$ \Comment{Eq.~\eqref{eq:groups}}
  \State $L_g \gets \Call{PrototypeFace}{f_{\theta_{t-1}}, U_{g,t}}$ \Comment{Eq.~\eqref{eq:loss}}
  \State $\mathbf{u}_{g,t} \gets \nabla_\theta L_g$
\EndFor
\State $\tilde{\mathbf{u}}_t \gets \frac{1}{G}\bigl(\sum_{g} \mathrm{clip}_C(\mathbf{u}_{g,t}) + \mathcal{N}(0, (2C\sigma)^2 \mathbf{I})\bigr)$ \Comment{Eq.~\eqref{eq:update}}
\State $\theta_t \gets \Call{SgdMomentum}{\theta_{t-1}, \tilde{\mathbf{u}}_t}$
\end{algorithmic}
\end{algorithm}

The negatives of an image are the other identities of $U$, and $U$ must therefore contain several identities. With one clipped gradient per identity, the images of the other identities of $U$ would then enter the clipped gradient of $i$, which violates requirement (C1).
To address this, we compute the PrototypeFace loss within groups of identities, so that the images of an identity enter the gradient of one group only. We therefore clip one gradient per group of identities. A step of \method samples the identities, assigns the sampled identities to groups, computes and clips one PrototypeFace gradient per group, and adds noise to the sum of the clipped gradients (\cref{alg:step}, \cref{fig:pipeline}). The unit of privacy accounting stays the identity, and (C1) then requires that adding or removing one identity changes the gradient of one group only. A random partition of the batch into groups of equal size does not meet this requirement, since an added identity can move other identities to different groups.

We instead assign the identities to groups by a public hash $h$. The hash maps the fixed identifier $i$ of an identity, the step $t$ and a seed $\xi$ to one of the $G_t$ groups of the step. Group $g$ is
\begin{equation}
U_{g,t} = \{\, i \in B_t : h(i, t, \xi) = g \,\} , \quad g = 1, \dots, G_t .
\label{eq:groups}
\end{equation}
The group of an identity depends only on the identifier of that identity, on the step and on the seed. Adding or removing one identity therefore leaves the groups of all other identities unchanged. The hash, the seed and $G_t$ are public, that is, they are fixed before the first access to $D$. The identifier of an identity does not change when another identity is added or removed. The hash takes the step as an input, and therefore an identity gets different negatives at every step.

We set $G_t$ from the number of identities $N$, which we treat as public. A group then contains $p = qN/G_t$ identities in expectation, and each image has about $p-1$ negatives. We cap the number of identities per group to bound the memory. When a group exceeds the cap, we drop its identities with the largest identifiers from the step.

The loss of group $g$ is the PrototypeFace loss with $U = U_{g,t}$, and the group gradient $\mathbf{u}_{g,t}$ is the gradient of this loss at $\theta_{t-1}$. The clipping acts on the group gradients. We use automatic clipping~\cite{bu2023automatic}, $\mathrm{clip}_C(\mathbf{u}) = C\,\mathbf{u}/(\lVert \mathbf{u} \rVert + \gamma)$ with a small constant $\gamma > 0$, which normalizes every group gradient to a norm below $C$. Every group then has the same weight in the sum, and we do not tune a clipping threshold. The noisy gradient of step $t$ is
\begin{equation}
\tilde{\mathbf{u}}_t = \frac{1}{G}\Big(\sum_{g=1}^{G_t} \mathrm{clip}_C(\mathbf{u}_{g,t}) + \mathcal{N}(0, (2C\sigma)^2 \mathbf{I})\Big) ,
\label{eq:update}
\end{equation}
and we update $\theta$ with $\tilde{\mathbf{u}}_t$ by SGD with momentum. The noise has twice the standard deviation of \cref{eq:dpsgd}, since adding one identity changes the clipped gradient of one group, and therefore the sum, by up to $2C$. The divisor $G$ is a public constant, for which we use the number of groups of the first step, $G_1$.

\subsection{Privacy guarantee and group-size schedule}
\label{sec:guarantee}
The backbone normalizes every image with its own features, and the prototypes of a group are computed from the images of that group. The gradient of a group therefore depends on the images of that group only. Adding or removing one identity then changes the clipped gradient of one group only, and the sum of the clipped gradients by at most $2C$. This bound also holds when the cap drops another identity of that group. The factor of two cannot be lowered in general, since the clipped gradients of that group with and without the identity may point in opposite directions.
\begin{theorem}[Identity-level guarantee]
Assume that (i) every identity enters each step independently with probability $q$, (ii) the group of an identity depends only on a fixed identifier of that identity, optionally on the images of that identity, on the step and on public quantities, (iii) the images drawn for an identity depend only on that identity, and the gradient of a group depends on $D$ only through the images drawn for the identities of that group, and (iv) the divisor $G$, the cap and the values of $G_t$ and $k$ at every step are public. Then, for every $\delta \in (0,1)$, the parameters $\theta_T$ after $T$ updates with \cref{eq:update} satisfy $(\varepsilon,\delta)$ identity-level DP, with $\varepsilon$ given by the R\'enyi DP accountant at $q$, $\sigma$ and $T$.
\end{theorem}
The proofs of the proposition and the theorem are given in Sec.~S3 of the supplementary material. The theorem gives the budget per identity without a conversion from a guarantee per image or per group. The budget does not depend on $p$, $k$ or the number of groups, and we can therefore change these quantities during training with a public schedule.

We use such a schedule to enlarge the groups. With many small groups, a step adds up many clipped gradients for the same amount of noise. With few large groups, each image is scored against more negatives. We start with small groups and reduce the number of groups $G_t$ in the later steps, which increases $p$. The divisor $G$ stays fixed, which leaves the noise of every update unchanged.

Compared with \cref{eq:dpsgd} at the same budget, a step of \method has twice the noise and sums $qN/p$ clipped gradients, where \cref{eq:dpsgd} sums $qN$. With a larger private set, a step sums more clipped gradients at the same noise, since the number of groups $qN/p$ grows with $N$.

\section{Experiments}
\label{sec:results}
\begin{table*}[!t]
\centering\scriptsize
\setlength{\tabcolsep}{3.6pt}\renewcommand{\arraystretch}{0.80}%
\caption{\textbf{Comparison with prior methods.} Ten-fold accuracy, TMR (\%) at FMR $10^{-3}$ and $10^{-4}$ and EER (\%) on IJB-B
and IJB-C. Gray: worse than the pretrained start. Bold: the best private model of each column.}
\label{tab:main}
\begin{tabular}{@{}llrrrrrrrrrrrr@{}}
\toprule
 & & \multicolumn{6}{c}{Ten-fold accuracy (\%)} & \multicolumn{3}{c}{IJB-B (\%)} & \multicolumn{3}{c}{IJB-C (\%)} \\
\cmidrule(lr){3-8}\cmidrule(lr){9-11}\cmidrule(l){12-14}
Start & Model & LFW & CFP-FP & AgeDB & CPLFW & XQLFW & RFW & $10^{-3}$ & $10^{-4}$ & EER $\downarrow$ & $10^{-3}$ & $10^{-4}$ & EER $\downarrow$ \\
\csname @@input\endcsname table/gen_headline.tex 
\bottomrule
\end{tabular}
\end{table*}
\begin{table*}[!t]
\centering\scriptsize
\setlength{\tabcolsep}{3.6pt}\renewcommand{\arraystretch}{0.84}
\caption{\textbf{\method from eight synthetic starts} ($16{\times}16$ ramped to $64{\times}16$, $\varepsilon{=}8$, 132M images processed). Columns as in
\cref{tab:main}. Gray: worse than the pretrained start of
the row. Bold: the best private model of each column.}
\label{tab:starts}
\begin{tabular}{@{}llrrrrrrrrrrrr@{}}
\toprule
 & & \multicolumn{6}{c}{Ten-fold accuracy (\%)} & \multicolumn{3}{c}{IJB-B (\%)} & \multicolumn{3}{c}{IJB-C (\%)} \\
\cmidrule(lr){3-8}\cmidrule(lr){9-11}\cmidrule(l){12-14}
Start & Model & LFW & CFP-FP & AgeDB & CPLFW & XQLFW & RFW & $10^{-3}$ & $10^{-4}$ & EER $\downarrow$ & $10^{-3}$ & $10^{-4}$ & EER $\downarrow$ \\
\midrule
\csname @@input\endcsname table/gen_starts.tex 
\bottomrule
\end{tabular}
\end{table*}

\subsection{Experimental setup}
\label{sec:setup}
\begingroup\setlength{\parskip}{0pt}%
\noindent\textbf{Private data.} The private set $D$ is WebFace42M~\cite{zhu2021webface260m}, including 2{,}059{,}906 identities with 42.5M images. We choose $\delta = 4.85\times10^{-8}$ as 1/10th of the inverse identity count.

\noindent\textbf{Starts.} We pretrain the start $\theta_0$, an IResNet-50 with group normalization and $d{=}512$, on one of eight synthetic sets, HyperFace~\cite{shahreza2025hyperface}, HSFace~\cite{wu2025vec2face}, DCFace~\cite{kim2023dcface}, MorphFace~\cite{mi2025morphface}, SteerFace~\cite{mi2026steerface}, UIFace~\cite{lin2025uiface}, CemiFace~\cite{sun2024cemiface} and IDperturb~\cite{boutros2026idperturb}. Each set has 10{,}000 identities. Pretraining runs for 40 epochs with CosFace~\cite{wang2018cosface} at scale $s{=}64$ and margin $m{=}0.4$, and PrototypeFace uses the same values.

\noindent\textbf{Private stage.} We sample identities at the Poisson rate $q = 0.0159$, which is 32{,}768 identities per step in expectation. A run has 4 epochs, 252 steps, unless stated otherwise. We set $\sigma{=}0.669$ for $\varepsilon{=}8$ at this rate and number of steps. The optimizer is SGD with momentum at a peak learning rate of 0.1, and we set $C{=}1$. The main configuration is the ramp, which starts with $p{\times}k = 16{\times}16$ groups, increases $p$ geometrically to 64 over epochs 2 and 3, and processes 131.8M images per run. The base configuration of the ablations is $16{\times}4$ from the HyperFace start, which processes 33.0M images per run at the same $q$, $T$ and $\sigma$.

\noindent\textbf{Evaluation.} We report the ten-fold verification accuracy on LFW~\cite{huang2007labeled}, CFP-FP~\cite{sengupta2016frontal}, AgeDB-30~\cite{moschoglou2017agedb}, CPLFW~\cite{zheng2018cross}, XQLFW~\cite{knoche2021cross} and RFW~\cite{wang2019racial}. We follow the 1:1 verification protocols of IJB-B~\cite{whitelam2017iarpa} and IJB-C~\cite{maze2018iarpa}. We report the true match rate (TMR) at false match rates (FMR) of $10^{-3}$ and $10^{-4}$ and the equal error rate (EER), and further FMRs down to $10^{-6}$ in the supplementary material.

\noindent\textbf{Compared methods.} The method of Zarei~\etal~\cite{zarei2025privacy} and user-wise DP-SGD~\cite{chua2024mind, charles2025learning} train a classifier head with noise. DP-FedEmb~\cite{xu2023learning} trains a local head per client without noise. DP-GCL~\cite{li2026differentially}, DP-CLIP~\cite{huang2023safeguarding} and Logit-DP~\cite{kong2025differentially} train with contrastive losses, for which we take two images of an identity as a positive pair. We reimplement these six methods and train them from the HyperFace start on WebFace42M at $\varepsilon{=}8$ per identity, with at most the 33.0M images of the $16{\times}4$ run. User-wise DP-SGD scores each image against the class center of its identity and 5{,}000 class centers sampled in each step~\cite{an2022killing}. We train DP-GCL at the temperature of the original work, $1/\sqrt{2}$, and at a temperature of 0.1. We train DP-CLIP on the whole batch of a step and, with the optimizer of the original work, on batches of 32 identities. The non-private run fine-tunes the HyperFace start with the sampler and the loss of \method without clipping and noise. We write $\varepsilon{=}\infty$ for clipping without noise. The reference without DP is an IResNet-50~\cite{deng2019arcface} trained with regular FR training on WebFace4M~\cite{zhu2021webface260m}. The supplementary material lists the remaining settings and the differences from the original works.

\par\endgroup

\subsection{Comparison of methods and synthetic starts}
\label{sec:res-starts}
\begin{figure*}[!t]
\centering
\includegraphics[width=\textwidth]{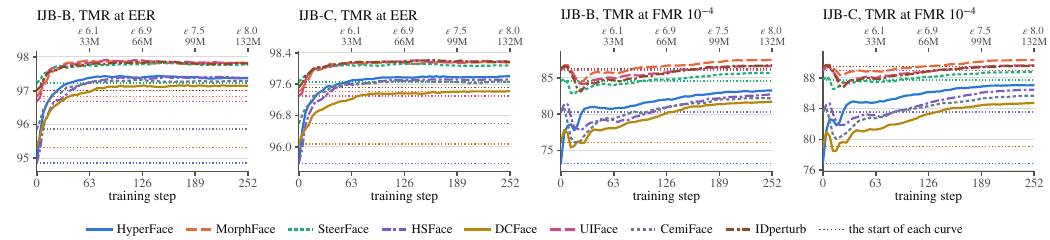}
\caption{\textbf{Accuracy along the private stage.} TMR (\%) at the EER operating point ($1-$EER) and at FMR $10^{-4}$ on IJB-B and IJB-C
against the training step for the ramp from the eight starts, $\varepsilon{=}8$, $k{=}16$. Top axis: budget spent and images processed after each epoch.}
\label{fig:tracks}
\end{figure*}

\begingroup\setlength{\parskip}{0pt}%
\noindent\textbf{Prior methods.} We compare \method with prior methods at an equal budget of $\varepsilon{=}8$ from the HyperFace start (\cref{tab:main}). We find that every prior method ends below the start at FMR $10^{-3}$ and $10^{-4}$ on IJB-B and IJB-C, except for DP-CLIP at batch size 32 and user-wise DP-SGD with sampled centers. \method exceeds the start in every column and raises the TMR at FMR $10^{-4}$ on IJB-C by 4.65\%. DP-CLIP at batch size 32 raises this TMR by 1.33\%, whereas user-wise DP-SGD with sampled centers stays within 0.5\% of the start in every column. The method of Zarei~\etal\ and user-wise DP-SGD add the noise to stored class centers, which receive more noise than signal by the proposition. DP-FedEmb trains its local heads without noise and reduces the EER of the start, but ends below the start at FMR $10^{-4}$ on IJB-B and IJB-C. DP-GCL shares the groups and the clipping of \method and differs in the loss. Logit-DP clips one gradient per pairwise similarity and ends below the start in every column. DP-CLIP clips one gradient per step, whereas a step of \method sums 2{,}048 clipped gradients at the same noise.

\noindent\textbf{Synthetic starts.} To test whether the private stage improves every synthetic start, we fine-tune the eight starts with the ramp at $\varepsilon{=}8$ (\cref{tab:starts}). The model from HyperFace therefore differs from the $16{\times}4$ model of \cref{tab:main}, which processes a quarter of the images. \method improves every start on every benchmark, except for the LFW accuracy from SteerFace. The gain decreases with the strength of the start, from 10.14\% at FMR $10^{-4}$ on IJB-C from HyperFace, the weakest start, to 0.09\% from IDperturb, the strongest start. The private model from MorphFace has the highest TMR at FMR $10^{-4}$ on IJB-C. From HyperFace, the private model is above the start at every FMR from $10^{-6}$ to $10^{-1}$ (\cref{fig:teaser}).

\noindent\textbf{Training stability.} We follow the eight private models along the private stage (\cref{fig:tracks}). The training is stable at the EER operating point, where the TMR increases steadily from every start. This TMR and the ten-fold accuracies are already close to their final values at the end of the first epoch, when $p$ is still 16 (supplementary material). The TMR at FMR $10^{-4}$ first increases and then decreases within the first epoch. After this decrease, seven of the eight models are below their start. The TMR then recovers until every private model exceeds its start.
\par\endgroup

\subsection{Ablation of DP design choices}
\label{sec:res-ablations}
\begin{table*}[!t]
\scriptsize
\setlength{\tabcolsep}{2.5pt}\renewcommand{\arraystretch}{0.84}
\renewcommand{\blockrule}{\specialrule{\lightrulewidth}{1.6pt}{1.2pt}\specialrule{\lightrulewidth}{0pt}{1.6pt}}
\renewcommand{\titlerule}{\specialrule{\cmidrulewidth}{0.8pt}{1.6pt}}
\begin{minipage}[t]{0.485\textwidth}\centering
\caption{\textbf{Ablation of DP design choices.} Average ten-fold accuracy over the six evaluation datasets (LFW, CFP-FP, AgeDB, CPLFW, XQLFW, RFW), TMR at FMR $10^{-4}$ and EER on \mbox{IJB-C}. In brackets: change against the row marked ref., blue if better.}
\label{tab:ablations}
\begin{tabular*}{\linewidth}{@{}l@{\hspace{5pt}}l@{\extracolsep{\fill}}r@{\extracolsep{0pt}\hspace{1.5pt}}l@{\extracolsep{\fill}}r@{\extracolsep{0pt}\hspace{1.5pt}}l@{\extracolsep{\fill}}r@{\extracolsep{0pt}\hspace{1.5pt}}l@{}}
\toprule
 & & \multicolumn{2}{c}{Average} & \multicolumn{4}{c}{IJB-C (\%)} \\
\cmidrule(l){5-8}
Start & Configuration & \multicolumn{2}{c}{acc. (\%)} & \multicolumn{2}{c}{$10^{-4}$} & \multicolumn{2}{c}{EER $\downarrow$} \\
\blockrule
\multicolumn{8}{@{}l}{\textit{Head (50k identities, 4 epochs, $\varepsilon{=}8$)}} \\
\titlerule
\multirow{8}{*}{HyperFace} & Pretrained & 85.44 & \scalebox{0.8}{\textcolor{black!45}{(ref.)}} & 76.89 & \scalebox{0.8}{\textcolor{black!45}{(ref.)}} & 4.42 & \scalebox{0.8}{\textcolor{black!45}{(ref.)}} \\
 & User-wise DP-SGD, CosFace & 84.23 & \scalebox{0.8}{\textcolor{fdorange}{($-$1.21)}} & 71.13 & \scalebox{0.8}{\textcolor{fdorange}{($-$5.76)}} & 5.23 & \scalebox{0.8}{\textcolor{fdorange}{($+$0.81)}} \\
 & \enspace ArcFace & 83.78 & \scalebox{0.8}{\textcolor{fdorange}{($-$1.66)}} & 71.19 & \scalebox{0.8}{\textcolor{fdorange}{($-$5.70)}} & 5.29 & \scalebox{0.8}{\textcolor{fdorange}{($+$0.87)}} \\
 & \enspace CosFace, sampled centers & 83.88 & \scalebox{0.8}{\textcolor{fdorange}{($-$1.56)}} & 71.43 & \scalebox{0.8}{\textcolor{fdorange}{($-$5.46)}} & 5.16 & \scalebox{0.8}{\textcolor{fdorange}{($+$0.74)}} \\
 & \enspace CosFace, without noise & 85.60 & \scalebox{0.8}{\textcolor{fdblue}{($+$0.16)}} & 76.16 & \scalebox{0.8}{\textcolor{fdorange}{($-$0.73)}} & 4.50 & \scalebox{0.8}{\textcolor{fdorange}{($+$0.08)}} \\
 & SupCon, $16{\times}4$, $\tau{=}1/64$ & 81.66 & \scalebox{0.8}{\textcolor{fdorange}{($-$3.78)}} & 35.78 & \scalebox{0.8}{\textcolor{fdorange}{($-$41.11)}} & 13.58 & \scalebox{0.8}{\textcolor{fdorange}{($+$9.16)}} \\
 & SupCon, $16{\times}4$, $\tau{=}0.1$ & 85.82 & \scalebox{0.8}{\textcolor{fdblue}{($+$0.38)}} & 68.90 & \scalebox{0.8}{\textcolor{fdorange}{($-$7.99)}} & 4.23 & \scalebox{0.8}{\textcolor{fdblue}{($-$0.19)}} \\
 & PrototypeFace (ours), $16{\times}4$ & 86.45 & \scalebox{0.8}{\textcolor{fdblue}{($+$1.01)}} & 76.92 & \scalebox{0.8}{\textcolor{fdblue}{($+$0.03)}} & 3.68 & \scalebox{0.8}{\textcolor{fdblue}{($-$0.74)}} \\
\blockrule
\multicolumn{8}{@{}l}{\textit{Group shape $p{\times}k$ and schedule (2M identities, 4 epochs, $\varepsilon{=}8$)}} \\
\titlerule
\multirow{6}{*}{HyperFace} & $8{\times}4$ & 90.90 & \scalebox{0.8}{\textcolor{black!45}{($\pm$0.00)}} & 79.65 & \scalebox{0.8}{\textcolor{fdorange}{($-$1.89)}} & 2.43 & \scalebox{0.8}{\textcolor{fdorange}{($+$0.04)}} \\
 & $16{\times}4$ & 90.90 & \scalebox{0.8}{\textcolor{black!45}{(ref.)}} & 81.54 & \scalebox{0.8}{\textcolor{black!45}{(ref.)}} & 2.39 & \scalebox{0.8}{\textcolor{black!45}{(ref.)}} \\
 & $32{\times}4$ & 90.56 & \scalebox{0.8}{\textcolor{fdorange}{($-$0.34)}} & 82.98 & \scalebox{0.8}{\textcolor{fdblue}{($+$1.44)}} & 2.42 & \scalebox{0.8}{\textcolor{fdorange}{($+$0.03)}} \\
 & $16{\times}8$ & 91.54 & \scalebox{0.8}{\textcolor{fdblue}{($+$0.64)}} & 84.09 & \scalebox{0.8}{\textcolor{fdblue}{($+$2.55)}} & 2.24 & \scalebox{0.8}{\textcolor{fdblue}{($-$0.15)}} \\
 & $16{\times}16$ & 91.83 & \scalebox{0.8}{\textcolor{fdblue}{($+$0.93)}} & 85.08 & \scalebox{0.8}{\textcolor{fdblue}{($+$3.54)}} & 2.14 & \scalebox{0.8}{\textcolor{fdblue}{($-$0.25)}} \\
 & $16{\times}16$, ramp to $64{\times}16$ & 91.56 & \scalebox{0.8}{\textcolor{fdblue}{($+$0.66)}} & 87.03 & \scalebox{0.8}{\textcolor{fdblue}{($+$5.49)}} & 2.20 & \scalebox{0.8}{\textcolor{fdblue}{($-$0.19)}} \\
\blockrule
\multicolumn{8}{@{}l}{\textit{Privacy budget ($16{\times}4$, 2M identities, 4 epochs)}} \\
\titlerule
\multirow{8}{*}{HyperFace} & $\varepsilon{=}0.5$ & 89.16 & \scalebox{0.8}{\textcolor{fdorange}{($-$1.74)}} & 78.92 & \scalebox{0.8}{\textcolor{fdorange}{($-$2.62)}} & 2.82 & \scalebox{0.8}{\textcolor{fdorange}{($+$0.43)}} \\
 & $\varepsilon{=}1$ & 89.89 & \scalebox{0.8}{\textcolor{fdorange}{($-$1.01)}} & 79.48 & \scalebox{0.8}{\textcolor{fdorange}{($-$2.06)}} & 2.69 & \scalebox{0.8}{\textcolor{fdorange}{($+$0.30)}} \\
 & $\varepsilon{=}2$ & 90.24 & \scalebox{0.8}{\textcolor{fdorange}{($-$0.66)}} & 80.13 & \scalebox{0.8}{\textcolor{fdorange}{($-$1.41)}} & 2.55 & \scalebox{0.8}{\textcolor{fdorange}{($+$0.16)}} \\
 & $\varepsilon{=}4$ & 90.40 & \scalebox{0.8}{\textcolor{fdorange}{($-$0.50)}} & 80.42 & \scalebox{0.8}{\textcolor{fdorange}{($-$1.12)}} & 2.51 & \scalebox{0.8}{\textcolor{fdorange}{($+$0.12)}} \\
 & $\varepsilon{=}8$ & 90.90 & \scalebox{0.8}{\textcolor{black!45}{(ref.)}} & 81.54 & \scalebox{0.8}{\textcolor{black!45}{(ref.)}} & 2.39 & \scalebox{0.8}{\textcolor{black!45}{(ref.)}} \\
 & $\varepsilon{=}32$ & 91.40 & \scalebox{0.8}{\textcolor{fdblue}{($+$0.50)}} & 82.68 & \scalebox{0.8}{\textcolor{fdblue}{($+$1.14)}} & 2.28 & \scalebox{0.8}{\textcolor{fdblue}{($-$0.11)}} \\
 & $\varepsilon{=}\infty$ (clipping, no noise) & 91.61 & \scalebox{0.8}{\textcolor{fdblue}{($+$0.71)}} & 83.31 & \scalebox{0.8}{\textcolor{fdblue}{($+$1.77)}} & 2.17 & \scalebox{0.8}{\textcolor{fdblue}{($-$0.22)}} \\
 & Non-private (no clipping) & 94.39 & \scalebox{0.8}{\textcolor{fdblue}{($+$3.49)}} & 89.93 & \scalebox{0.8}{\textcolor{fdblue}{($+$8.39)}} & 1.57 & \scalebox{0.8}{\textcolor{fdblue}{($-$0.82)}} \\
\startrule
\multirow{3}{*}{SteerFace} & $16{\times}16$ to $64{\times}16$, $\varepsilon{=}1$ & 91.77 & \scalebox{0.8}{\textcolor{fdorange}{($-$0.89)}} & 87.34 & \scalebox{0.8}{\textcolor{fdorange}{($-$1.40)}} & 2.03 & \scalebox{0.8}{\textcolor{fdorange}{($+$0.11)}} \\
 & $16{\times}16$ to $64{\times}16$, $\varepsilon{=}8$ & 92.66 & \scalebox{0.8}{\textcolor{black!45}{(ref.)}} & 88.74 & \scalebox{0.8}{\textcolor{black!45}{(ref.)}} & 1.92 & \scalebox{0.8}{\textcolor{black!45}{(ref.)}} \\
 & $16{\times}16$ to $64{\times}16$, $\varepsilon{=}\infty$ & 93.47 & \scalebox{0.8}{\textcolor{fdblue}{($+$0.81)}} & 90.13 & \scalebox{0.8}{\textcolor{fdblue}{($+$1.39)}} & 1.73 & \scalebox{0.8}{\textcolor{fdblue}{($-$0.19)}} \\
\bottomrule
\end{tabular*}

\end{minipage}\hfill
\begin{minipage}[t]{0.485\textwidth}\centering
\caption{\textbf{Ablation of training settings.} Columns as in \cref{tab:ablations}.}
\label{tab:ablations-setting}
\begin{tabular*}{\linewidth}{@{}l@{\hspace{5pt}}l@{\extracolsep{\fill}}r@{\extracolsep{0pt}\hspace{1.5pt}}l@{\extracolsep{\fill}}r@{\extracolsep{0pt}\hspace{1.5pt}}l@{\extracolsep{\fill}}r@{\extracolsep{0pt}\hspace{1.5pt}}l@{}}
\toprule
 & & \multicolumn{2}{c}{Average} & \multicolumn{4}{c}{IJB-C (\%)} \\
\cmidrule(l){5-8}
Start & Configuration & \multicolumn{2}{c}{acc. (\%)} & \multicolumn{2}{c}{$10^{-4}$} & \multicolumn{2}{c}{EER $\downarrow$} \\
\blockrule
\multicolumn{8}{@{}l}{\textit{Private identities $N$ ($16{\times}4$, 4 epochs)}} \\
\titlerule
\multirow{8}{*}{HyperFace} & $\varepsilon{=}8$, 50k & 86.45 & \scalebox{0.8}{\textcolor{fdorange}{($-$4.45)}} & 76.92 & \scalebox{0.8}{\textcolor{fdorange}{($-$4.62)}} & 3.68 & \scalebox{0.8}{\textcolor{fdorange}{($+$1.29)}} \\
 & $\varepsilon{=}8$, 200k & 87.86 & \scalebox{0.8}{\textcolor{fdorange}{($-$3.04)}} & 77.79 & \scalebox{0.8}{\textcolor{fdorange}{($-$3.75)}} & 3.22 & \scalebox{0.8}{\textcolor{fdorange}{($+$0.83)}} \\
 & $\varepsilon{=}8$, 1M & 89.87 & \scalebox{0.8}{\textcolor{fdorange}{($-$1.03)}} & 80.14 & \scalebox{0.8}{\textcolor{fdorange}{($-$1.40)}} & 2.63 & \scalebox{0.8}{\textcolor{fdorange}{($+$0.24)}} \\
 & $\varepsilon{=}8$, 2M & 90.90 & \scalebox{0.8}{\textcolor{black!45}{(ref.)}} & 81.54 & \scalebox{0.8}{\textcolor{black!45}{(ref.)}} & 2.39 & \scalebox{0.8}{\textcolor{black!45}{(ref.)}} \\
 & $\varepsilon{=}\infty$, 50k & 91.58 & \scalebox{0.8}{\textcolor{fdblue}{($+$0.68)}} & 83.15 & \scalebox{0.8}{\textcolor{fdblue}{($+$1.61)}} & 2.23 & \scalebox{0.8}{\textcolor{fdblue}{($-$0.16)}} \\
 & $\varepsilon{=}\infty$, 200k & 91.71 & \scalebox{0.8}{\textcolor{fdblue}{($+$0.81)}} & 83.53 & \scalebox{0.8}{\textcolor{fdblue}{($+$1.99)}} & 2.17 & \scalebox{0.8}{\textcolor{fdblue}{($-$0.22)}} \\
 & $\varepsilon{=}\infty$, 1M & 91.64 & \scalebox{0.8}{\textcolor{fdblue}{($+$0.74)}} & 83.19 & \scalebox{0.8}{\textcolor{fdblue}{($+$1.65)}} & 2.15 & \scalebox{0.8}{\textcolor{fdblue}{($-$0.24)}} \\
 & $\varepsilon{=}\infty$, 2M & 91.61 & \scalebox{0.8}{\textcolor{fdblue}{($+$0.71)}} & 83.31 & \scalebox{0.8}{\textcolor{fdblue}{($+$1.77)}} & 2.17 & \scalebox{0.8}{\textcolor{fdblue}{($-$0.22)}} \\
\blockrule
\multicolumn{8}{@{}l}{\textit{Epochs and identities per step ($16{\times}4$, 2M identities, $\varepsilon{=}8$)}} \\
\titlerule
\multirow{4}{*}{HyperFace} & 1 epoch, 8k per step & 89.55 & \scalebox{0.8}{\textcolor{fdorange}{($-$1.35)}} & 79.57 & \scalebox{0.8}{\textcolor{fdorange}{($-$1.97)}} & 2.78 & \scalebox{0.8}{\textcolor{fdorange}{($+$0.39)}} \\
 & 2 epochs, 16k per step & 90.11 & \scalebox{0.8}{\textcolor{fdorange}{($-$0.79)}} & 79.81 & \scalebox{0.8}{\textcolor{fdorange}{($-$1.73)}} & 2.54 & \scalebox{0.8}{\textcolor{fdorange}{($+$0.15)}} \\
 & 4 epochs, 32k per step & 90.90 & \scalebox{0.8}{\textcolor{black!45}{(ref.)}} & 81.54 & \scalebox{0.8}{\textcolor{black!45}{(ref.)}} & 2.39 & \scalebox{0.8}{\textcolor{black!45}{(ref.)}} \\
 & 8 epochs, 64k per step & 91.32 & \scalebox{0.8}{\textcolor{fdblue}{($+$0.42)}} & 82.80 & \scalebox{0.8}{\textcolor{fdblue}{($+$1.26)}} & 2.23 & \scalebox{0.8}{\textcolor{fdblue}{($-$0.16)}} \\
\blockrule
\multicolumn{8}{@{}l}{\textit{Trainable parameters ($16{\times}4$, 1 epoch, 8k identities per step, $\varepsilon{=}8$)}} \\
\titlerule
\multirow{4}{*}{HyperFace} & All layers & 89.55 & \scalebox{0.8}{\textcolor{black!45}{(ref.)}} & 79.57 & \scalebox{0.8}{\textcolor{black!45}{(ref.)}} & 2.78 & \scalebox{0.8}{\textcolor{black!45}{(ref.)}} \\
 & Last stage and embedding layer & 88.19 & \scalebox{0.8}{\textcolor{fdorange}{($-$1.36)}} & 73.76 & \scalebox{0.8}{\textcolor{fdorange}{($-$5.81)}} & 3.37 & \scalebox{0.8}{\textcolor{fdorange}{($+$0.59)}} \\
 & Embedding layer & 86.81 & \scalebox{0.8}{\textcolor{fdorange}{($-$2.74)}} & 72.03 & \scalebox{0.8}{\textcolor{fdorange}{($-$7.54)}} & 3.74 & \scalebox{0.8}{\textcolor{fdorange}{($+$0.96)}} \\
 & Biases only & 88.68 & \scalebox{0.8}{\textcolor{fdorange}{($-$0.87)}} & 80.90 & \scalebox{0.8}{\textcolor{fdblue}{($+$1.33)}} & 2.90 & \scalebox{0.8}{\textcolor{fdorange}{($+$0.12)}} \\
\blockrule
\multicolumn{8}{@{}l}{\textit{Backbone ($16{\times}4$, 1 epoch, 8k identities per step, $\varepsilon{=}8$)}} \\
\titlerule
\multirow{3}{*}{HyperFace} & IResNet-34 & 88.92 & \scalebox{0.8}{\textcolor{fdorange}{($-$0.63)}} & 78.34 & \scalebox{0.8}{\textcolor{fdorange}{($-$1.23)}} & 2.87 & \scalebox{0.8}{\textcolor{fdorange}{($+$0.09)}} \\
 & IResNet-50 & 89.55 & \scalebox{0.8}{\textcolor{black!45}{(ref.)}} & 79.57 & \scalebox{0.8}{\textcolor{black!45}{(ref.)}} & 2.78 & \scalebox{0.8}{\textcolor{black!45}{(ref.)}} \\
 & IResNet-100 & 90.42 & \scalebox{0.8}{\textcolor{fdblue}{($+$0.87)}} & 81.68 & \scalebox{0.8}{\textcolor{fdblue}{($+$2.11)}} & 2.57 & \scalebox{0.8}{\textcolor{fdblue}{($-$0.21)}} \\
\blockrule
\multicolumn{8}{@{}l}{\textit{Peak learning rate ($16{\times}4$, 2M identities, 4 epochs, $\varepsilon{=}8$)}} \\
\titlerule
\multirow{7}{*}{SteerFace} & Pretrained & 91.54 & \scalebox{0.8}{\textcolor{black!45}{(ref.)}} & 87.73 & \scalebox{0.8}{\textcolor{black!45}{(ref.)}} & 2.34 & \scalebox{0.8}{\textcolor{black!45}{(ref.)}} \\
 & 0.3 & 87.62 & \scalebox{0.8}{\textcolor{fdorange}{($-$3.92)}} & 67.28 & \scalebox{0.8}{\textcolor{fdorange}{($-$20.45)}} & 3.04 & \scalebox{0.8}{\textcolor{fdorange}{($+$0.70)}} \\
 & 0.1 (our rate) & 92.35 & \scalebox{0.8}{\textcolor{fdblue}{($+$0.81)}} & 84.90 & \scalebox{0.8}{\textcolor{fdorange}{($-$2.83)}} & 2.02 & \scalebox{0.8}{\textcolor{fdblue}{($-$0.32)}} \\
 & 0.03 & 92.51 & \scalebox{0.8}{\textcolor{fdblue}{($+$0.97)}} & 86.24 & \scalebox{0.8}{\textcolor{fdorange}{($-$1.49)}} & 1.95 & \scalebox{0.8}{\textcolor{fdblue}{($-$0.39)}} \\
 & 0.01 & 92.23 & \scalebox{0.8}{\textcolor{fdblue}{($+$0.69)}} & 86.44 & \scalebox{0.8}{\textcolor{fdorange}{($-$1.29)}} & 2.04 & \scalebox{0.8}{\textcolor{fdblue}{($-$0.30)}} \\
 & 0.003 & 91.93 & \scalebox{0.8}{\textcolor{fdblue}{($+$0.39)}} & 87.34 & \scalebox{0.8}{\textcolor{fdorange}{($-$0.39)}} & 2.13 & \scalebox{0.8}{\textcolor{fdblue}{($-$0.21)}} \\
 & 0.0003 & 91.60 & \scalebox{0.8}{\textcolor{fdblue}{($+$0.06)}} & 87.95 & \scalebox{0.8}{\textcolor{fdblue}{($+$0.22)}} & 2.27 & \scalebox{0.8}{\textcolor{fdblue}{($-$0.07)}} \\
\bottomrule
\end{tabular*}

\end{minipage}
\end{table*}

\begingroup\setlength{\parskip}{0pt}%
\noindent\textbf{Head.} A stored class center receives more noise than signal by the proposition. A classifier head should therefore lose accuracy or stay at the accuracy of the start under identity-level DP. To test this prediction, we train three classifier heads with user-wise DP-SGD on 50k identities (\cref{tab:ablations}): a CosFace head, an ArcFace head and a CosFace head that scores each image against a sample of the class centers. Every head ends below the start in all three columns, whereas PrototypeFace stays at the start at FMR $10^{-4}$ and reduces the EER. We attribute the loss to the noise, since the CosFace head with clipping and without noise stays close to the start. A supervised contrastive loss (SupCon)~\cite{khosla2020supervised} on the same groups, without prototypes or a margin, is less accurate than PrototypeFace in every column at both temperatures $\tau$. DP-GCL, which trains a contrastive loss on these groups on 2M identities, is also less accurate than \method in every column at both temperatures (\cref{tab:main}).

\noindent\textbf{Group shape and schedule.} We vary the identities per group $p$ and the images per identity $k$ of the base configuration. Raising $k$ from 4 to 16 increases the average accuracy and the TMR at FMR $10^{-4}$ and reduces the EER, at four times the images processed. Raising $p$ from 8 to 32 increases the TMR at FMR $10^{-4}$, whereas the average accuracy and the EER stay almost unchanged. The ramp, which grows $p$ from 16 to 64 after the first epoch, has the same effect in comparison with fixed $16{\times}16$ groups.

\noindent\textbf{Privacy budget.} We train the base configuration at budgets from $\varepsilon{=}0.5$ to $\varepsilon{=}32$, at $\varepsilon{=}\infty$ and without DP. The average accuracy and the TMR at FMR $10^{-4}$ increase and the EER decreases with each larger budget. The private model at $\varepsilon{=}0.5$ is still more accurate than the start in every column. The run at $\varepsilon{=}\infty$ gives a TMR at FMR $10^{-4}$ that is 1.77\% higher than at $\varepsilon{=}8$, which measures the cost of the noise on 2M identities. The non-private run exceeds the run at $\varepsilon{=}\infty$ by a larger margin. The clipping therefore costs more accuracy than the noise. The average accuracy and the TMR at FMR $10^{-4}$ increase and the EER decreases with each larger budget when we fine-tune the SteerFace start.

The classifier heads end below the start on 50k identities and within 0.5\% of the start on 2M identities. Larger groups and their schedule give the largest gain.
\par\endgroup

\subsection{Ablation of training settings}
\label{sec:res-setting}
\begingroup\setlength{\parskip}{0pt}%
\noindent\textbf{Private identities.} We train on subsets of 50k to 2M private identities at fixed $q$ and $T$, each with and without noise (\cref{tab:ablations-setting}). The run without noise gives nearly the same accuracy for every $N$. The private model improves with every larger $N$, since the clipped sum grows with $N$ at the same noise. The gap between the two runs therefore narrows with every larger $N$ in every column.

\noindent\textbf{Epochs.} We double the number of epochs from 1 to 8 at a fixed step count and budget, which doubles the images processed. All three metrics improve with each doubling.

\noindent\textbf{Trainable parameters.} We train only a part of the backbone for one epoch and keep the rest at the values of the start. The trained part is the last stage with the embedding layer, the embedding layer, or the biases. Training all layers gives the highest ten-fold accuracy and the lowest EER. The TMR at FMR $10^{-4}$ is higher only when we train the biases.

\noindent\textbf{Backbone.} The private model improves in every column from IResNet-34 to IResNet-100, each pretrained on HyperFace and fine-tuned for one epoch.

\noindent\textbf{Peak learning rate.} We vary this rate for the $16{\times}4$ run from SteerFace, which ends below the start at FMR $10^{-4}$ at our rate of 0.1. Each lower rate raises this TMR, but the ramp at our rate is more accurate than every such run in every column (\cref{tab:ablations}), at four times the images processed.
\par\endgroup

\section{Discussion and limitations}
\label{sec:discussion}
\method's DP guarantee does not cover the pretraining data, since the pretraining stage is regular FR training, and therefore the model can leak the pretraining data. As the pretraining data are only synthetic, which ideally do not contain real people, the privacy concerns of pretraining are mitigated.

This choice raises the question of why we do not train on synthetic data alone and skip the private stage. Training only on synthetic data would cost accuracy, since models trained only on synthetic data are less accurate than models trained on large real datasets~\cite{boutros2023synthetic, wu2025vec2faceplus}. The private stage of \method improves every synthetic start that we tested. Synthetic data alone would not remove the privacy risk either. The generators of synthetic face datasets are trained on real faces, and existing synthetic datasets contain faces of real identities from the training data of their generators~\cite{shahreza2024unveiling}. A larger synthetic set, generated to narrow the accuracy gap, may leak more of these identities. We therefore use synthetic data only for the start and obtain the remaining accuracy from real identities under a DP guarantee.

The guarantee comes at a cost in accuracy. The best private model at $\varepsilon{=}8$ reaches a TMR of 90.31\% at FMR $10^{-4}$ on IJB-C (\cref{tab:starts}). The IResNet-50 trained without DP reaches 96.87\%. The best private model is 0.48\% below the IResNet-50 on LFW. The gap is therefore small on LFW and exceeds 6\% at FMR $10^{-4}$ on IJB-B and IJB-C.

\section{Conclusion}
\label{sec:conclusion}
We presented \method, which fine-tunes an FR backbone pretrained on synthetic identities under DP with the identity as the unit of privacy accounting. \method assigns each sampled identity to a group by a public hash and clips one gradient per group. The noise and the cost per step do not grow with the number of identities.

We trained \method on the 2M identities of WebFace42M from eight synthetic starts. We found that classifier heads end below the start or within 0.5\% of the start under identity-level DP, as our bound on a stored class center predicts. Groups that grow after the first epoch raise the TMR above the start at FMR $10^{-3}$ and $10^{-4}$ on IJB-C. The prior methods end below the start at these FMRs in six of their eight settings. Future work includes other open-set problems and reducing the accuracy lost to clipping.

\section*{LLM Usage Statement}
The authors used Claude Code throughout this work. Claude assisted in drafting and revising the text of the paper and of the supplementary material, in writing the code of the experiments, of the reimplemented prior methods and of the figures and tables, in searching the literature, and in checking the proofs. Claude also provided reviews of the paper. The authors reviewed all text, code and results and are responsible for all content.

\section*{Acknowledgments}
This work has received funding from the European Union's Horizon Europe program under Grant Agreement No.~101189650 (CERTAIN) and from the Swiss State Secretariat for Education, Research and Innovation (SERI).

{
  \small
  \bibliographystyle{ieeenat_fullname}
  \bibliography{refs}
}

\supplementarymaterial
\section*{Introduction and contents}
This supplementary material complements the main paper. We describe the background on differential privacy (DP), prove the theorem and the proposition of the main paper and report the computational cost of \method and of the prior methods. We complete the experimental setup and report the results of the main paper on every benchmark, with false match rates down to $10^{-6}$ on IJB-C. We also present further experiments on the ramp, on the choices behind the privacy guarantee and on the training dynamics. The supplementary material is organized as follows:
\begin{itemize}
\item \Cref{sec:dp-prelim} describes the background on DP, DP-SGD with its accountant and the unit of privacy accounting.
\item \Cref{sec:implementation} gives the implementation details of \method.
\item \Cref{sec:proofs} presents the proofs of the theorem and the proposition of the main paper.
\item \Cref{sec:s-cost} describes the computational cost of the clipped gradients, of the head and of the accountant. We compare the methods in terms of the problem sizes (\cref{tab:s-complexity}) and the three accountants (\cref{tab:s-accountants}). We report the measured time and the operations of a run of \method and of the prior methods (\cref{tab:s-cost}), and the accuracy against these operations (\cref{fig:s-cost-accuracy}).
\item \Cref{sec:setup-details} completes the experimental setup. We list the further pretrained starts (\cref{tab:s-pretrained-starts}), the privacy parameters of every configuration (\cref{tab:s-privacy-parameters}) and the identities and images that a run draws from the private set (\cref{tab:s-images-drawn}). We also describe the differences of our reimplementations from the original works.
\item \Cref{sec:s-main-config} presents further experiments on the main configuration. We fine-tune with the ramp at smaller budgets, with other seeds and from a start pretrained on CASIA-WebFace (\cref{tab:s-main-config,tab:s-ramp-seeds,tab:s-real-ramp,fig:s-real-tracks}). We vary the seed, $\delta$, the clipping, the grouping and the loss of the base configuration (\cref{tab:s-seeds,tab:s-further-full}). We compute the privacy budget with a second accountant (\cref{tab:s-eps-delta}).
\item \Cref{sec:s-comparison} extends the comparison of the main paper to every benchmark. We report the prior methods on 2M and on 50k identities (\cref{tab:s-prior,tab:s-prior-50k}), the eight starts fine-tuned with the ramp (\cref{tab:s-full-k16,fig:s-roc-starts}) and five starts fine-tuned with $16{\times}4$ groups (\cref{tab:s-full-k4,fig:privacy-utility}). We also report the standard deviation of the accuracy over the ten folds (\cref{tab:s-fold-spread}) and the ten-fold accuracy along the private stage (\cref{fig:tracks-tenfold}).
\item \Cref{sec:s-design} extends the ablation of the DP design choices to every benchmark (\cref{tab:s-ablations-design}). We fine-tune three starts with groups of fixed size, with the swap and with the ramp (\cref{tab:s-schedule}). We also plot the gradient alignment of the heads (\cref{fig:alignment}), the swap and the ramp along the private stage (\cref{fig:s-swap-ramp}) and the ROC of four models fine-tuned from HyperFace (\cref{fig:s-roc-scores}).
\item \Cref{sec:s-settings} extends the ablation of the training settings to every benchmark (\cref{tab:s-ablations-setting}).
\item \Cref{sec:s-dynamics} reports the training dynamics of the private stage. We plot the loss, the gradients and the weights at every step (\cref{fig:s-loss-signal,fig:s-gradients,fig:s-weights}). We compare the ramp with the swap (\cref{fig:s-schedule}), three privacy budgets from two starts (\cref{fig:s-budget-records,fig:s-budget-tracks,fig:s-budget-records-hyper}) and two peak learning rates (\cref{fig:s-lr-records,fig:s-base-tracks}).
\end{itemize}

\section{Differential privacy preliminaries}
\label{sec:dp-prelim}
This section describes the background of Sec.~3 of the main paper in full, with the notation of that section.

\begingroup\setlength{\parskip}{0pt}%
\noindent\textbf{Pretraining and the private stage.} In DP training, a model is usually pretrained on public data and then fine-tuned on the private data to improve the accuracy~\cite{de2022unlocking, mehta2022large, kurakin2022toward}, and the DP guarantee holds only for the private data~\cite{tramer2024position}. \method pretrains the backbone $f_\theta$ on synthetic identities, which limits the identity leakage of the pretrained backbone to the identity leakage of the synthetic data. The pretraining is regular training without DP, and the private stage $\mathcal{M}$ takes the start $\theta_0$ as a constant, where $\theta_0$ is fixed before the first access to $D$. The guarantee of the private stage therefore holds for every start, and the pretraining can use any data that do not need a guarantee.

\noindent\textbf{Neighbors and post-processing.} Two training sets are neighbors when they differ by the addition or removal of one data element, where the data element is the unit of privacy accounting, such as an image or an identity. A randomized training algorithm $\mathcal{M}$ is $(\varepsilon,\delta)$-DP~\cite{dwork2006calibrating, dwork2014algorithmic} for that unit if, for every pair of neighbors $D$ and $D'$ and every set $S$ of parameters,
\begin{equation}
\Pr[\mathcal{M}(D) \in S] \le e^{\varepsilon} \Pr[\mathcal{M}(D') \in S] + \delta .
\label{eq:s-dp}
\end{equation}
The guarantee also holds for every output computed from $\theta_T$ without access to $D$, such as the embeddings that the trained backbone computes at deployment, since post-processing preserves DP~\cite{dwork2014algorithmic}.

\noindent\textbf{DP-SGD and the accountant.} DP-SGD~\cite{abadi2016deep} clips the gradient of each unit of a step to a norm of at most $C$ and adds Gaussian noise to the sum of the clipped gradients. The sensitivity of the sum is the largest change of the sum between two neighbors, and the clipping bounds the sensitivity by $C$ when each unit contributes one clipped gradient. The standard deviation of the noise is set to the noise multiplier $\sigma$ times the sensitivity. DP-SGD samples the units of a step independently at rate $q$, and each step is then a sampled Gaussian mechanism~\cite{mironov2019renyi}. The R\'enyi DP accountant~\cite{mironov2017renyi, mironov2019renyi} computes the privacy loss of each step from $q$ and $\sigma$ and adds the losses of the $T$ steps. The accountant converts the sum into the budget $\varepsilon$ at the chosen $\delta$~\cite{balle2020hypothesis}. The budget therefore depends only on $q$, $\sigma$, $T$ and $\delta$. The model, the loss and the clipped units can therefore change at the same budget, as long as the noise is scaled to the sensitivity of the sum.

\noindent\textbf{The unit of privacy accounting.} The original DP-SGD accounts the privacy loss per training sample. The guarantee of \cref{eq:s-dp} then holds for one sample of a class, which is one image of a person in FR. Under class-level DP, the unit of privacy accounting is the class with all of its samples. McMahan~\etal~\cite{mcmahan2018learning} refer to this notion as user-level DP, and they sample users in place of samples and clip one update per sampled user. Identity-level DP is class-level DP with the identity as the class. Two sets are then neighbors in \cref{eq:s-dp} when they differ by one identity with all images of that identity, which is the relation of the main paper.
\par\endgroup

\section{Implementation details}
\label{sec:implementation}
This section holds details of Secs.~4.2 and 4.3 of the main paper that the argument of the main paper does not need.

\begingroup\setlength{\parskip}{0pt}%
\noindent\textbf{Identities with a single image.} The $k$ draws of an identity with a single image are augmentations of that image. The positive score of that identity then measures the similarity between augmentations of one image, and the loss of that identity depends only on the negatives and on the augmentation.

\noindent\textbf{Gradient through the prototypes.} We backpropagate the loss of a group through the prototypes to the backbone. Every image of the group then also receives gradient through the prototypes that contain its embedding.

\noindent\textbf{The cap on a group.} We drop the identities with the largest identifiers beyond the cap of a group from the step.
\par\endgroup

\section{Proofs}
\label{sec:proofs}
This section proves the theorem and the proposition of the main paper and bounds the error of a prototype. The notation is that of Secs.~3 and~4 of the main paper. We restate the two noisy gradients of the main paper. DP-SGD on identities updates the parameters with
\begin{equation}
\tilde{\mathbf{g}}_t = \frac{1}{qN}\Big(\sum_{i \in B_t} \mathrm{clip}_C(\mathbf{g}_{i,t}) + \mathcal{N}(0, (C\sigma)^2 \mathbf{I})\Big) ,
\label{eq:supp-dpsgd}
\end{equation}
and \method updates the parameters with
\begin{equation}
\tilde{\mathbf{u}}_t = \frac{1}{G}\Big(\sum_{g=1}^{G_t} \mathrm{clip}_C(\mathbf{u}_{g,t}) + \mathcal{N}(0, (2C\sigma)^2 \mathbf{I})\Big) .
\label{eq:supp-update}
\end{equation}

\subsection{Sensitivity of a step}
The proof of the theorem needs the change of the sum of the clipped group gradients when one identity is added.
\begin{lemma}[Sensitivity]
\label{lem:sensitivity}
Assume hypotheses (ii) and (iii) of the theorem of the main paper. Let $D'$ be $D$ with one more identity $i$, and fix $\theta_{t-1}$, the sampling decisions and the image draws of all other identities. Let $F_t = \sum_{g} \mathrm{clip}_C(\mathbf{u}_{g,t})$ be the sum of the clipped group gradients of step $t$. If $i$ is not sampled at step $t$, then $F_t(D') = F_t(D)$. If $i$ is sampled, then $F_t(D')$ and $F_t(D)$ differ only in the clipped gradient of the group that contains $i$, also when the cap drops another identity of that group, and $\lVert F_t(D') - F_t(D) \rVert \le 2C$.
\end{lemma}
\begin{proof}
The group of an identity depends only on the identifier of that identity, on the images of that identity, on the step and on public quantities. Every identity other than $i$ therefore has the same group under $D$ and $D'$. The cap keeps the identities of a group with the smallest identifiers and drops the other identities of the group from the step, and the cap does not move an identity to another group. For fixed sampling decisions, the cap therefore drops the same identities under $D$ and $D'$ in every group other than the group $g^\ast$ of $i$, and $i$ displaces at most one identity of $g^\ast$. The displaced identity is not in a group under $D'$ and does not enter another clipped gradient. The backbone normalizes every image with its own features, and the loss of a group depends only on the images of that group. The clipped gradient of every group other than $g^\ast$ is therefore the same under $D$ and $D'$. The clipped gradient of group $g^\ast$ changes from $\mathbf{c}$ to $\mathbf{c}'$, both with a norm of at most $C$, and $\lVert \mathbf{c}' - \mathbf{c} \rVert \le \lVert \mathbf{c}' \rVert + \lVert \mathbf{c} \rVert \le 2C$. If $i$ is not sampled, the groups and the clipped gradients are the same under $D$ and $D'$.
\end{proof}

\subsection{Proof of the theorem}
\begin{mainthm}[Identity-level guarantee]
Assume that (i) every identity enters each step independently with probability $q$, (ii) the group of an identity depends only on a fixed identifier of that identity, optionally on the images of that identity, on the step and on public quantities, (iii) the images drawn for an identity depend only on that identity, and the gradient of a group depends on $D$ only through the images drawn for the identities of that group, and (iv) the divisor $G$, the cap and the values of $G_t$ and $k$ at every step are public. Then, for every $\delta \in (0,1)$, the parameters $\theta_T$ after $T$ updates with \cref{eq:supp-update} satisfy $(\varepsilon,\delta)$ identity-level DP, with $\varepsilon$ given by the R\'enyi DP accountant at $q$, $\sigma$ and $T$.
\end{mainthm}
\begin{proof}
The proof shows that one step of \method is a sampled Gaussian mechanism whose elements are the identities, and then composes the $T$ steps. The sampled Gaussian mechanism~\cite{mironov2019renyi} applies a function $\psi$ to a Poisson subsample $\mathcal{Z}$ of the data at rate $q$ and adds the noise $\mathcal{N}(\mathbf{0}, \sigma^2\mathbf{I})$. Let $\rho_\alpha(q,\sigma)$ be the bound of~\cite{mironov2019renyi} on the R\'enyi divergence of order $\alpha$ of this mechanism. The mechanism is $(\alpha, \rho_\alpha(q,\sigma))$-RDP under the addition or removal of one element whenever $\lVert \psi(\mathcal{Z} \cup \{z\}) - \psi(\mathcal{Z}) \rVert \le 1$ for every subsample $\mathcal{Z}$ and every element $z$.

\textit{Step 1, the image draws.} By hypothesis (iii), the images drawn for an identity depend only on that identity. We can therefore draw the images of every identity for every step in advance, independently of the sampling decisions, without changing the distribution of any output. We fix these draws.

\textit{Step 2, one step.} By hypothesis (i), the identities of a step are a Poisson subsample of the identities of $D$ at rate $q$. Fix the outputs of the previous steps, and with them $\theta_{t-1}$. The values of $G_t$ and $k$ and the cap are public by hypothesis (iv). By hypotheses (ii) and (iii), \cref{lem:sensitivity} holds for each of these values, for every set of other sampled identities and for every $\theta_{t-1}$. The function $\psi = F_t/(2C)$ therefore meets the condition of the sampled Gaussian mechanism when the elements of the data are the identities. The noise of \cref{eq:supp-update} has the standard deviation $2C\sigma$, and one step is therefore a sampled Gaussian mechanism with the noise multiplier $\sigma$. The division by the public constant $G$ and the update with momentum are post-processing.

\textit{Step 3, all steps.} Each step accesses $D$ only through its noisy sum, and the $T$ steps are therefore $(\alpha, T\rho_\alpha(q,\sigma))$-RDP by adaptive composition~\cite{mironov2017renyi}. The conversion of~\cite{balle2020hypothesis} gives the $(\varepsilon,\delta)$ of the accountant.

\textit{Step 4, averaging over the image draws.} The image draws have the same distribution under $D$ and $D'$, and the DP inequality is linear in the probabilities. The bound therefore also holds after averaging over the image draws.
\end{proof}

\subsection{Proof of the proposition}
\begin{mainprop}[Class centers under identity-level DP]
Train a classifier head with one class center $\mathbf{w}_i \in \mathbb{R}^d$ per identity with the DP-SGD of \cref{eq:supp-dpsgd} for $E$ epochs, with step sizes fixed before training and without rescaling of the noisy gradient. Let $\mathbf{a}_i$ be the part of the total change of $\mathbf{w}_i$ that comes from the clipped gradients of identity $i$, and let $\mathbf{n}_i$ be the part that comes from the noise. Then $\mathbb{E}\lVert \mathbf{a}_i \rVert \le \sigma^{-1}\sqrt{qE/d}\,\bigl(\mathbb{E}\lVert \mathbf{n}_i \rVert^2\bigr)^{1/2}$, with the expectation over the sampling of the identities and the noise.
\end{mainprop}
\begin{proof}
Let $\eta_t$ be the step size of step $t$. Step $t$ changes $\mathbf{w}_i$ by $-\eta_t$ times the coordinates of the noisy gradient of DP-SGD that belong to $\mathbf{w}_i$. The clipped gradient of identity $i$ has a norm of at most $C$ and enters step $t$ only if $i$ is sampled, which has probability $q$. With the divisor $qN$ of DP-SGD, this gives $\mathbb{E}\lVert \mathbf{a}_i \rVert \le \frac{C}{N}\sum_t \eta_t$. The noise on the $d$ coordinates of $\mathbf{w}_i$ is independent across the steps, which gives $\mathbb{E}\lVert \mathbf{n}_i \rVert^2 = \frac{\sigma^2 C^2 d}{q^2 N^2}\sum_t \eta_t^2$. The Cauchy--Schwarz inequality gives $\sum_t \eta_t \le (T\sum_t \eta_t^2)^{1/2}$, and $T = E/q$ gives the bound of the proposition. With momentum, the total change of $\mathbf{w}_i$ is a linear combination of the noisy gradients whose coefficients are fixed before training, and these coefficients take the place of the step sizes $\eta_t$. A rescaling of the noisy gradient makes the factor of a step depend on the noise of that step, and the proposition therefore excludes the rescaling.
\end{proof}

\subsection{Error of a prototype}
The prototype of Sec.~4.2 of the main paper estimates the direction of the mean embedding of an identity from $k$ images, and \cref{prop:prototype} bounds the error of this estimate.
\begin{proposition}[Prototypes and the mean embedding]
\label{prop:prototype}
Fix $\theta$ and an identity $i$. Let $\mathbf{r}_i$ be the mean of the embedding $\hat{\mathbf{x}}$ of an image drawn uniformly from $D_i$ with its augmentation, with $R_i = \lVert \mathbf{r}_i \rVert > 0$, and let $\bar{\boldsymbol{\mu}}_i = \mathbf{r}_i / R_i$. The prototype $\boldsymbol{\mu}_i$ of $k$ images drawn uniformly from $D_i$, with or without replacement, satisfies
\begin{equation}
\mathbb{E}\bigl[1 - \boldsymbol{\mu}_i^{\top}\bar{\boldsymbol{\mu}}_i\bigr] \le \frac{2(1 - R_i^2)}{k R_i^2} .
\label{eq:prototype-error}
\end{equation}
\end{proposition}
The quantity $R_i^2$ is the expected cosine between the embeddings of two images drawn independently from $D_i$. The bound decreases as $1/k$ and is below one for $R_i^2 > 2/(k+2)$. The positive prototype is the mean of $k-1$ images and satisfies the bound with $k-1$ in place of $k$.

\begin{proof}
Let $\bar{\mathbf{x}}$ be the mean of the $k$ embeddings, which gives $\boldsymbol{\mu}_i = \bar{\mathbf{x}}/\lVert \bar{\mathbf{x}} \rVert$. With replacement, the embeddings are independent with the mean $\mathbf{r}_i$ and a unit norm, and $\mathbb{E}\lVert \bar{\mathbf{x}} - \mathbf{r}_i \rVert^2 = (1 - R_i^2)/k$. Without replacement, the part of this variance that comes from the choice of the images decreases by the factor $(|D_i| - k)/(|D_i| - 1) \le 1$. For vectors $\mathbf{v}_1$ and $\mathbf{v}_2 \ne \mathbf{0}$, the triangle inequality gives
\begin{equation}
\begin{split}
\Bigl\lVert \frac{\mathbf{v}_1}{\lVert \mathbf{v}_1 \rVert} - \frac{\mathbf{v}_2}{\lVert \mathbf{v}_2 \rVert} \Bigr\rVert &\le \frac{\bigl|\lVert \mathbf{v}_2 \rVert - \lVert \mathbf{v}_1 \rVert\bigr|}{\lVert \mathbf{v}_2 \rVert} + \frac{\lVert \mathbf{v}_1 - \mathbf{v}_2 \rVert}{\lVert \mathbf{v}_2 \rVert} \\
&\le \frac{2\lVert \mathbf{v}_1 - \mathbf{v}_2 \rVert}{\lVert \mathbf{v}_2 \rVert} ,
\end{split}
\end{equation}
which also holds for $\mathbf{v}_1 = \mathbf{0}$ with any unit vector in place of its direction. We have $\lVert \boldsymbol{\mu}_i - \bar{\boldsymbol{\mu}}_i \rVert^2 = 2(1 - \boldsymbol{\mu}_i^{\top}\bar{\boldsymbol{\mu}}_i)$. Squaring the inequality with $\mathbf{v}_1 = \bar{\mathbf{x}}$ and $\mathbf{v}_2 = \mathbf{r}_i$ and taking the expectation therefore gives $2\,\mathbb{E}[1 - \boldsymbol{\mu}_i^{\top}\bar{\boldsymbol{\mu}}_i] \le 4\,\mathbb{E}\lVert \bar{\mathbf{x}} - \mathbf{r}_i \rVert^2 / R_i^2$, which is \cref{eq:prototype-error}. The positive prototype of an image uses the other $k-1$ draws of the identity. Averaged over the draw that is left out, these draws are a uniform sample of $k-1$ images from $D_i$, and the bound therefore holds with $k-1$ in place of $k$.
\end{proof}

\section{Computational cost}
\label{sec:s-cost}
This section describes the cost of a step of DP training in the clipped gradients, in the head and in the accountant. We compare the methods in terms of the problem sizes and report the measured time and the operations of the methods.

\begin{table*}[t]
\centering\scriptsize\setlength{\tabcolsep}{2.7pt}\renewcommand{\arraystretch}{0.85}
\caption{\textbf{Cost of a step in terms of the problem sizes.} $B_{\mathrm{id}}$ identities sampled per step, $k$ images per identity, $p$ identities per group, $c$ identities per client, $b$ images per local step of a client, $B_{\mathrm{im}}$ images per step, $N$ identities of the training set, $S$ sampled class centers, $d$ embedding dimension and $P$ parameters of the backbone. $F$ is the cost of a forward and a backward pass of one image through the backbone and $A$ the memory of the activations of one image. The time has a term for the backbone, a term for the scores of the loss and a term for the norm, the clipping and the sum of the gradients. A chunk of a fixed number of images or gradients counts as a constant. The groups and the clients are formed by the public hash and vary in size, and the counts that depend on their size are expectations.}
\label{tab:s-complexity}
\begin{tabular*}{\textwidth}{@{\extracolsep{\fill}}llrlll@{}}
\toprule
 & Unit of & Clipped & & & Noise values \\
Method & clipping & gradients & Time per step & Memory & per step \\
\midrule
\multicolumn{6}{@{}l}{\textit{Regular training without DP}} \\
\titlerule
CosFace~\cite{wang2018cosface} or ArcFace~\cite{deng2019arcface}, all class centers & none & none & $O(B_{\mathrm{im}}(F + Nd))$ & $O(P + Nd + B_{\mathrm{im}}(A + N))$ & none \\
CosFace or ArcFace, sampled class centers~\cite{an2022killing} & none & none & $O(B_{\mathrm{im}}(F + Sd))$ & $O(P + Nd + B_{\mathrm{im}}(A + S))$ & none \\
\blockrule
\multicolumn{6}{@{}l}{\textit{Training with DP}} \\
\titlerule
\method & group of $p$ identities & $B_{\mathrm{id}}/p$ & $O(B_{\mathrm{id}}k(F + pd) + B_{\mathrm{id}}P/p)$ & $O(P + pkA)$ & $P$ \\
SupCon~\cite{khosla2020supervised} & group of $p$ identities & $B_{\mathrm{id}}/p$ & $O(B_{\mathrm{id}}k(F + pkd) + B_{\mathrm{id}}P/p)$ & $O(P + pkA)$ & $P$ \\
User-wise DP-SGD~\cite{chua2024mind, charles2025learning}, all class centers & identity & $B_{\mathrm{id}}$ & $O(B_{\mathrm{id}}k(F + Nd) + B_{\mathrm{id}}P)$ & $O(P + Nd + kA)$ & $P + Nd$ \\
User-wise DP-SGD~\cite{chua2024mind, charles2025learning}, sampled centers & identity & $B_{\mathrm{id}}$ & $O(B_{\mathrm{id}}k(F + Sd) + B_{\mathrm{id}}P + Nd)$ & $O(P + Nd + kA)$ & $P + Nd$ \\
Zarei \etal~\cite{zarei2025privacy} & image & $B_{\mathrm{im}}$ & $O(B_{\mathrm{im}}(F + Nd))$ & $O(P + Nd + A)$ & $P + Nd$ \\
DP-FedEmb~\cite{xu2023learning} & client of $c$ identities & $B_{\mathrm{id}}/c$ & $O(B_{\mathrm{id}}k(F + cd) + B_{\mathrm{id}}kP/b)$ & $O(P + cd + bA)$ & $P$ \\
DP-GCL~\cite{li2026differentially} & group of $p$ identities & $B_{\mathrm{id}}/p$ & $O(B_{\mathrm{id}}k(F + pd) + B_{\mathrm{id}}P/p)$ & $O(P + pkA)$ & $P$ \\
DP-CLIP~\cite{huang2023safeguarding} & batch & 1 & $O(B_{\mathrm{id}}kF + B_{\mathrm{id}}^{2}d + P)$ & $O(P + B_{\mathrm{id}}kd + A)$ & $P$ \\
Logit-DP~\cite{kong2025differentially} & pairwise similarity & $B_{\mathrm{id}}(p{+}1)$ & $O(B_{\mathrm{id}}p(F + P))$ & $O(P + A)$ & $P$ \\
\bottomrule
\end{tabular*}
\end{table*}

\begin{table*}[t]
\centering\scriptsize\setlength{\tabcolsep}{2.7pt}\renewcommand{\arraystretch}{0.88}
\caption{\textbf{Accountants.} Mechanism of one step, composition over the $T$ steps, cost and measured time of one evaluation of $\varepsilon$ on one CPU core, and $\varepsilon$ at $\delta{=}4.85{\times}10^{-8}$, which is an upper bound for each accountant. PLD is the privacy loss distribution, $h$ the discretization interval, $R$ the range of the privacy loss of one step and $L \le TR/h$ the length of the Fourier transform. The first two rows account the 252 steps of \method at $q{=}0.01591$ and $\sigma{=}0.6694$, the third row the 8{,}066 steps of the method of Zarei~\etal\ with at most 4 images per identity.}
\label{tab:s-accountants}
\begin{tabular*}{\textwidth}{@{\extracolsep{\fill}}llllrr@{}}
\toprule
Accountant & Mechanism of a step & Composition & Cost of an evaluation & Time & $\varepsilon$ \\
\midrule
R\'enyi DP~\cite{mironov2017renyi, mironov2019renyi} & Poisson-subsampled Gaussian & sum of the R\'enyi divergences at 152 orders & one sum per order, independent of $T$ & 53~ms & 8.00 \\
PLD~\cite{koskela2020computing} & Poisson-subsampled Gaussian & Fourier transform of the discretized PLD & $O(R/h + L\log L)$ & 17.7~s & 6.98 \\
Group accountant~\cite{ganesh2024tight} & Gaussian mixture, one per number of sampled images & Fourier transform of the discretized PLD & $O(R/h + L\log L)$ & 30.9~s & 7.97 \\
\bottomrule
\end{tabular*}
\end{table*}

\begin{table*}[t]
\centering\scriptsize\setlength{\tabcolsep}{2.7pt}\renewcommand{\arraystretch}{0.84}
\caption{\textbf{Measured cost of a step and of a run.} Gradients per step, one per unit of clipping in the DP runs, images drawn per step, steps $T$, trainable parameters, median time per step on one RTX 3090, images processed per second, GPU-hours and floating-point operations (FLOPs) of a run. $^{\dagger}$: on one H100. $^{\ddagger}$: on a 40~GB slice of one H100. The FLOPs are the multiply-accumulate operations of the backbone and of the scores of the loss, with a backward pass counted as two forward passes. The gradients of Logit-DP are the expected pairwise similarities, and its images per second count each image once per similarity. The time per step of regular training is the batch size over the logged images per second.}
\label{tab:s-cost}
\begin{tabular*}{\textwidth}{@{\extracolsep{\fill}}lrrrrrrrr@{}}
\toprule
 & Gradients & Images & Steps & Trainable & Time per & Images & GPU-hours & FLOPs per \\
Configuration & per step & per step & $T$ & parameters (M) & step (s) & per second & per run & run ($10^{15}$) \\
\blockrule
\multicolumn{9}{@{}l}{\textit{\method on 2M identities (32k identities per step)}} \\
\titlerule
$8{\times}4$ & 4{,}096 & 131{,}072 & 252 & 43.59 & 458 & 286 & 32 & 625 \\
$16{\times}4$ & 2{,}048 & 131{,}072 & 252 & 43.59 & 417 & 314 & 29 & 625 \\
$32{\times}4$ & 1{,}024 & 131{,}072 & 252 & 43.59 & 468 & 280 & 33 & 834 \\
$16{\times}8$ & 2{,}048 & 262{,}144 & 252 & 43.59 & 913 & 287 & 64 & 1{,}667 \\
$16{\times}16$ & 2{,}048 & 524{,}288 & 252 & 43.59 & 1{,}785 & 294 & 125 & 3{,}334 \\
$16{\times}16$, ramp to $64{\times}16$ & 2{,}048 to 512 & 524{,}288 & 252 & 43.59 & 1{,}687 & 311 & 118 & 3{,}334 \\
$16{\times}4$, non-private (no clipping) & 2{,}048 & 131{,}072 & 252 & 43.59 & 402 & 326 & 28 & 625 \\
\blockrule
\multicolumn{9}{@{}l}{\textit{Prior methods on 2M identities, with \method at $16{\times}4$}} \\
\titlerule
Zarei \etal~\cite{zarei2025privacy}, one gradient per image & 4{,}096 & 4{,}096 & 8{,}066 & 1{,}098.26 & 22$^{\dagger}$ & 185 & 50 & 1{,}216 \\
User-wise DP-SGD~\cite{chua2024mind, charles2025learning}, sampled centers & 32{,}768 & 131{,}072 & 252 & 1{,}098.26 & 1{,}235 & 106 & 86 & 625 \\
DP-FedEmb~\cite{xu2023learning} & 1{,}024 & 131{,}072 & 252 & 43.59 & 233$^{\ddagger}$ & 563 & 16 & 627 \\
DP-FedEmb~\cite{xu2023learning}, original server update & 1{,}024 & 131{,}072 & 252 & 43.59 & 456 & 287 & 32 & 627 \\
DP-GCL~\cite{li2026differentially} & 2{,}048 & 131{,}072 & 252 & 43.59 & 386 & 340 & 27 & 625 \\
DP-GCL~\cite{li2026differentially}, temperature 0.1 & 2{,}048 & 131{,}072 & 252 & 43.59 & 383 & 342 & 27 & 625 \\
DP-CLIP~\cite{huang2023safeguarding} & 1 & 65{,}536 & 252 & 43.59 & 273 & 240 & 19 & 418 \\
DP-CLIP~\cite{huang2023safeguarding}, batch size 32 & 1 & 64 & 257{,}488 & 43.59 & 0.18$^{\ddagger}$ & 360 & 13 & 416 \\
Logit-DP~\cite{kong2025differentially} & 69{,}632 & 8{,}192 & 252 & 43.59 & 751 & 185 & 53 & 677 \\
\method, $16{\times}4$ & 2{,}048 & 131{,}072 & 252 & 43.59 & 417 & 314 & 29 & 625 \\
\blockrule
\multicolumn{9}{@{}l}{\textit{Regular training without DP on 2M identities, in mixed precision}} \\
\titlerule
CosFace~\cite{wang2018cosface}, sampled class centers~\cite{an2022killing} & 1 & 128 & 331{,}832 & 1{,}098.26 & 0.30 & 423 & 28 & 807 \\
\blockrule
\multicolumn{9}{@{}l}{\textit{Heads on 50k identities (800 identities per step)}} \\
\titlerule
User-wise DP-SGD~\cite{chua2024mind, charles2025learning}, CosFace head & 800 & 3{,}200 & 248 & 69.19 & 30 & 105 & 2.1 & 15.1 \\
\enspace ArcFace head & 800 & 3{,}200 & 248 & 69.19 & 31 & 105 & 2.1 & 15.1 \\
\enspace CosFace head, sampled centers & 800 & 3{,}200 & 248 & 69.19 & 32 & 101 & 2.2 & 15.1 \\
SupCon~\cite{khosla2020supervised}, $16{\times}4$ & 50 & 3{,}200 & 248 & 43.59 & 11 & 291 & 0.8 & 15.0 \\
\method, $16{\times}4$ & 50 & 3{,}200 & 248 & 43.59 & 9.6 & 333 & 0.7 & 15.0 \\
\bottomrule
\end{tabular*}

\end{table*}

\begin{figure*}[t]
\centering
\includegraphics[width=\textwidth]{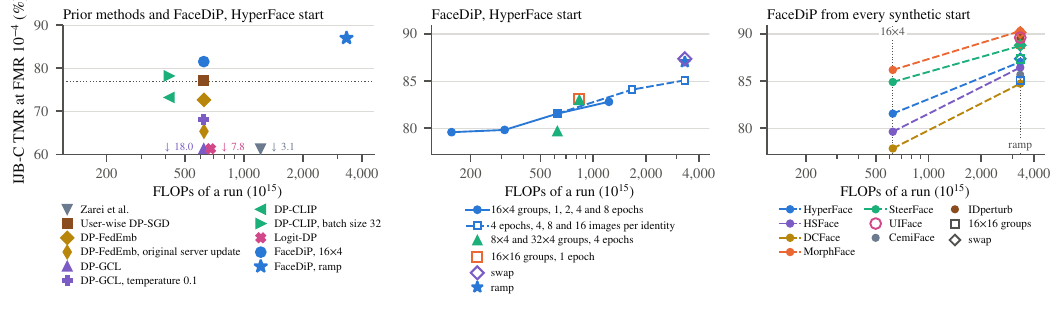}
\caption{\textbf{Accuracy against the operations of a run} (2M identities, $\varepsilon{=}8$). IJB-C TMR at FMR $10^{-4}$ against the floating-point operations (FLOPs) of the private stage. Left, the prior methods and \method from the HyperFace start, whose TMR is the dotted line. A method with a TMR below 60\% is drawn at the lower edge with its TMR printed. Middle, the runs of \method from the HyperFace start, with 1 to 8 epochs of the $16{\times}4$ groups, 8 to 32 identities per group, 4 to 16 images per identity, the $16{\times}16$ groups with one epoch, the swap and the ramp. Right, \method from every synthetic start with the $16{\times}4$ groups and with the ramp, joined by a dashed line for the five starts with both runs. The open squares and diamonds are the $16{\times}16$ groups and the swap of the three starts with these runs. The FLOPs are the multiply-accumulate operations of the backbone and of the scores of the loss, with a backward pass counted as two forward passes.}
\label{fig:s-cost-accuracy}
\end{figure*}

\begingroup\setlength{\parskip}{0pt}%
\noindent\textbf{Clipped gradients.} DP-SGD clips one gradient per unit of clipping and sums the clipped gradients of a step. A gradient of the IResNet-50~\cite{deng2019arcface} has 43.59M entries, which is 174~MB in single precision. The gradients of a step therefore cannot be stored together. We compute the gradient of one unit with one backward pass, clip this gradient and add the result to the sum of the step. The trainers of \method, of user-wise DP-SGD and of DP-GCL therefore take one backward pass per unit, whereas regular training takes one backward pass per batch. \method has $G = B_{\mathrm{id}}/p$ groups per step, 2{,}048 in the base configuration, each with $p\,k$ images. User-wise DP-SGD has one unit per identity, 32{,}768 per step, each with $k$ images. The method of Zarei~\etal\ has one unit per image. We compute the norms of these gradients with ghost clipping~\cite{li2022large}, which does not store the gradient of the head per image. Logit-DP clips one gradient per pairwise similarity. A step of \method keeps the weights, the momentum, one gradient and the sum of the step, each of the size of the trainable parameters, and the activations of one group. This memory does not depend on $B_{\mathrm{id}}$. The prototypes of \method couple the images of a group. We therefore embed the images of a group without gradients, evaluate the loss on these embeddings and backpropagate through the backbone in chunks of 128 images. We use this procedure where a group has 128 or more images in expectation, and one forward and one backward pass per group elsewhere. The gradient of a group is exact with both procedures, since the backbone has no batch statistics. The peak GPU memory is 10.5~GB for the ramp and 10.9~GB for $16{\times}4$ groups.

\noindent\textbf{Head and loss.} A classifier head stores one class center per identity. The head has 1{,}054.67M parameters on 2M identities, which is 4.2~GB in single precision, against 43.59M parameters for the backbone. Our trainers hold three to four tensors of this size for the weights, the optimizer and the clipped sum. The softmax of an image scores the embedding against every class center. A step of user-wise DP-SGD then computes $B_{\mathrm{id}} k N$ scores, $2.7{\times}10^{11}$ at our sizes, against $2.4{\times}10^{6}$ for PrototypeFace. The noise of a step is drawn for every class center. Sampling 5{,}000 class centers per step on 2M identities reduces the softmax to 5{,}001 scores per image. The noise is still drawn for every class center, since every class center is a trainable parameter. The margin of CosFace and of ArcFace changes only the score of the true class and therefore does not change this cost. PrototypeFace does not store a head. The prototypes of a group are the mean embeddings of the identities of the group. An image is scored against these prototypes, at most 96 with the cap of the ramp. The number of scores of PrototypeFace per image therefore does not depend on $N$. Our trainer of the groups of fixed size pads the scores of an image to $N$ columns, which adds $N$ element operations and $N$ stored values per image and no inner product, whereas the trainer of the ramp keeps the columns of the group. SupCon and the contrastive losses of DP-GCL and DP-CLIP score the pairs of images of a group or of a batch.

\noindent\textbf{Comparison of the methods.} We compare the time and the memory of a step of each method in terms of the problem sizes (\cref{tab:s-complexity}). Every method passes $B_{\mathrm{id}}k$ images through the backbone, except for Logit-DP, which passes two images for each pairwise similarity of a group. The methods differ in the scores of the loss, in the clipped gradients and in the noise. Regular training with CosFace or ArcFace computes $Nd$ operations per image for the scores and stores the $Nd$ parameters of the head. Sampling $S$ class centers reduces the scores to $Sd$ operations per image, whereas the memory still holds the $Nd$ parameters. User-wise DP-SGD and the method of Zarei~\etal\ train this head with DP and add $Nd$ noise values per step, with or without sampled class centers. PrototypeFace computes $pd$ operations per image and does not store a head. A group is a part of the sampled identities, which are a part of the training set, and therefore $p \le B_{\mathrm{id}} \le N$. The scores of PrototypeFace therefore cost at most the scores of CosFace or ArcFace, and the memory and the noise of \method are those of the backbone for every $N$. \method obtains this cost because the prototypes are computed from the images of the group at every step.

\noindent The norm, the clipping and the sum of a clipped gradient run over all trainable parameters. This term is $B_{\mathrm{id}}P/p$ for \method and for DP-GCL, $B_{\mathrm{id}}P$ for user-wise DP-SGD and $B_{\mathrm{id}}pP$ for Logit-DP. A sampled identity has at least one image, and therefore $B_{\mathrm{id}} \le B_{\mathrm{im}}$. Clipping per image, as in the method of Zarei~\etal, therefore takes at least as many clipped gradients as clipping per identity, whereas clipping per group takes $p$ times fewer. A pass through the backbone uses every parameter, and therefore $P \le F$. The term of the clipped gradients of \method is then at most the term of the backbone. DP-CLIP clips one gradient per step and scores every pair of the batch, which is $B_{\mathrm{id}}^{2}d$ operations. The scores of \method cost $B_{\mathrm{id}}kpd$ operations, which is less whenever a step has more than $k$ groups. \method, DP-GCL and DP-FedEmb have a time, a memory and a noise that do not depend on $N$ and a time that is linear in $B_{\mathrm{id}}$. The loss of DP-CLIP is quadratic in $B_{\mathrm{id}}$, the classifier heads depend on $N$ in time, memory and noise, and Logit-DP takes $p{+}1$ backward passes per drawn image.

\noindent\textbf{Accountant.} We compare the three accountants of the paper in \cref{tab:s-accountants}. The R\'enyi DP accountant computes the R\'enyi divergence of one step at each of 152 orders and multiplies this divergence by the number of steps. The time of an evaluation therefore does not depend on $T$ and is 53~ms on one CPU core. The conversion of the divergence to $(\varepsilon,\delta)$ is an upper bound. The PLD accountant discretizes the privacy loss distribution of a step with an interval $h$ and composes the $T$ steps with one Fourier transform, whose length is at most proportional to $T/h$. This accountant gives a smaller $\varepsilon$ for the same mechanism, 6.98 against 8.00, and takes 17.7~s per evaluation at $h{=}10^{-4}$. The group accountant~\cite{ganesh2024tight} of the method of Zarei~\etal\ replaces the Gaussian of a step with a mixture of Gaussians. The mixture has one Gaussian for each number of images of a person in the batch. This accountant converts the sampling of images into a budget per identity. One evaluation over 8{,}066 steps takes 30.9~s. The bisection for the noise multiplier of this method takes 31 evaluations. Since \method samples identities, the accountant of the sampled Gaussian mechanism gives the budget per identity without a conversion. Our trainers solve the noise multiplier by a bisection of 61 evaluations at the start of every segment of a run and evaluate $\varepsilon$ at every logged step. The cost of the accountant is therefore negligible against the GPU-hours of a run.

\noindent\textbf{Measured cost.} We take the time per step of every run on one GPU from the training logs (\cref{tab:s-cost}). \method processes 280 to 314 images per second on 2M identities on an RTX 3090, with 4, 8 and 16 images per identity. The time of a run of \method is therefore proportional to the images processed, 29 GPU-hours for the base configuration and 118 GPU-hours for the ramp. Regular training with CosFace and sampled class centers processes 423 images per second on this GPU in mixed precision, whereas the DP runs use single precision. The non-private run, which computes the gradients of the groups without clipping, takes 402~s per step, within the 400 to 417~s of the runs with clipping. The time per sampled identity of the $16{\times}4$ groups is 12.0~ms on 50k identities and 12.7~ms on 2M identities. User-wise DP-SGD processes 106 images per second on 2M identities, a third of \method. A step of user-wise DP-SGD computes 16 times as many gradients, each from the 4 images of one identity. The classifier heads on 50k identities take 30 to 32~s per step, against 9.6~s for PrototypeFace.

\noindent\textbf{Operations.} We also count the floating-point operations (FLOPs) of every run, which do not depend on the GPU (\cref{tab:s-cost}). One forward pass of the IResNet-50 takes $6.31{\times}10^{9}$ multiply-accumulate operations per image. We count a backward pass as two forward passes. The count includes the scores of the loss and omits the norms, the clipping, the sum and the noise of the gradients. \method with the $16{\times}4$ groups, user-wise DP-SGD, DP-FedEmb and DP-GCL take one forward and one backward pass per image, which is $6.3{\times}10^{17}$ FLOPs for the 33.0M images of a run. These methods therefore take nearly the same operations, whereas their time on an RTX 3090 ranges from 27 to 86 GPU-hours. The procedure in chunks of 128 images adds one forward pass per image, which gives $3.3{\times}10^{18}$ FLOPs for the ramp. DP-CLIP also embeds every image once without gradients. The method of Zarei~\etal\ takes one forward and two backward passes per image with ghost clipping. The scores against the 2M class centers are 14\% of the operations of this method. Logit-DP embeds every drawn image without gradients and takes a forward and a backward pass of two images for each pairwise similarity, 52 forward passes per drawn image in expectation.

\noindent\textbf{Accuracy against operations.} We plot the IJB-C TMR at FMR $10^{-4}$ of the runs at $\varepsilon{=}8$ against their FLOPs (\cref{fig:s-cost-accuracy}). The TMR of \method with the $16{\times}4$ groups is the highest of the methods that take $6.3{\times}10^{17}$ FLOPs from the HyperFace start. DP-CLIP takes two thirds of these operations, with a lower TMR at both batch sizes. The method of Zarei~\etal\ and Logit-DP take more operations, with a TMR below 10\%. The TMR of \method from HyperFace increases with the epochs and with the images per identity, from 79.57\% with one epoch to 85.08\% with the $16{\times}16$ groups. \method with the $16{\times}4$ groups and one epoch takes a quarter of the operations of the base configuration, with a higher TMR than every prior method. The TMR increases with the identities per group at 4 images per identity, from 79.65\% for the $8{\times}4$ groups to 82.98\% for the $32{\times}4$ groups. The $16{\times}16$ groups with one epoch give a higher TMR than the $16{\times}4$ groups with 8 epochs, at two thirds of the operations. The swap and the ramp take the same operations as the $16{\times}16$ groups, with a higher TMR for each of the three starts with these runs. The TMR with the ramp is also higher than with the $16{\times}4$ groups for each of the five synthetic starts with both runs, at 5.3 times the operations.
\par\endgroup

\section{Details of the experimental setup}
\label{sec:setup-details}
This section gives the settings of the experiments that the setup of the main paper does not state.

\begin{table*}[t]
\centering\scriptsize\setlength{\tabcolsep}{2.7pt}\renewcommand{\arraystretch}{0.86}
\caption{\textbf{Further pretrained starts.} Ten-fold accuracy, TMR (\%) at FMR from $10^{-3}$ to $10^{-5}$ on IJB-B and to $10^{-6}$ on IJB-C, and EER (\%).}
\label{tab:s-pretrained-starts}
\begin{tabular*}{\textwidth}{@{\extracolsep{\fill}}lrrrrrrrrrrrrrrr@{}}
\toprule
 & \multicolumn{6}{c}{Ten-fold accuracy (\%)} & \multicolumn{4}{c}{IJB-B (\%)} & \multicolumn{5}{c}{IJB-C (\%)} \\
\cmidrule(lr){2-7}\cmidrule(lr){8-11}\cmidrule(l){12-16}
 & LFW & CFP-FP & AgeDB & CPLFW & XQLFW & RFW & $10^{-3}$ & $10^{-4}$ & $10^{-5}$ & EER $\downarrow$ & $10^{-3}$ & $10^{-4}$ & $10^{-5}$ & $10^{-6}$ & EER $\downarrow$ \\
\csname @@input\endcsname table/gen_appa_starts.tex 
\bottomrule
\end{tabular*}
\end{table*}

\begin{table*}[tp]
\centering\scriptsize\setlength{\tabcolsep}{4.5pt}\renewcommand{\arraystretch}{0.84}
\caption{\textbf{Privacy parameters.} Sampling rate, number of steps, noise multiplier, sensitivity in terms of the clipping bound $C$, $(\varepsilon,\delta)$ and number of trainable parameters of each configuration. The unit of privacy accounting is the identity unless the row states otherwise. A run without noise has no $\delta$, which the table marks with N/A.}
\label{tab:s-privacy-parameters}
\begin{tabular}{@{}lrrrrrrr@{}}
\toprule
 & Sampling & Steps & Noise & & Budget & & Trainable \\
Configuration & rate $q$ & $T$ & multiplier $\sigma$ & Sensitivity & $\varepsilon$ & $\delta$ & parameters (M) \\
\blockrule
\multicolumn{8}{@{}l}{\textit{Group shape $p{\times}k$ and schedule (2M identities, 4 epochs, 32k identities per step, $\varepsilon{=}8$)}} \\
\titlerule
$8{\times}4$ & 0.01591 & 252 & 0.6694 & $2C$ & 8.000 & \smash{$4.9{\times}10^{-8}$} & 43.59 \\
$16{\times}4$ (base configuration) & 0.01591 & 252 & 0.6694 & $2C$ & 8.000 & \smash{$4.9{\times}10^{-8}$} & 43.59 \\
$32{\times}4$ & 0.01591 & 252 & 0.6694 & $2C$ & 8.000 & \smash{$4.9{\times}10^{-8}$} & 43.59 \\
$16{\times}8$ & 0.01591 & 252 & 0.6694 & $2C$ & 8.000 & \smash{$4.9{\times}10^{-8}$} & 43.59 \\
$16{\times}16$ & 0.01591 & 252 & 0.6694 & $2C$ & 8.000 & \smash{$4.9{\times}10^{-8}$} & 43.59 \\
$16{\times}16$, ramp or swap to $64{\times}16$ & 0.01591 & 252 & 0.6694 & $2C$ & 8.000 & \smash{$4.9{\times}10^{-8}$} & 43.59 \\
\blockrule
\multicolumn{8}{@{}l}{\textit{Privacy budget (2M identities, 4 epochs, 32k identities per step)}} \\
\titlerule
$16{\times}4$, $\varepsilon{=}0.5$ & 0.01591 & 252 & 2.7425 & $2C$ & 0.500 & \smash{$4.9{\times}10^{-8}$} & 43.59 \\
$16{\times}4$, $\varepsilon{=}1$ & 0.01591 & 252 & 1.6491 & $2C$ & 1.000 & \smash{$4.9{\times}10^{-8}$} & 43.59 \\
$16{\times}4$, $\varepsilon{=}2$ & 0.01591 & 252 & 1.1558 & $2C$ & 2.000 & \smash{$4.9{\times}10^{-8}$} & 43.59 \\
$16{\times}4$, $\varepsilon{=}4$ & 0.01591 & 252 & 0.8682 & $2C$ & 4.000 & \smash{$4.9{\times}10^{-8}$} & 43.59 \\
$16{\times}4$, $\varepsilon{=}32$ & 0.01591 & 252 & 0.4049 & $2C$ & 32.000 & \smash{$4.9{\times}10^{-8}$} & 43.59 \\
$16{\times}4$, $\varepsilon{=}\infty$ (clipping, no noise) & 0.01591 & 252 & 0.0000 & $2C$ & $\infty$ & N/A & 43.59 \\
\startrule
$16{\times}16$, ramp to $64{\times}16$, $\varepsilon{=}1$ & 0.01591 & 252 & 1.6491 & $2C$ & 1.000 & $4.9{\times}10^{-8}$ & 43.59 \\
$16{\times}16$, ramp to $64{\times}16$, $\varepsilon{=}2$ & 0.01591 & 252 & 1.1558 & $2C$ & 2.000 & \smash{$4.9{\times}10^{-8}$} & 43.59 \\
$16{\times}16$, ramp to $64{\times}16$, $\varepsilon{=}4$ & 0.01591 & 252 & 0.8682 & $2C$ & 4.000 & \smash{$4.9{\times}10^{-8}$} & 43.59 \\
$16{\times}16$, ramp to $64{\times}16$, $\varepsilon{=}\infty$ (clipping, no noise) & 0.01591 & 252 & 0.0000 & $2C$ & $\infty$ & N/A & 43.59 \\
\blockrule
\multicolumn{8}{@{}l}{\textit{Choice of $\delta$ ($16{\times}4$, 2M identities, 4 epochs, 32k identities per step, $\varepsilon{=}8$)}} \\
\titlerule
$\delta{=}10^{-5}$ & 0.01591 & 252 & 0.5962 & $2C$ & 8.000 & \smash{$1.0{\times}10^{-5}$} & 43.59 \\
$\delta{=}10^{-6}$ & 0.01591 & 252 & 0.6295 & $2C$ & 8.000 & \smash{$1.0{\times}10^{-6}$} & 43.59 \\
$\delta{=}10^{-9}$ & 0.01591 & 252 & 0.7159 & $2C$ & 8.000 & \smash{$1.0{\times}10^{-9}$} & 43.59 \\
$\delta{=}10^{-12}$ & 0.01591 & 252 & 0.7895 & $2C$ & 8.000 & \smash{$1.0{\times}10^{-12}$} & 43.59 \\
\blockrule
\multicolumn{8}{@{}l}{\textit{Fixed clipping threshold $C$ ($16{\times}4$, 2M identities, 4 epochs, 32k identities per step, $\varepsilon{=}8$)}} \\
\titlerule
$C{=}29$ & 0.01591 & 252 & 0.6694 & $2C$ & 8.000 & \smash{$4.9{\times}10^{-8}$} & 43.59 \\
$C{=}58$ & 0.01591 & 252 & 0.6694 & $2C$ & 8.000 & \smash{$4.9{\times}10^{-8}$} & 43.59 \\
$C{=}116$ & 0.01591 & 252 & 0.6694 & $2C$ & 8.000 & \smash{$4.9{\times}10^{-8}$} & 43.59 \\
\blockrule
\multicolumn{8}{@{}l}{\textit{Epochs and identities per step (2M identities, $\varepsilon{=}8$)}} \\
\titlerule
$16{\times}4$, 1 epoch, 8k per step & 0.00398 & 251 & 0.5222 & $2C$ & 8.000 & \smash{$4.9{\times}10^{-8}$} & 43.59 \\
$16{\times}4$, 2 epochs, 16k per step & 0.00795 & 252 & 0.5816 & $2C$ & 8.000 & \smash{$4.9{\times}10^{-8}$} & 43.59 \\
$16{\times}4$, 8 epochs, 64k per step & 0.03182 & 248 & 0.8144 & $2C$ & 8.000 & \smash{$4.9{\times}10^{-8}$} & 43.59 \\
$16{\times}16$, 1 epoch, 8k per step & 0.00398 & 251 & 0.5222 & $2C$ & 8.000 & \smash{$4.9{\times}10^{-8}$} & 43.59 \\
\blockrule
\multicolumn{8}{@{}l}{\textit{Private identities $N$ ($16{\times}4$, 4 epochs)}} \\
\titlerule
50k, 200k or 1M identities, $\varepsilon{=}8$ & 0.01600 & 248 & 0.6693 & $2C$ & 8.000 & \smash{$4.9{\times}10^{-8}$} & 43.59 \\
50k, 200k or 1M identities, $\varepsilon{=}\infty$ (clipping, no noise) & 0.01600 & 248 & 0.0000 & $2C$ & $\infty$ & N/A & 43.59 \\
\blockrule
\multicolumn{8}{@{}l}{\textit{Trainable parameters ($16{\times}4$, 2M identities, 1 epoch and 8k identities per step unless stated)}} \\
\titlerule
Last stage and embedding layer, $\varepsilon{=}8$ & 0.00398 & 251 & 0.5222 & $2C$ & 8.000 & \smash{$4.9{\times}10^{-8}$} & 25.97 \\
Embedding layer, $\varepsilon{=}8$ & 0.00398 & 251 & 0.5222 & $2C$ & 8.000 & \smash{$4.9{\times}10^{-8}$} & 12.85 \\
Biases only, $\varepsilon{=}8$ & 0.00398 & 251 & 0.5222 & $2C$ & 8.000 & \smash{$4.9{\times}10^{-8}$} & 0.02 \\
\blockrule
\multicolumn{8}{@{}l}{\textit{Backbone ($16{\times}4$, 2M identities, 1 epoch, 8k identities per step, $\varepsilon{=}8$)}} \\
\titlerule
IResNet-34 & 0.00398 & 251 & 0.5222 & $2C$ & 8.000 & \smash{$4.9{\times}10^{-8}$} & 34.14 \\
IResNet-100 & 0.00398 & 251 & 0.5222 & $2C$ & 8.000 & \smash{$4.9{\times}10^{-8}$} & 65.16 \\
ViT-T & 0.00398 & 251 & 0.5222 & $2C$ & 8.000 & \smash{$4.9{\times}10^{-8}$} & 19.14 \\
ViT-S & 0.00398 & 251 & 0.5222 & $2C$ & 8.000 & \smash{$4.9{\times}10^{-8}$} & 76.02 \\
\blockrule
\multicolumn{8}{@{}l}{\textit{Prior methods (2M identities and $\varepsilon{=}8$ unless stated)}} \\
\titlerule
Zarei \etal~\cite{zarei2025privacy}, at most 4 images per identity & 0.00051 & 8{,}066 & 0.5940 & $C$ & 8.000 & \smash{$4.9{\times}10^{-8}$} & 1{,}098.26 \\
User-wise DP-SGD~\cite{chua2024mind, charles2025learning}, 50k identities & 0.01600 & 248 & 0.6693 & $C$ & 8.000 & \smash{$4.9{\times}10^{-8}$} & 69.19 \\
\enspace without noise, $\varepsilon{=}\infty$ & 0.01600 & 248 & 0.0000 & $C$ & $\infty$ & N/A & 69.19 \\
User-wise DP-SGD~\cite{chua2024mind, charles2025learning}, sampled centers & 0.01591 & 252 & 0.6694 & $C$ & 8.000 & \smash{$4.9{\times}10^{-8}$} & 1{,}098.26 \\
DP-FedEmb~\cite{xu2023learning} & 0.01591 & 252 & 0.6694 & $2C$ & 8.000 & \smash{$4.9{\times}10^{-8}$} & 43.59 \\
DP-GCL~\cite{li2026differentially} & 0.01591 & 252 & 0.6694 & $2C$ & 8.000 & \smash{$4.9{\times}10^{-8}$} & 43.59 \\
DP-CLIP~\cite{huang2023safeguarding} & 0.01591 & 252 & 0.6694 & $2C$ & 8.000 & \smash{$4.9{\times}10^{-8}$} & 43.59 \\
DP-CLIP~\cite{huang2023safeguarding}, batch size 32 & 0.00002 & 257{,}488 & 0.3813 & $2C$ & 8.000 & \smash{$4.9{\times}10^{-8}$} & 43.59 \\
Logit-DP~\cite{kong2025differentially} & 0.00199 & 252 & 0.4781 & $2C$ & 8.000 & \smash{$4.9{\times}10^{-8}$} & 43.59 \\
\blockrule
\multicolumn{8}{@{}l}{\textit{Other settings on 50k identities}} \\
\titlerule
Zarei \etal~\cite{zarei2025privacy}, at most 4 images per identity & 0.02097 & 194 & 1.2230 & $C$ & 8.000 & \smash{$4.9{\times}10^{-8}$} & 69.19 \\
Zarei \etal~\cite{zarei2025privacy}, all images, accounted per image & 0.00393 & 194 & 0.4810 & $C$ & 7.953 & \smash{$1.0{\times}10^{-6}$} & 69.19 \\
\bottomrule
\end{tabular}

\end{table*}

\begin{table*}[t]
\centering\scriptsize\setlength{\tabcolsep}{3.2pt}\renewcommand{\arraystretch}{0.84}
\caption{\textbf{Identities and images drawn from the private set.} Share of the private identities drawn at least once, number of images drawn and share of distinct images among the images of the private set, for one run. The expected values are those of the stated number of epochs. We obtain the simulated values by running the sampler of each run on the number of images of each private identity.}
\label{tab:s-images-drawn}
\begin{tabular}{@{}lrrrrrrrrrr@{}}
\toprule
 & \multicolumn{4}{c}{Sampling} & \multicolumn{2}{c}{Expected} & \multicolumn{4}{c}{Simulated} \\
\cmidrule(lr){2-5}\cmidrule(lr){6-7}\cmidrule(l){8-11}
 & & Steps & Identities & Images per & Identities & Images & Identities & Distinct & Images & Draws per \\
Configuration & Epochs & $T$ & per step & identity $k$ & drawn (\%) & drawn (M) & drawn (\%) & images (\%) & drawn (M) & identity \\
\blockrule
\multicolumn{11}{@{}l}{\textit{Group shape $p{\times}k$ and schedule (2M identities, 4 epochs, 32k identities per step)}} \\
\titlerule
$8{\times}4$, $16{\times}4$, $32{\times}4$ & 4 & 252 & 32{,}768 & 4 & 98.2 & 33.0 & 98.2 & 41.4 & 33.0 & 4.01 \\
$16{\times}8$ & 4 & 252 & 32{,}768 & 8 & 98.2 & 65.9 & 98.2 & 58.2 & 66.1 & 4.01 \\
$16{\times}16$ (fixed, ramp or swap to $64{\times}16$) & 4 & 252 & 32{,}768 & 16 & 98.2 & 131.8 & 98.2 & 74.3 & 132.2 & 4.01 \\
\blockrule
\multicolumn{11}{@{}l}{\textit{Epochs and identities per step (2M identities)}} \\
\titlerule
$16{\times}4$, 1 epoch, 8k per step & 1 & 251 & 8{,}192 & 4 & 63.2 & 8.2 & 63.2 & 15.5 & 8.2 & 1.00 \\
$16{\times}4$, 2 epochs, 16k per step & 2 & 252 & 16{,}384 & 4 & 86.5 & 16.5 & 86.6 & 26.6 & 16.5 & 2.01 \\
$16{\times}4$, 8 epochs, 64k per step & 8 & 248 & 65{,}536 & 4 & 100.0 & 65.9 & 100.0 & 58.1 & 65.0 & 7.89 \\
$16{\times}16$, 1 epoch, 8k per step & 1 & 251 & 8{,}192 & 16 & 63.2 & 33.0 & 63.2 & 35.6 & 32.9 & 1.00 \\
\blockrule
\multicolumn{11}{@{}l}{\textit{Private identities $N$ ($16{\times}4$, 4 epochs)}} \\
\titlerule
50k identities & 4 & 248 & 800 & 4 & 98.2 & 0.8 & 98.2 & 41.0 & 0.8 & 3.97 \\
200k identities & 4 & 248 & 3{,}200 & 4 & 98.2 & 3.2 & 98.2 & 41.1 & 3.2 & 3.96 \\
1M identities & 4 & 248 & 16{,}000 & 4 & 98.2 & 16.0 & 98.2 & 41.2 & 15.9 & 3.97 \\
\blockrule
\multicolumn{11}{@{}l}{\textit{Prior methods (2M identities unless stated)}} \\
\titlerule
Zarei \etal~\cite{zarei2025privacy}, at most 4 images per identity & 4.1 & 8{,}066 & 4{,}093 & 1.00 & 100.0 & 33.0 & 100.0 & 18.6 & 33.0 & 16.03 \\
User-wise DP-SGD~\cite{chua2024mind, charles2025learning}, 50k identities & 4 & 248 & 800 & 4 & 98.2 & 0.8 & 98.2 & 41.0 & 0.8 & 3.97 \\
User-wise DP-SGD~\cite{chua2024mind, charles2025learning}, sampled centers & 4 & 252 & 32{,}768 & 4 & 98.2 & 33.0 & 98.2 & 41.4 & 33.0 & 4.01 \\
DP-FedEmb~\cite{xu2023learning} & 4 & 252 & 32{,}768 & 4 & 98.2 & 33.0 & 98.2 & 41.4 & 33.0 & 4.01 \\
DP-GCL~\cite{li2026differentially} & 4 & 252 & 32{,}768 & 4 & 98.2 & 33.0 & 98.2 & 41.4 & 33.0 & 4.01 \\
DP-CLIP~\cite{huang2023safeguarding} & 4 & 252 & 32{,}768 & 2 & 98.2 & 16.5 & 98.2 & 26.7 & 16.5 & 4.01 \\
DP-CLIP~\cite{huang2023safeguarding}, batch size 32 & 4 & 257{,}488 & 32 & 2 & 98.2 & 16.5 & 98.2 & 26.7 & 16.5 & 4.00 \\
Logit-DP~\cite{kong2025differentially} & 0.5 & 252 & 4{,}096 & 2 & 39.3 & 2.1 & 39.5 & 4.6 & 2.1 & 0.50 \\
\blockrule
\multicolumn{11}{@{}l}{\textit{Other settings on 50k identities}} \\
\titlerule
Zarei \etal~\cite{zarei2025privacy}, at most 4 images per identity & 4.1 & 194 & 3{,}972 & 1.03 & 100.0 & 0.8 & 100.0 & 18.4 & 0.8 & 15.41 \\
Zarei \etal~\cite{zarei2025privacy}, all images & 0.8 & 194 & 3{,}701 & 1.11 & 98.4 & 0.8 & 98.4 & 53.4 & 0.8 & 14.36 \\
\bottomrule
\end{tabular}

\end{table*}

\begingroup\setlength{\parskip}{0pt}%
\noindent\textbf{Private data and starts.} We count a median of 11 images per identity and a maximum of 2{,}621 in WebFace42M~\cite{zhu2021webface260m}. The eight synthetic sets have 50 to 64 images per identity. The images of the synthetic sets are aligned as the crops of WebFace42M. We list the start pretrained on CASIA-WebFace and the starts with other normalization layers in \cref{tab:s-pretrained-starts}. The eight synthetic starts are the first rows of the blocks of \cref{tab:s-full-k16}. We pretrain the start on CASIA-WebFace~\cite{yi2014learning} with CosFace for 40 epochs, as the synthetic starts. We pretrain the IResNet-34, IResNet-100, ViT-T and ViT-S starts in the same way on HyperFace, the ViTs with AdamW. These starts are the first rows of the backbone blocks of \cref{tab:s-ablations-setting}. The IResNets use group normalization~\cite{wu2018group} and the ViTs~\cite{dosovitskiy2021image} use layer normalization~\cite{ba2016layer}. A random start has no pretraining.

\noindent\textbf{Private stage.} An epoch is $N/B_{\mathrm{id}}$ steps, one expected draw per identity, where $B_{\mathrm{id}} = qN$ is the expected number of identities per step. The optimizer is SGD with a momentum of 0.9 and a weight decay of $5{\times}10^{-4}$. The learning rate has a warm-up over the first 2.5\% of the steps and then decays linearly to 5\% of the peak rate. The only augmentation is a horizontal flip with probability 0.5. We rescale the noisy gradient to a norm of at most 5 before each update, which is post-processing and does not change the budget. The cap is 24 identities per group in the base configuration and 96 in the ramp. A run without noise, written $\varepsilon{=}\infty$, keeps the Poisson sampling and the clipping and sets $\sigma{=}0$. A non-private run keeps the sampler and the loss of \method and omits the clipping and the noise. Neither run has a DP guarantee. Every run without a stated seed uses seed 42.

\noindent\textbf{Configurations.} The main configuration of the paper is the ramp, which grows the groups from $16{\times}16$ to $64{\times}16$ and processes 131.8M images per run. We fine-tune each of the eight synthetic starts and the start pretrained on CASIA-WebFace with the ramp. The base configuration with $16{\times}4$ groups processes a quarter of these images. We use the base configuration only as a fast setting for the ablations and for the comparison with the prior methods at equal compute. We run the swap, which increases $p$ at once, as an ablation of the schedule, to observe the accuracy and the training dynamics after a sudden increase of $p$. We therefore run the base configuration at other budgets only from HyperFace, HSFace, DCFace, MorphFace and SteerFace, and the swap only from HyperFace, MorphFace and SteerFace.

\noindent\textbf{Privacy parameters.} We list the sampling rate, the number of steps, the noise multiplier, the sensitivity, the budget and the number of trainable parameters of every configuration in \cref{tab:s-privacy-parameters}. The privacy parameters do not depend on the group shape, on the schedule or on the fixed clipping threshold. A run that changes only the loss, the head, the learning rate, the seed or the start has the privacy parameters of the row with its sampling and budget. A run without noise has $\sigma{=}0$ and no finite budget, and the table marks the $\delta$ of such a run with N/A. The noise multiplier decreases from 2.74 at $\varepsilon{=}0.5$ to 0.40 at $\varepsilon{=}32$. The sampling rate increases with the number of epochs at about 250 steps. The noise multiplier therefore increases from 0.52 at 1 epoch to 0.81 at 8 epochs. The subsets of 50k, 200k and 1M identities use a $B_{\mathrm{id}}$ of 800, 3{,}200 and 16{,}000, which gives $q{=}0.016$ and 248 steps. The sensitivity is $C$ for user-wise DP-SGD and for the method of Zarei~\etal, which clip one gradient per identity or per image, and $2C$ for every other configuration. For the method of Zarei~\etal, the sampling rate and the sensitivity refer to images. The run of this method with a budget per image uses $\delta{=}10^{-6}$, the value of the original work, at which the noise multiplier of 0.48 gives $\varepsilon{=}7.95$. On 50k identities, this method runs 194 steps of 4{,}096 images. DP-CLIP at batch size 32 samples 32 identities per step and therefore runs 257{,}488 steps. The trainable parameters range from 0.02M to 1{,}098.26M.

\noindent\textbf{Identities and images drawn.} \Cref{tab:s-images-drawn} shows how much of the private set of 42.5M images a run draws. The number of images drawn counts every draw, so that an image drawn in two steps counts twice. The draws per identity are the mean number of steps in which an identity is drawn. A run of the base configuration draws 98.2\% of the private identities at least once and 41.4\% of the images of the private set. The share of distinct images increases to 58.2\% at $k{=}8$ and to 74.3\% at $k{=}16$. A run of one epoch draws 63.2\% of the identities, whereas a run of 8 epochs draws 100.0\%. The shares on the subsets of 50k to 1M identities are within 0.4\% of the shares on the full set. DP-CLIP draws 2 images per identity and 26.7\% of the images. Logit-DP runs for half an epoch at 4{,}096 identities per step and therefore draws 39.5\% of the identities. The method of Zarei~\etal\ samples images from a set with at most 4 images per identity for a budget per identity and with all images for a budget per image. For this method, \cref{tab:s-images-drawn} counts an identity as drawn in a step when one of its images is drawn, and an epoch is one pass over this set. The images per identity of this method are the mean number of images of a drawn identity in a step. With this cap, the method draws 18.6\% of the images of the 2M identities.

\noindent\textbf{Group-size schedule.} We increase $p$ from 16 to 64 at fixed $k{=}16$, at once at step 92 of 252 in the swap and geometrically over epochs 2 and 3 in the ramp. The noise divisor stays at $G_1 = 2{,}048$, the group count at $p{=}16$, which leaves the noise per step and the budget at those of $16{\times}16$. The later phase therefore equals a run at $p{=}64$ with a quarter of the learning rate, under SGD without momentum or weight decay. The schedule runs otherwise share the settings of the $16{\times}16$ runs, including the peak learning rate of 0.1. We save the backbone of each schedule run every 4 steps. The evaluation of the saved models on every benchmark gives the track of each score against the training step.

\noindent\textbf{Ablations.} We change one setting of the base configuration at a time in the ablations of the main paper, or the epochs together with $B_{\mathrm{id}}$ at a fixed step count. The identity-count ablation runs on nested subsets of 50k, 200k and 1M identities drawn with a public seed, with $B_{\mathrm{id}}$ scaled to $q{=}0.016$ and with the $\delta$ of the full set. The head ablation runs on the 50k subset, the learning-rate ablation runs from the SteerFace start, and the trained-parameter and backbone ablations run for one epoch at $B_{\mathrm{id}} = 8{,}192$. The ArcFace head~\cite{deng2019arcface} of the head ablation uses a scale of 64 and a margin of 0.5. The CosFace head with sampled centers scores each identity against 5{,}000 sampled class centers. SupCon~\cite{khosla2020supervised} is the supervised contrastive loss on the images of a group, without prototypes or a margin. The temperature $\tau$ of SupCon is $1/64$, the inverse of the scale of \method, or 0.1.

\noindent\textbf{Evaluation.} We report the ten-fold accuracy on LFW~\cite{huang2007labeled}, CFP-FP~\cite{sengupta2016frontal}, AgeDB-30~\cite{moschoglou2017agedb}, CPLFW~\cite{zheng2018cross}, XQLFW~\cite{knoche2021cross} and RFW~\cite{wang2019racial}, and the true match rate (TMR) at a false match rate (FMR) and the equal error rate (EER) on IJB-B~\cite{whitelam2017iarpa} and IJB-C~\cite{maze2018iarpa}. The RFW value is the mean over its four race subsets, and CPLFW is evaluated on the pairs of the InsightFace evaluation set.

\noindent\textbf{Tables.} The tables on every benchmark report the ten-fold accuracy on the six evaluation datasets and the EER on IJB-B and IJB-C. They report the TMR at FMR from $10^{-3}$ to $10^{-5}$ on IJB-B and to $10^{-6}$ on IJB-C. Gray marks a value of a fine-tuned model that is worse than the pretrained start of the block. Bold marks the best private model of each column in the block. \Cref{tab:s-seeds} reports the average of the six ten-fold accuracies, the TMR at FMR $10^{-4}$ and the EER on IJB-C. The change against the row marked ref.\ is given in brackets, in blue when the value is better.

\noindent\textbf{Compared methods.} The unit of privacy accounting of DP-FedEmb~\cite{xu2023learning} acts on users, and a local head is trained per client of 32 users. The unit of privacy accounting of Zarei~\etal~\cite{zarei2025privacy} acts on images, and an ArcFace head is trained with DP-SAT~\cite{park2023differentially}. These two original works start from an ImageNet model, DP-FedEmb on the synthetic DigiFace~\cite{bae2023digiface} identities and Zarei~\etal\ on BUPT-Balancedface. Our reimplementation of DP-FedEmb differs from the original work in the following: $k{=}4$ images per sampled identity and step in place of all images of the identity, clients formed by the Poisson sampling and the public hash of \method at the same $q$, $T$ and $\sigma$, the add-or-remove relation with sensitivity $2C$ per client in place of the substitute-one relation of the original work, and the server update of \method, with automatic clipping~\cite{bu2023automatic} and SGD with momentum at the peak learning rate of 0.1, in place of the fixed clipping threshold and the server learning rate of the original work. Our reimplementation of DP-GCL~\cite{li2026differentially} keeps the loss, one clipped gradient per group and the group size of 16, which counts identities in our reimplementation and samples in the original work. It differs from the original work in the following: the positive pair is two images of an identity in place of an image and its augmentation, the groups are formed by the public hash with a public divisor in place of a random division of the batch, and SGD from the HyperFace start in place of Adam and a ResNet-18 trained from scratch. Our reimplementation of DP-CLIP~\cite{huang2023safeguarding} clips one gradient per step for the whole batch, as the original work. It differs in the following: the pair is two images of an identity with one shared encoder in place of an image and its text, the noise has the standard deviation $2C\sigma$ for the sensitivity $2C$ in place of $C\sigma$, and one pair per identity gives 16.5M images processed, half of the other methods. Our reimplementation of Zarei~\etal\ differs from the original work in the following: at most 4 images per identity, chosen by a public hash of the image, the noise multiplier solved for a per-person $\varepsilon{=}8$ with the group accountant~\cite{ganesh2024tight}, and 8{,}066 steps of 4{,}096 images, since the original work does not state a training length.

\noindent\textbf{Further methods and variants.} DP-FedEmb with the server update of the original work clips the client updates at a fixed threshold of 0.255, the median norm of the client updates over 30 steps without noise. This run uses a constant server learning rate of 0.2 without weight decay, without the rescaling of the noisy gradient and without the flip. User-wise DP-SGD~\cite{chua2024mind, charles2025learning} clips one gradient per identity. We train it with a CosFace classifier head, with noise on every class center, with automatic clipping and with the optimizer of \method. The softmax of an identity on 2M identities runs over the class center of this identity and 5{,}000 class centers sampled once per step from a public seed. DP-GCL at a temperature of 0.1 differs from our DP-GCL only in the temperature, which is $1/\sqrt{2}$ in the original work. DP-CLIP at batch size 32 uses the optimizer of the original work, AdamW at a constant learning rate of $10^{-5}$, with the identity draws and the images of our DP-CLIP. Logit-DP~\cite{kong2025differentially} draws 2 images per identity and clips one gradient for each pairwise similarity of a group, 256 for a group of 16 identities. A group of 16 identities therefore processes 512 images, 32 per identity. We sample 4{,}096 identities per step for the 33.0M images processed of the $16{\times}4$ run. The groups of a step differ in size, and a run processes about 35.1M images from 2.1M images drawn.

\noindent\textbf{Models of regular training.} The reference of the main paper is an IResNet-50 with batch normalization~\cite{ioffe2015batch}, trained with CosFace for 40 epochs on WebFace4M. The ArcFace IR-100 is the model released with Arc2Face~\cite{papantoniou2024arc2face}. We also train the SteerFace start for one epoch on WebFace42M without DP, with a CosFace head and about 41{,}000 sampled class centers per step~\cite{an2022killing}.
\par\endgroup

\sectiontopfloat{\begin{table*}[t]
\centering\scriptsize\setlength{\tabcolsep}{2.7pt}\renewcommand{\arraystretch}{0.86}
\caption{\textbf{\method with the ramp at smaller privacy budgets} ($16{\times}16$ groups with the ramp to $64{\times}16$, 2M identities, 4 epochs, 132M images processed). Ten-fold accuracy, TMR (\%) at FMR from $10^{-3}$ to $10^{-5}$ on IJB-B and to $10^{-6}$ on IJB-C, and EER (\%). Gray: worse than the pretrained start. Bold: the best private model of each column in the block.}
\label{tab:s-main-config}
\begin{tabular*}{\textwidth}{@{\extracolsep{\fill}}lrrrrrrrrrrrrrrr@{}}
\toprule
 & \multicolumn{6}{c}{Ten-fold accuracy (\%)} & \multicolumn{4}{c}{IJB-B (\%)} & \multicolumn{5}{c}{IJB-C (\%)} \\
\cmidrule(lr){2-7}\cmidrule(lr){8-11}\cmidrule(l){12-16}
 & LFW & CFP-FP & AgeDB & CPLFW & XQLFW & RFW & $10^{-3}$ & $10^{-4}$ & $10^{-5}$ & EER $\downarrow$ & $10^{-3}$ & $10^{-4}$ & $10^{-5}$ & $10^{-6}$ & EER $\downarrow$ \\
\csname @@input\endcsname table/gen_appf_main.tex 
\bottomrule
\end{tabular*}
\end{table*}
}
\section{Evidence for the main configuration}%
\label{sec:s-main-config}
This section tests the ramp at smaller privacy budgets, with other seeds and from a start pretrained on real data. It also tests the choices behind the privacy guarantee and the loss, which are the value of $\delta$, the accountant, the clipping, the grouping, the margin and the scale.

\begin{table*}[t]
\centering\scriptsize\setlength{\tabcolsep}{2.7pt}\renewcommand{\arraystretch}{0.86}
\caption{\textbf{Seeds of \method with the ramp} ($16{\times}16$ groups with the ramp to $64{\times}16$, 2M identities, 4 epochs, 132M images processed, $\varepsilon{=}8$). Ten-fold accuracy, TMR (\%) at FMR from $10^{-3}$ to $10^{-5}$ on IJB-B and to $10^{-6}$ on IJB-C, and EER (\%). Gray: worse than the pretrained start. Bold: the best private model of each column in the block.}
\label{tab:s-ramp-seeds}
\begin{tabular*}{\textwidth}{@{\extracolsep{\fill}}lrrrrrrrrrrrrrrr@{}}
\toprule
 & \multicolumn{6}{c}{Ten-fold accuracy (\%)} & \multicolumn{4}{c}{IJB-B (\%)} & \multicolumn{5}{c}{IJB-C (\%)} \\
\cmidrule(lr){2-7}\cmidrule(lr){8-11}\cmidrule(l){12-16}
 & LFW & CFP-FP & AgeDB & CPLFW & XQLFW & RFW & $10^{-3}$ & $10^{-4}$ & $10^{-5}$ & EER $\downarrow$ & $10^{-3}$ & $10^{-4}$ & $10^{-5}$ & $10^{-6}$ & EER $\downarrow$ \\
\csname @@input\endcsname table/gen_appf_ramp_seeds.tex 
\bottomrule
\end{tabular*}
\end{table*}

\begin{table*}[t]
\centering\scriptsize\setlength{\tabcolsep}{2.7pt}\renewcommand{\arraystretch}{0.86}
\caption{\textbf{\method with the ramp from a start pretrained on real data} ($16{\times}16$ groups with the ramp to $64{\times}16$, 2M identities, 4 epochs, 132M images processed, $\varepsilon{=}8$). Ten-fold accuracy, TMR (\%) at FMR from $10^{-3}$ to $10^{-5}$ on IJB-B and to $10^{-6}$ on IJB-C, and EER (\%). Gray: worse than the pretrained start.}
\label{tab:s-real-ramp}
\begin{tabular*}{\textwidth}{@{\extracolsep{\fill}}lrrrrrrrrrrrrrrr@{}}
\toprule
 & \multicolumn{6}{c}{Ten-fold accuracy (\%)} & \multicolumn{4}{c}{IJB-B (\%)} & \multicolumn{5}{c}{IJB-C (\%)} \\
\cmidrule(lr){2-7}\cmidrule(lr){8-11}\cmidrule(l){12-16}
 & LFW & CFP-FP & AgeDB & CPLFW & XQLFW & RFW & $10^{-3}$ & $10^{-4}$ & $10^{-5}$ & EER $\downarrow$ & $10^{-3}$ & $10^{-4}$ & $10^{-5}$ & $10^{-6}$ & EER $\downarrow$ \\
\csname @@input\endcsname table/gen_appf_real.tex 
\bottomrule
\end{tabular*}
\end{table*}

\begin{figure*}[t]
\centering
\includegraphics[width=\textwidth]{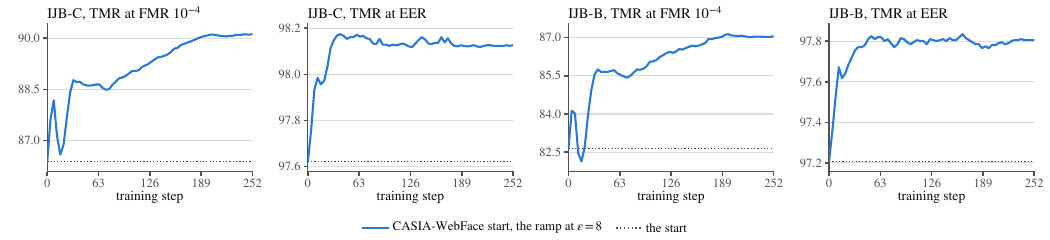}
\caption{\textbf{Accuracy along the private stage from the CASIA-WebFace start} (IResNet-50, $16{\times}16$ groups with the ramp to $64{\times}16$, 2M identities, 4 epochs, $\varepsilon{=}8$). TMR (\%) at FMR $10^{-4}$ and at the EER operating point ($1-$EER) on IJB-C and IJB-B against the training step. Dotted: the start.}
\label{fig:s-real-tracks}
\end{figure*}

\begin{table*}[t]
\centering\scriptsize\setlength{\tabcolsep}{2.5pt}\renewcommand{\arraystretch}{0.86}
\caption{\textbf{Seeds of the base configuration.} Average ten-fold accuracy over LFW, CFP-FP, AgeDB, CPLFW, XQLFW and RFW, TMR at FMR $10^{-4}$ and EER on \mbox{IJB-C}. In brackets: change against the row marked ref., blue if better.}
\label{tab:s-seeds}
\begin{minipage}{0.6\textwidth}
\begin{tabular*}{\linewidth}{@{}l@{\hspace{5pt}}l@{\extracolsep{\fill}}r@{\extracolsep{0pt}\hspace{1.5pt}}l@{\extracolsep{\fill}}r@{\extracolsep{0pt}\hspace{1.5pt}}l@{\extracolsep{\fill}}r@{\extracolsep{0pt}\hspace{1.5pt}}l@{}}
\toprule
 & & \multicolumn{2}{c}{Average} & \multicolumn{4}{c}{IJB-C (\%)} \\
\cmidrule(l){5-8}
Start & Configuration & \multicolumn{2}{c}{acc. (\%)} & \multicolumn{2}{c}{$10^{-4}$} & \multicolumn{2}{c}{EER $\downarrow$} \\
\blockrule
\multicolumn{8}{@{}l}{\textit{Seed ($16{\times}4$, 2M identities, 4 epochs, $\varepsilon{=}8$)}} \\
\titlerule
\multirow{4}{*}{HyperFace} & Pretrained & 85.44 & \scalebox{0.8}{\textcolor{black!45}{(ref.)}} & 76.89 & \scalebox{0.8}{\textcolor{black!45}{(ref.)}} & 4.42 & \scalebox{0.8}{\textcolor{black!45}{(ref.)}} \\
 & Seed 42 & 90.90 & \scalebox{0.8}{\textcolor{fdblue}{($+$5.46)}} & 81.54 & \scalebox{0.8}{\textcolor{fdblue}{($+$4.65)}} & 2.39 & \scalebox{0.8}{\textcolor{fdblue}{($-$2.03)}} \\
 & Seed 43 & 90.91 & \scalebox{0.8}{\textcolor{fdblue}{($+$5.47)}} & 81.52 & \scalebox{0.8}{\textcolor{fdblue}{($+$4.63)}} & 2.35 & \scalebox{0.8}{\textcolor{fdblue}{($-$2.07)}} \\
 & Seed 44 & 90.94 & \scalebox{0.8}{\textcolor{fdblue}{($+$5.50)}} & 81.64 & \scalebox{0.8}{\textcolor{fdblue}{($+$4.75)}} & 2.37 & \scalebox{0.8}{\textcolor{fdblue}{($-$2.05)}} \\
\bottomrule
\end{tabular*}

\end{minipage}
\end{table*}

\begin{table*}[t]
\centering\scriptsize\setlength{\tabcolsep}{2.7pt}\renewcommand{\arraystretch}{0.86}
\caption{\textbf{Value of $\delta$, clipping, grouping and loss on every benchmark.} Each row changes one setting of the base configuration. Ten-fold accuracy, TMR (\%) at FMR from $10^{-3}$ to $10^{-5}$ on IJB-B and to $10^{-6}$ on IJB-C, and EER (\%). Gray: worse than the pretrained start. Bold: the best private model of each column in the block.}
\label{tab:s-further-full}
\begin{tabular*}{\textwidth}{@{\extracolsep{\fill}}lrrrrrrrrrrrrrrr@{}}
\toprule
 & \multicolumn{6}{c}{Ten-fold accuracy (\%)} & \multicolumn{4}{c}{IJB-B (\%)} & \multicolumn{5}{c}{IJB-C (\%)} \\
\cmidrule(lr){2-7}\cmidrule(lr){8-11}\cmidrule(l){12-16}
 & LFW & CFP-FP & AgeDB & CPLFW & XQLFW & RFW & $10^{-3}$ & $10^{-4}$ & $10^{-5}$ & EER $\downarrow$ & $10^{-3}$ & $10^{-4}$ & $10^{-5}$ & $10^{-6}$ & EER $\downarrow$ \\
\csname @@input\endcsname table/gen_appf_further.tex 
\bottomrule
\end{tabular*}
\end{table*}

\begin{table*}[t]
\centering\scriptsize\setlength{\tabcolsep}{6pt}\renewcommand{\arraystretch}{0.86}
\caption{\textbf{Privacy budget of the trained models at other values of $\delta$.} $\varepsilon$ of the R\'enyi DP accountant and of the PLD accountant for $q{=}0.01591$, $\sigma{=}0.6694$ and $T{=}252$, the parameters of the base configuration.}
\label{tab:s-eps-delta}
\begin{tabular}{@{}lrr@{}}
\toprule
 & \multicolumn{2}{c}{$\varepsilon$} \\
\cmidrule(l){2-3}
$\delta$ & RDP accountant & PLD accountant \\
\midrule
$10^{-5}$ & 5.75 & 4.80 \\
$10^{-6}$ & 6.74 & 5.75 \\
$4.85{\times}10^{-7}$ ($1/N$) & 7.04 & 6.05 \\
$4.85{\times}10^{-8}$ ($0.1/N$, our value) & 8.00 & 6.98 \\
$10^{-9}$ & 9.56 & 8.52 \\
$10^{-10}$ & 10.48 & 9.42 \\
$10^{-12}$ & 12.26 & 11.18 \\
\bottomrule
\end{tabular}

\end{table*}

\begingroup\setlength{\parskip}{0pt}%
\noindent\textbf{Privacy budget of the ramp.} To test whether the ramp also improves the start at smaller budgets, we fine-tune the HyperFace start with the ramp at $\varepsilon{=}2$ and $4$ (\cref{tab:s-main-config}). The TMR at FMR $10^{-4}$ on IJB-C increases and the EER decreases with each larger budget. The private model at $\varepsilon{=}2$ exceeds the start by 8.75\% at this operating point. This model also exceeds the $16{\times}4$ groups at $\varepsilon{=}8$ at this operating point, with four times the images processed. The private model exceeds the start in every column at each of the three budgets.

\noindent\textbf{Seeds.} We repeat the ramp with two more seeds from the IDperturb start, which has the smallest gain at FMR $10^{-4}$ in \maintab{tab:starts} (\cref{tab:s-ramp-seeds}). The three private models all exceed the start at FMR $10^{-4}$ on IJB-C, by 0.09\% to 0.27\%. The three models end below the start at FMR $10^{-5}$ on IJB-B and at FMR $10^{-5}$ and $10^{-6}$ on IJB-C. Each of the three models reduces the EER on IJB-C from 2.48\% to 1.83\%. We also repeat the base configuration, the $16{\times}4$ groups, with two more seeds from the HyperFace start (\cref{tab:s-seeds}). The TMR at FMR $10^{-4}$ of the three seeds differs by at most 0.18\% with the ramp and by at most 0.12\% with the base configuration. The average ten-fold accuracy and the EER of the three seeds of the base configuration differ by at most 0.04\%.

\noindent\textbf{Start pretrained on real data.} To test whether the ramp also improves a start pretrained on real data, we fine-tune an IResNet-50 pretrained on CASIA-WebFace~\cite{yi2014learning} with the ramp (\cref{tab:s-real-ramp}). The private model exceeds this start by 3.74\% at FMR $10^{-4}$ on IJB-C. The gain is largest at FMR $10^{-6}$ on IJB-C, where the TMR increases from 56.10\% to 74.73\%. The AgeDB accuracy is the only value below the start. We save the model of this run every 4 steps, and the TMR at FMR $10^{-4}$ on IJB-C is above the start at every saved model (\cref{fig:s-real-tracks}). This TMR on IJB-B is below the start at 2 of the 63 saved models, both within the first 16 steps. The TMR at the EER operating point is above the start at every saved model on IJB-B and IJB-C.

\noindent\textbf{Value of $\delta$.} We choose $\delta$ as 1/10th of the inverse identity count of the full private set in every run with a budget per identity. To test how this choice changes the accuracy, we repeat the base configuration at four other values of $\delta$ from $10^{-5}$ to $10^{-12}$ (\cref{tab:s-further-full}). We solve the noise multiplier again for $\varepsilon{=}8$ at each value. A smaller $\delta$ requires a larger noise multiplier, which increases from 0.60 at $\delta{=}10^{-5}$ to 0.79 at $\delta{=}10^{-12}$ (\cref{tab:s-privacy-parameters}). The TMR at FMR $10^{-4}$ on IJB-C stays within 0.72\% of the base configuration over these seven orders of magnitude. Every run exceeds the start at this operating point.

\noindent\textbf{Accountant.} The base configuration and the ramp at $\varepsilon{=}8$ share the sampling rate, the noise multiplier and the number of steps. To show how the budget of these runs depends on $\delta$ and on the accountant, we compute $\varepsilon$ for these parameters at seven values of $\delta$ with two accountants (\cref{tab:s-eps-delta}). The first accountant is the R\'enyi DP accountant with which we calibrate the noise of every run of \method. The second accountant is the privacy loss distribution (PLD) accountant of the \texttt{dp\_accounting} library, version 0.6.0. It composes the 252 steps of the Poisson-subsampled Gaussian mechanism under the add-or-remove relation on persons, with a discretization interval of $10^{-4}$. The PLD accountant gives a smaller $\varepsilon$ than the R\'enyi DP accountant at every $\delta$, 6.98 against 8.00 at the $\delta$ of our runs. Every budget of \method in the paper is the value of the R\'enyi DP accountant.

\noindent\textbf{Clipping.} The base configuration uses automatic clipping, which normalizes every group gradient to a norm below $C$. To compare with the clipping of the original DP-SGD, we clip the group gradients at a fixed threshold $C$ of 29, 58 and 116 (\cref{tab:s-further-full}). The median norm of a group gradient before clipping is 58 in the last epoch of the base configuration. We divide the learning rate by $C$ and multiply the weight decay and the largest norm of the noisy gradient by $C$. A step in which every group gradient is clipped then equals a step of the base configuration. The run at $C{=}29$ ends within 0.04\% of the base configuration in the TMR at FMR $10^{-4}$ and in the EER on IJB-C. The TMR at FMR $10^{-4}$ decreases with a larger threshold, by 1.13\% at $C{=}116$.

\noindent\textbf{Grouping.} To test whether the public hash reduces the accuracy, we divide the sampled identities of each step at random into groups of 16 identities, as in DP-GCL~\cite{li2026differentially} (\cref{tab:s-further-full}). Removing one identity then moves other identities to other groups. The bound of $2C$ on the sensitivity therefore does not hold for this run, which has no DP guarantee. We report this run only to compare the accuracy. The run with random groups ends within 0.26\% of the base configuration in the TMR at FMR $10^{-4}$ and in the EER on IJB-C.

\noindent\textbf{Margin and scale.} PrototypeFace uses a margin of $m{=}0.4$ and a scale of $s{=}64$ in the base configuration. We repeat the base configuration with a margin of 0.2, without a margin and with a scale of 32 (\cref{tab:s-further-full}). A margin of 0.2 gives a higher TMR than the margin of 0.4 at every reported FMR on IJB-B and IJB-C, by 1.50\% at FMR $10^{-4}$ on IJB-C. Removing the margin or halving the scale reduces this TMR.
\par\endgroup

\sectiontopfloat{\begin{table*}[t]
\centering\scriptsize\setlength{\tabcolsep}{2.7pt}\renewcommand{\arraystretch}{0.86}
\caption{\textbf{Prior methods and \method on 2M identities at equal budget and compute, and regular training without DP, on every benchmark.} Ten-fold accuracy, TMR (\%) at FMR from $10^{-3}$ to $10^{-5}$ on IJB-B and to $10^{-6}$ on IJB-C, and EER (\%). Gray: worse than the pretrained start. Bold: the best private model of each column in the block.}
\label{tab:s-prior}
\begin{tabular*}{\textwidth}{@{\extracolsep{\fill}}lrrrrrrrrrrrrrrr@{}}
\toprule
 & \multicolumn{6}{c}{Ten-fold accuracy (\%)} & \multicolumn{4}{c}{IJB-B (\%)} & \multicolumn{5}{c}{IJB-C (\%)} \\
\cmidrule(lr){2-7}\cmidrule(lr){8-11}\cmidrule(l){12-16}
 & LFW & CFP-FP & AgeDB & CPLFW & XQLFW & RFW & $10^{-3}$ & $10^{-4}$ & $10^{-5}$ & EER $\downarrow$ & $10^{-3}$ & $10^{-4}$ & $10^{-5}$ & $10^{-6}$ & EER $\downarrow$ \\
\csname @@input\endcsname table/gen_appe_prior.tex 
\bottomrule
\end{tabular*}
\end{table*}
}
\section{Comparison of methods and starts}%
\label{sec:s-comparison}
This section extends the comparison of the main paper to every benchmark, to further settings of the prior methods and to models trained without DP.

\begin{table*}[t]
\centering\scriptsize\setlength{\tabcolsep}{2.7pt}\renewcommand{\arraystretch}{0.86}
\caption{\textbf{Prior methods and \method on 50k identities at equal compute on every benchmark.} Ten-fold accuracy, TMR (\%) at FMR from $10^{-3}$ to $10^{-5}$ on IJB-B and to $10^{-6}$ on IJB-C, and EER (\%). Gray: worse than the pretrained start. Bold: the best private model of each column in the block.}
\label{tab:s-prior-50k}
\begin{tabular*}{\textwidth}{@{\extracolsep{\fill}}lrrrrrrrrrrrrrrr@{}}
\toprule
 & \multicolumn{6}{c}{Ten-fold accuracy (\%)} & \multicolumn{4}{c}{IJB-B (\%)} & \multicolumn{5}{c}{IJB-C (\%)} \\
\cmidrule(lr){2-7}\cmidrule(lr){8-11}\cmidrule(l){12-16}
 & LFW & CFP-FP & AgeDB & CPLFW & XQLFW & RFW & $10^{-3}$ & $10^{-4}$ & $10^{-5}$ & EER $\downarrow$ & $10^{-3}$ & $10^{-4}$ & $10^{-5}$ & $10^{-6}$ & EER $\downarrow$ \\
\csname @@input\endcsname table/gen_appe_prior50k.tex 
\bottomrule
\end{tabular*}
\end{table*}

\begin{table*}[t]
\centering\scriptsize\setlength{\tabcolsep}{2.7pt}\renewcommand{\arraystretch}{0.86}
\caption{\textbf{\method from the eight synthetic starts on every benchmark} ($16{\times}16$ ramped to $64{\times}16$, 2M identities, 4 epochs, 132M images processed, $\varepsilon{=}8$). Ten-fold accuracy, TMR (\%) at FMR from $10^{-3}$ to $10^{-5}$ on IJB-B and to $10^{-6}$ on IJB-C, and EER (\%). Gray: worse than the pretrained start.}
\label{tab:s-full-k16}
\begin{tabular*}{\textwidth}{@{\extracolsep{\fill}}lrrrrrrrrrrrrrrr@{}}
\toprule
 & \multicolumn{6}{c}{Ten-fold accuracy (\%)} & \multicolumn{4}{c}{IJB-B (\%)} & \multicolumn{5}{c}{IJB-C (\%)} \\
\cmidrule(lr){2-7}\cmidrule(lr){8-11}\cmidrule(l){12-16}
 & LFW & CFP-FP & AgeDB & CPLFW & XQLFW & RFW & $10^{-3}$ & $10^{-4}$ & $10^{-5}$ & EER $\downarrow$ & $10^{-3}$ & $10^{-4}$ & $10^{-5}$ & $10^{-6}$ & EER $\downarrow$ \\
\csname @@input\endcsname table/gen_appe_k16.tex 
\bottomrule
\end{tabular*}
\end{table*}

\begin{figure*}[t]
\centering
\includegraphics[width=\textwidth]{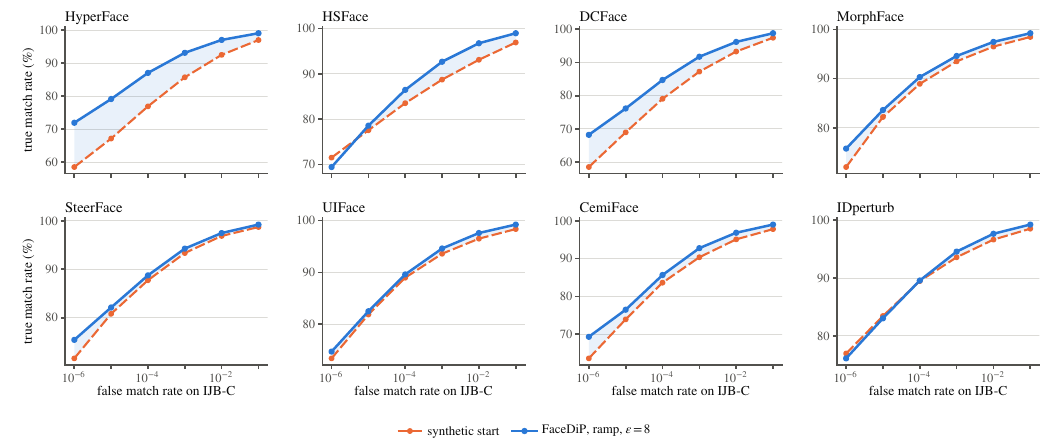}
\caption{\textbf{ROC on IJB-C of the eight starts and of \method} ($16{\times}16$ groups with the ramp to $64{\times}16$, 2M identities, 4 epochs, $\varepsilon{=}8$). True match rate at the six false match rates from $10^{-6}$ to $10^{-1}$, joined by lines, for each synthetic start and for \method from this start.}
\label{fig:s-roc-starts}
\end{figure*}

\begin{table*}[t]
\centering\scriptsize\setlength{\tabcolsep}{2.7pt}\renewcommand{\arraystretch}{0.86}
\caption{\textbf{\method with $16{\times}4$ groups from five synthetic starts on every benchmark} (2M identities, 4 epochs, 33M images processed). Ten-fold accuracy, TMR (\%) at FMR from $10^{-3}$ to $10^{-5}$ on IJB-B and to $10^{-6}$ on IJB-C, and EER (\%). Gray: worse than the pretrained start. Bold: the best private model of each column in the block.}
\label{tab:s-full-k4}
\begin{tabular*}{\textwidth}{@{\extracolsep{\fill}}lrrrrrrrrrrrrrrr@{}}
\toprule
 & \multicolumn{6}{c}{Ten-fold accuracy (\%)} & \multicolumn{4}{c}{IJB-B (\%)} & \multicolumn{5}{c}{IJB-C (\%)} \\
\cmidrule(lr){2-7}\cmidrule(lr){8-11}\cmidrule(l){12-16}
 & LFW & CFP-FP & AgeDB & CPLFW & XQLFW & RFW & $10^{-3}$ & $10^{-4}$ & $10^{-5}$ & EER $\downarrow$ & $10^{-3}$ & $10^{-4}$ & $10^{-5}$ & $10^{-6}$ & EER $\downarrow$ \\
\csname @@input\endcsname table/gen_appe_k4.tex 
\bottomrule
\end{tabular*}
\end{table*}

\begin{figure}[t]
\centering
\includegraphics[width=\linewidth]{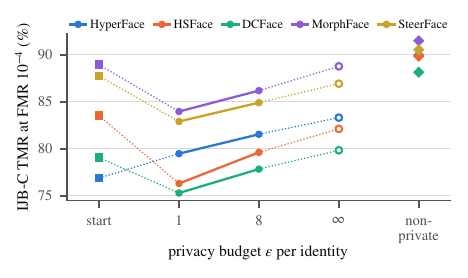}
\caption{\textbf{Privacy budget and accuracy} ($16{\times}4$ groups, 2M identities, 4 epochs). IJB-C TMR at FMR $10^{-4}$ of \method against $\varepsilon$ from five synthetic starts. Squares: the pretrained starts. Filled circles: $\varepsilon{=}1$ and $8$. Open circles: $\varepsilon{=}\infty$ (clipping, no noise). Diamonds: non-private fine-tuning.}
\label{fig:privacy-utility}
\end{figure}

\begin{table*}[t]
\centering\scriptsize\setlength{\tabcolsep}{5pt}\renewcommand{\arraystretch}{0.86}
\caption{\textbf{Standard deviation of the accuracy over the ten folds} (2M identities, 4 epochs). Standard deviation (\%) of the ten-fold accuracy on LFW, CFP-FP, AgeDB, CPLFW, XQLFW and on the four subsets of RFW.}
\label{tab:s-fold-spread}
\begin{tabular}{@{}llrrrrrrrrr@{}}
\toprule
 & & \multicolumn{9}{c}{Standard deviation of the accuracy over the ten folds (\%)} \\
\cmidrule(l){3-11}
 & & & & & & & \multicolumn{4}{c}{RFW} \\
\cmidrule(l){8-11}
Start & Model & LFW & CFP-FP & AgeDB & CPLFW & XQLFW & African & Asian & Caucasian & Indian \\
\midrule
\multicolumn{11}{@{}l}{\textit{Runs with 4 or 8 images per identity from the HyperFace start (2M identities, 4 epochs)}} \\
\titlerule
\multirow{12}{*}{HyperFace~\cite{shahreza2025hyperface}} & Pretrained & 0.52 & 1.90 & 0.92 & 2.15 & 1.48 & 1.86 & 1.25 & 1.76 & 1.30 \\
 & \method, $16{\times}4$, $\varepsilon{=}0.5$ & 0.45 & 1.72 & 1.60 & 2.11 & 1.39 & 1.49 & 1.35 & 1.14 & 1.10 \\
 & \method, $16{\times}4$, $\varepsilon{=}1$ & 0.50 & 1.37 & 1.44 & 2.03 & 1.30 & 1.91 & 1.38 & 1.35 & 1.12 \\
 & \method, $16{\times}4$, $\varepsilon{=}2$ & 0.42 & 1.27 & 1.55 & 2.02 & 1.21 & 1.61 & 1.22 & 1.49 & 1.19 \\
 & \method, $16{\times}4$, $\varepsilon{=}4$ & 0.40 & 1.29 & 2.13 & 2.08 & 1.11 & 1.69 & 1.58 & 1.62 & 1.04 \\
 & \method, $16{\times}4$, $\varepsilon{=}8$, seed 42 & 0.40 & 1.48 & 2.04 & 1.88 & 1.23 & 1.62 & 1.32 & 1.38 & 1.05 \\
 & \method, $16{\times}4$, $\varepsilon{=}8$, seed 43 & 0.43 & 1.16 & 1.95 & 2.07 & 1.38 & 2.03 & 1.70 & 1.34 & 1.00 \\
 & \method, $16{\times}4$, $\varepsilon{=}8$, seed 44 & 0.42 & 1.24 & 1.95 & 2.13 & 1.04 & 1.26 & 1.26 & 1.50 & 1.01 \\
 & \method, $16{\times}4$, $\varepsilon{=}32$ & 0.39 & 1.28 & 1.89 & 2.15 & 1.17 & 1.81 & 1.38 & 1.45 & 0.76 \\
 & \method, $16{\times}8$, $\varepsilon{=}8$ & 0.41 & 1.23 & 1.72 & 1.85 & 1.22 & 1.37 & 1.74 & 1.36 & 1.16 \\
 & \method, $16{\times}4$, $\varepsilon{=}\infty$ & 0.36 & 1.32 & 1.90 & 1.94 & 1.21 & 1.56 & 1.78 & 1.55 & 0.96 \\
 & \method, $16{\times}4$, without clipping and noise & 0.26 & 0.57 & 1.28 & 1.29 & 0.78 & 1.48 & 1.53 & 1.08 & 1.12 \\
\blockrule
\multicolumn{11}{@{}l}{\textit{The ramp at $\varepsilon{=}8$ from the eight starts (2M identities, 4 epochs)}} \\
\titlerule
\multirow{2}{*}{HyperFace~\cite{shahreza2025hyperface}} & Pretrained & 0.52 & 1.90 & 0.92 & 2.15 & 1.48 & 1.86 & 1.25 & 1.76 & 1.30 \\
 & \method, $16{\times}16$, ramp to $64{\times}16$ & 0.44 & 1.13 & 1.58 & 1.79 & 1.61 & 1.40 & 1.33 & 1.23 & 1.25 \\
\startrule
\multirow{2}{*}{HSFace~\cite{wu2025vec2face}} & Pretrained & 0.79 & 1.79 & 1.28 & 1.92 & 1.64 & 1.61 & 1.96 & 0.83 & 1.48 \\
 & \method, $16{\times}16$, ramp to $64{\times}16$ & 0.42 & 1.92 & 1.05 & 1.94 & 1.30 & 1.99 & 1.34 & 1.11 & 1.12 \\
\startrule
\multirow{2}{*}{DCFace~\cite{kim2023dcface}} & Pretrained & 0.60 & 1.18 & 1.80 & 1.62 & 1.39 & 1.22 & 1.00 & 1.76 & 1.07 \\
 & \method, $16{\times}16$, ramp to $64{\times}16$ & 0.40 & 1.43 & 1.71 & 1.82 & 1.10 & 1.57 & 1.44 & 1.01 & 1.54 \\
\startrule
\multirow{2}{*}{MorphFace~\cite{mi2025morphface}} & Pretrained & 0.33 & 1.63 & 1.66 & 2.09 & 1.14 & 2.29 & 1.26 & 0.71 & 0.83 \\
 & \method, $16{\times}16$, ramp to $64{\times}16$ & 0.36 & 1.38 & 1.58 & 1.45 & 1.21 & 1.49 & 1.17 & 0.68 & 1.15 \\
\startrule
\multirow{2}{*}{SteerFace~\cite{mi2026steerface}} & Pretrained & 0.42 & 1.83 & 1.43 & 1.29 & 1.45 & 1.79 & 1.31 & 0.88 & 1.29 \\
 & \method, $16{\times}16$, ramp to $64{\times}16$ & 0.40 & 1.32 & 1.60 & 1.20 & 1.00 & 1.97 & 1.38 & 0.87 & 1.41 \\
\startrule
\multirow{2}{*}{UIFace~\cite{lin2025uiface}} & Pretrained & 0.53 & 1.59 & 1.24 & 1.26 & 1.07 & 1.78 & 1.30 & 0.73 & 1.14 \\
 & \method, $16{\times}16$, ramp to $64{\times}16$ & 0.37 & 1.23 & 1.68 & 1.69 & 1.34 & 1.76 & 1.33 & 0.82 & 0.96 \\
\startrule
\multirow{2}{*}{CemiFace~\cite{sun2024cemiface}} & Pretrained & 0.55 & 1.28 & 1.75 & 2.22 & 0.89 & 1.38 & 1.42 & 1.31 & 0.65 \\
 & \method, $16{\times}16$, ramp to $64{\times}16$ & 0.46 & 1.32 & 1.65 & 1.94 & 1.12 & 1.85 & 1.06 & 0.83 & 0.71 \\
\startrule
\multirow{2}{*}{IDperturb~\cite{boutros2026idperturb}} & Pretrained & 0.40 & 1.90 & 1.26 & 1.59 & 1.58 & 1.83 & 1.59 & 1.21 & 0.97 \\
 & \method, $16{\times}16$, ramp to $64{\times}16$ & 0.36 & 1.29 & 1.42 & 1.55 & 1.19 & 1.66 & 1.10 & 1.00 & 1.26 \\
\bottomrule
\end{tabular}

\end{table*}

\begin{figure*}[!t]
\centering
\includegraphics[width=\textwidth]{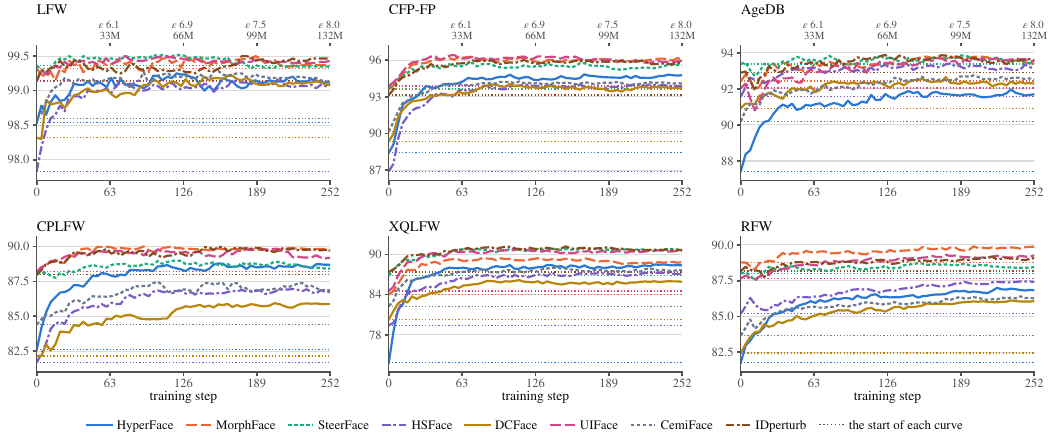}
\caption{\textbf{Ten-fold accuracy along the private stage} ($16{\times}16$ groups with the ramp to $64{\times}16$, 2M identities, 4 epochs, $\varepsilon{=}8$). Ten-fold accuracy (\%) on the six evaluation datasets against the training step from the eight synthetic starts. Top axis: budget spent and images processed at the end of each epoch.}
\label{fig:tracks-tenfold}
\end{figure*}

\begingroup\setlength{\parskip}{0pt}%
\noindent\textbf{Prior methods.} We report every prior method and \method at $\varepsilon{=}8$ from the HyperFace start on every benchmark, with FMRs down to $10^{-6}$ on IJB-C (\cref{tab:s-prior}). IJB-B has 8.0M non-mated comparisons, and we therefore do not report FMR $10^{-6}$ on IJB-B. Every prior method on 2M identities processes at most as many images as the $16{\times}4$ run of \method, except for Logit-DP. Logit-DP draws 2.1M images and processes about 6\% more images than this run, since we count an image once for each pairwise similarity. We add three settings to those of the main paper. We train DP-FedEmb with the server update of the original work, next to the row of the main paper with the server update of \method. Zarei~\etal\ account the privacy loss per image in the original work. We therefore also train this method at $\varepsilon{=}8$ per image on 50k identities. We compare this run with three runs at $\varepsilon{=}8$ per identity on the same identities, among them this method with at most 4 images per identity (\cref{tab:s-prior-50k}). DP-CLIP at batch size 32 and user-wise DP-SGD with sampled centers end above the start at FMR $10^{-4}$ on IJB-C, by 1.33\% and 0.23\%. User-wise DP-SGD with sampled centers stays within 0.5\% of the start in every column. Every other prior method ends below the start at this operating point. The method of Zarei~\etal, Logit-DP and DP-GCL at the temperature of the original work end below 18\% at this operating point. DP-FedEmb ends 4.24\% below the start with the server update of \method and 11.54\% below the start with the server update of the original work. The three prior settings on 50k identities also end below the start at this operating point, whereas \method ends 0.03\% above the start and reduces the EER. The method of Zarei~\etal\ gives a TMR at this operating point that is 1.95\% higher at a budget per image than at a budget per identity. \method is the best private model in every column on 2M identities, except for the TMR at FMR $10^{-6}$ on IJB-C. \method is also the best private model in every column on 50k identities, except for the RFW accuracy.

\noindent\textbf{Synthetic starts with the ramp.} We report the eight synthetic starts and the private models fine-tuned from these starts with the ramp at $\varepsilon{=}8$ on every benchmark (\cref{tab:s-full-k16}). Every run of this table processes 132M images. The ramp exceeds every start at FMR $10^{-4}$ on IJB-C and reduces the EER of every start on IJB-B and IJB-C. The private model exceeds the start in every column from HyperFace, DCFace, MorphFace, UIFace and CemiFace. The values below the start are the LFW accuracy from SteerFace and 5 values of the TMR at FMR $10^{-5}$ or $10^{-6}$ from HSFace and IDperturb.

\noindent\textbf{ROC of the eight starts.} We plot the ROC on IJB-C of each start and of the private model fine-tuned from this start with the ramp (\cref{fig:s-roc-starts}). The ramp is above the start at each of the six FMRs from $10^{-6}$ to $10^{-1}$ from six of the eight starts. From HSFace, the ramp ends 2.08\% below the start at FMR $10^{-6}$. From IDperturb, the ramp ends below the start at FMR $10^{-6}$ and $10^{-5}$, by 0.84\% and 0.40\%.

\noindent\textbf{Privacy budget with $16{\times}4$ groups.} We fine-tune five starts with $16{\times}4$ groups at $\varepsilon{=}1$, $8$ and $\infty$ and without clipping and noise (\cref{tab:s-full-k4}). Every run of this table processes 33M images. The further budgets from the HyperFace start are rows of \cref{tab:s-ablations-design}. The private stage reduces the EER of every start on IJB-B and IJB-C at every budget. The TMR at FMR $10^{-4}$ increases with the budget from every start (\cref{fig:privacy-utility}). This TMR stays below the start at $\varepsilon{=}1$ and $8$ from the four starts that exceed HyperFace at this operating point, and it is within 1.4\% of these four starts without noise. From HSFace and DCFace, the private model at $\varepsilon{=}8$ ends below the start only at FMR $10^{-4}$ and lower. From MorphFace and SteerFace, this model is also below the start in the AgeDB and RFW accuracies and at FMR $10^{-3}$. The ramp exceeds each of these four starts at FMR $10^{-4}$ on IJB-C (\cref{tab:s-full-k16}).

\noindent\textbf{Models without DP.} We report the models of regular training without DP in the last two blocks of \cref{tab:s-prior}. Regular training on WebFace4M is the reference of the main paper. Two models are trained on WebFace42M, an ArcFace model with an IR-100 backbone~\cite{papantoniou2024arc2face} and the SteerFace start after one epoch of regular training. The non-private runs with the sampler and the loss of \method are rows of \cref{tab:s-full-k4} for five starts and of \cref{tab:s-ablations-setting} for a random start. The non-private runs from the five starts reach a TMR between 88.13\% and 91.48\% at FMR $10^{-4}$ on IJB-C, whereas regular training reaches at least 95.26\%. This TMR is 55.21\% from the random start. The SteerFace start after one epoch of regular training has a lower TMR at FMR $10^{-6}$ on IJB-C than this start, 22.73\% against 71.60\%.

\noindent\textbf{Spread over the folds.} We report the standard deviation of the accuracy over the ten folds of every evaluation dataset, for the runs from the HyperFace start and for the eight starts fine-tuned with the ramp (\cref{tab:s-fold-spread}). The standard deviation is at most 2.15\% for every run from the HyperFace start. The gain of the base configuration over the HyperFace start exceeds this standard deviation on LFW, CFP-FP, AgeDB, CPLFW and XQLFW. The gain in the RFW accuracy exceeds the standard deviation on every subset of RFW. The three seeds of the base configuration differ by 0.04\% in the average ten-fold accuracy (\cref{tab:s-seeds}), which is below this standard deviation on every dataset. This standard deviation is at most 0.46\% on LFW and at most 1.99\% on every other dataset for the eight private models fine-tuned with the ramp.

\noindent\textbf{Ten-fold accuracy along the private stage.} The tracks of the main paper show the TMR at the EER operating point and at FMR $10^{-4}$ on IJB-B and IJB-C. \Cref{fig:tracks-tenfold} shows the ten-fold accuracy along the same runs. At step 64, every ten-fold accuracy is within 1.1\% of its final value.
\par\endgroup

\sectiontopfloat{\begin{table*}[t]
\centering\scriptsize\setlength{\tabcolsep}{2.7pt}\renewcommand{\arraystretch}{0.86}
\caption{\textbf{Ablation of DP design choices on every benchmark.} Ten-fold accuracy, TMR (\%) at FMR from $10^{-3}$ to $10^{-5}$ on IJB-B and to $10^{-6}$ on IJB-C, and EER (\%). Gray: worse than the pretrained start of the block.}
\label{tab:s-ablations-design}
\begin{tabular*}{\textwidth}{@{\extracolsep{\fill}}lrrrrrrrrrrrrrrr@{}}
\toprule
 & \multicolumn{6}{c}{Ten-fold accuracy (\%)} & \multicolumn{4}{c}{IJB-B (\%)} & \multicolumn{5}{c}{IJB-C (\%)} \\
\cmidrule(lr){2-7}\cmidrule(lr){8-11}\cmidrule(l){12-16}
 & LFW & CFP-FP & AgeDB & CPLFW & XQLFW & RFW & $10^{-3}$ & $10^{-4}$ & $10^{-5}$ & EER $\downarrow$ & $10^{-3}$ & $10^{-4}$ & $10^{-5}$ & $10^{-6}$ & EER $\downarrow$ \\
\csname @@input\endcsname table/gen_appb_ablations_1.tex 
\bottomrule
\end{tabular*}
\end{table*}
}
\section{Ablation of DP design choices}
\label{sec:s-design}
This section extends the ablations of the DP design choices of the main paper to every benchmark. It also gives the ROC of four models fine-tuned from the HyperFace start and the comparison scores of the base configuration. We also fine-tune three starts with groups of fixed size, with the swap and with the ramp.

\begin{figure}[t]
\centering
\includegraphics[width=0.8\linewidth]{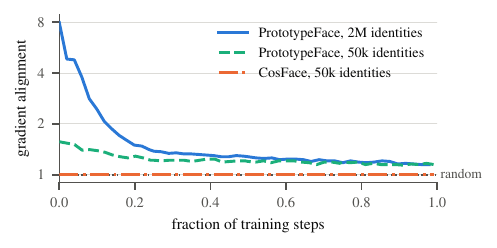}
\caption{\textbf{Gradient alignment of the heads during private fine-tuning} (HyperFace start, 4 epochs, $\varepsilon{=}8$, $16{\times}4$ groups for PrototypeFace, user-wise DP-SGD with $k{=}4$ for the CosFace head). Norm of the sum of the clipped gradients of each logged step divided by $\sqrt{G}$, the value for $G$ independent unit vectors (dotted).}
\label{fig:alignment}
\end{figure}

\begin{table*}[t]
\centering\scriptsize\setlength{\tabcolsep}{2.7pt}\renewcommand{\arraystretch}{0.86}
\caption{\textbf{Group shape and schedule from three synthetic starts on every benchmark} (2M identities, 4 epochs, $\varepsilon{=}8$, 33M images processed with $16{\times}4$ groups and 132M in the other rows). Ten-fold accuracy, TMR (\%) at FMR from $10^{-3}$ to $10^{-5}$ on IJB-B and to $10^{-6}$ on IJB-C, and EER (\%). Gray: worse than the pretrained start. Bold: the best private model of each column in the block.}
\label{tab:s-schedule}
\begin{tabular*}{\textwidth}{@{\extracolsep{\fill}}lrrrrrrrrrrrrrrr@{}}
\toprule
 & \multicolumn{6}{c}{Ten-fold accuracy (\%)} & \multicolumn{4}{c}{IJB-B (\%)} & \multicolumn{5}{c}{IJB-C (\%)} \\
\cmidrule(lr){2-7}\cmidrule(lr){8-11}\cmidrule(l){12-16}
 & LFW & CFP-FP & AgeDB & CPLFW & XQLFW & RFW & $10^{-3}$ & $10^{-4}$ & $10^{-5}$ & EER $\downarrow$ & $10^{-3}$ & $10^{-4}$ & $10^{-5}$ & $10^{-6}$ & EER $\downarrow$ \\
\csname @@input\endcsname table/gen_appe_schedule.tex 
\bottomrule
\end{tabular*}
\end{table*}

\begin{figure*}[t]
\centering
\includegraphics[width=\textwidth]{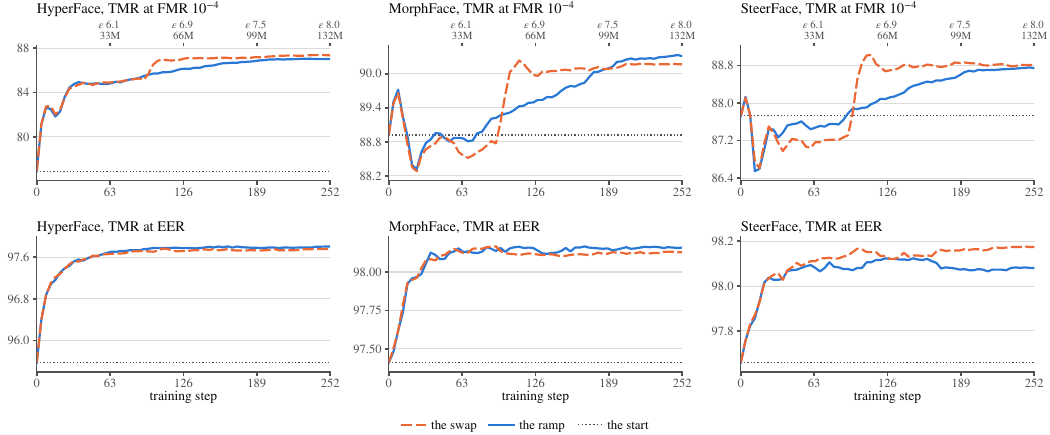}
\caption{\textbf{Swap and ramp along the private stage} ($16{\times}16$ groups growing to $64{\times}16$, 2M identities, 4 epochs, $\varepsilon{=}8$). TMR (\%) at FMR $10^{-4}$ and at the EER operating point ($1-$EER) on IJB-C against the training step from three synthetic starts. Dashed: the swap at step 92. Solid: the ramp over epochs 2 and 3. Top axis: budget spent and images processed at the end of each epoch.}
\label{fig:s-swap-ramp}
\end{figure*}

\begin{figure*}[t]
\centering
\includegraphics[width=\textwidth]{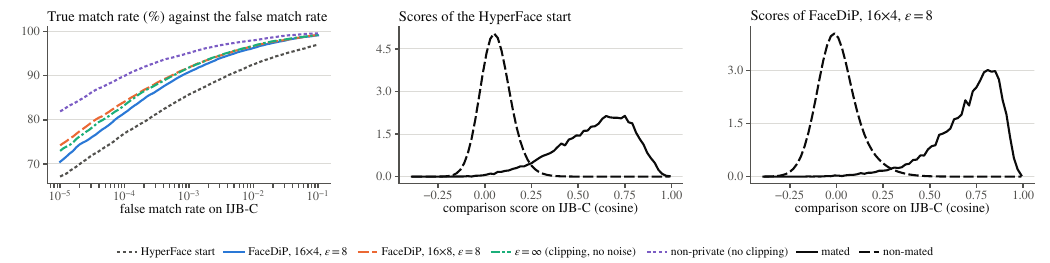}
\caption{\textbf{ROC and comparison scores on IJB-C} (HyperFace start, 2M identities, 4 epochs). True match rate against the false match rate for the start and for four models fine-tuned from this start, with $16{\times}4$ groups unless the legend states $16{\times}8$. Densities of the mated and non-mated comparison scores of the start and of \method with $16{\times}4$ groups at $\varepsilon{=}8$.}
\label{fig:s-roc-scores}
\end{figure*}

\begingroup\setlength{\parskip}{0pt}%
\noindent\textbf{Every benchmark.} We report the ablations of the head, of the group shape and of the privacy budget of the main paper on every benchmark (\cref{tab:s-ablations-design}).

\noindent\textbf{Head.} The three classifier heads trained with noise end below the start in every column (\cref{tab:s-ablations-design}). PrototypeFace has the lowest EER on IJB-B and IJB-C of the seven runs. The CosFace head without noise ends within 0.73\% of the start at FMR $10^{-4}$ on IJB-B and IJB-C. SupCon is less accurate than PrototypeFace in every column at both temperatures, except for the CFP-FP accuracy at $\tau{=}0.1$. We observe that the training accuracy of every classifier head stays at zero along the private stage, since a center receives the gradient of its identity in 4 of the 248 steps in expectation. We also observe that the clipped gradients of the CosFace head align as independent unit vectors at every logged step, whereas the clipped group gradients of PrototypeFace share a direction on 50k and on 2M identities (\cref{fig:alignment}).

\noindent\textbf{Group shape and schedule.} We raise $k$ from 4 to 16 from three starts and let $p$ grow from 16 to 64 after the first epoch, at once at step 92 in the swap and geometrically over epochs 2 and 3 in the ramp (\cref{tab:s-schedule}). The $16{\times}16$ groups give a higher TMR at FMR $10^{-4}$ and a lower EER on IJB-C than the $16{\times}4$ groups from each of these three starts. From MorphFace and SteerFace, the groups of fixed size end below the start at FMR $10^{-4}$, whereas the swap and the ramp exceed the start. From HSFace and DCFace, the $16{\times}4$ groups end below the start at FMR $10^{-4}$, whereas the ramp exceeds the start (\cref{tab:s-full-k4,tab:s-full-k16}). The swap and the ramp end within 0.33\% of each other at FMR $10^{-4}$ on IJB-C. The swap raises this TMR within 16 steps of step 92, whereas the ramp raises this TMR gradually over epochs 2 and 3 (\cref{fig:s-swap-ramp}). The TMR at the EER operating point increases in the first epoch with both schedules, which end within 0.09\% of each other from each of the three starts. Both schedules exceed the fixed $16{\times}16$ groups by 3.25\% to 7.28\% at FMR $10^{-6}$ on IJB-C. The fixed $16{\times}16$ groups have the lowest EER on IJB-C from HyperFace and MorphFace. The $16{\times}16$ groups are also more accurate than the $16{\times}4$ groups at one epoch in every column (\cref{tab:s-ablations-design}). Raising $p$ from 8 to 32 at $k{=}4$ also increases the TMR at FMR $10^{-4}$ on IJB-B and at FMR $10^{-6}$ on IJB-C. The $16{\times}8$ groups are between the $16{\times}4$ and the $16{\times}16$ groups at FMR $10^{-4}$ on IJB-B and IJB-C and in the EER on IJB-C.

\noindent\textbf{Privacy budget.} The TMR at FMR $10^{-4}$ on IJB-C increases and the EER decreases with each larger budget, from HyperFace with $16{\times}4$ groups and from SteerFace with the ramp (\cref{tab:s-ablations-design}). From SteerFace, the private model ends 0.39\% below the start at $\varepsilon{=}1$ and 1.01\% above the start at $\varepsilon{=}8$. From HyperFace, the private model exceeds the start in every column at $\varepsilon{=}8$ and $32$. The TMR at FMR $10^{-5}$ on IJB-B stays below the start at the four smaller budgets. We plot the ROC on IJB-C of the HyperFace start and of four models fine-tuned from this start (\cref{fig:s-roc-scores}). The four models are the base configuration, the $16{\times}8$ groups, the run without noise and the non-private run. Each of the four models is at least 2.1\% above the start at every FMR from $10^{-5}$ to $10^{-1}$. We also plot the densities of the mated and non-mated comparison scores of the start and of the base configuration. The private stage raises the mean mated score from 0.59 to 0.71. The mean non-mated score decreases from 0.06 to 0.01. The difference between the two means therefore increases from 0.53 to 0.70. The non-mated scores have a larger standard deviation after the private stage, 0.11 against 0.08.
\par\endgroup

\sectiontopfloat{\begin{table*}[t]
\centering\scriptsize\setlength{\tabcolsep}{2.7pt}\renewcommand{\arraystretch}{0.86}
\caption{\textbf{Ablation of training settings on every benchmark.} Ten-fold accuracy, TMR (\%) at FMR from $10^{-3}$ to $10^{-5}$ on IJB-B and to $10^{-6}$ on IJB-C, and EER (\%). Gray: worse than the pretrained start of the block.}
\label{tab:s-ablations-setting}
\begin{tabular*}{\textwidth}{@{\extracolsep{\fill}}lrrrrrrrrrrrrrrr@{}}
\toprule
 & \multicolumn{6}{c}{Ten-fold accuracy (\%)} & \multicolumn{4}{c}{IJB-B (\%)} & \multicolumn{5}{c}{IJB-C (\%)} \\
\cmidrule(lr){2-7}\cmidrule(lr){8-11}\cmidrule(l){12-16}
 & LFW & CFP-FP & AgeDB & CPLFW & XQLFW & RFW & $10^{-3}$ & $10^{-4}$ & $10^{-5}$ & EER $\downarrow$ & $10^{-3}$ & $10^{-4}$ & $10^{-5}$ & $10^{-6}$ & EER $\downarrow$ \\
\csname @@input\endcsname table/gen_appb_ablations_2.tex 
\bottomrule
\end{tabular*}
\end{table*}
}
\section{Ablation of training settings}
\label{sec:s-settings}
This section extends the ablations of the training settings of the main paper to every benchmark. It adds the private identities from the SteerFace start, the two ViT backbones, the runs without pretraining and the starts with other normalization layers.

\begin{figure*}[t]
\centering
\includegraphics[width=\textwidth]{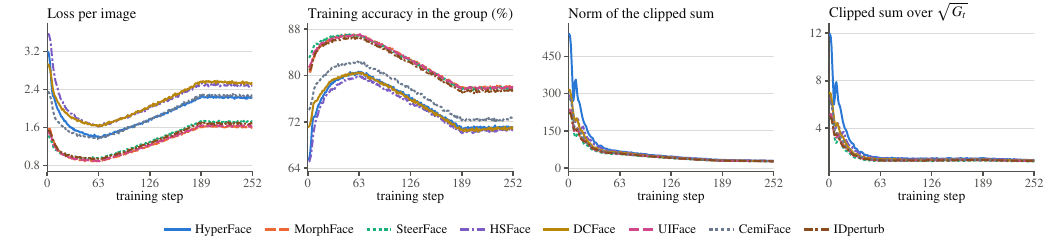}
\caption{\textbf{Loss and clipped sum along the private stage} ($16{\times}16$ groups with the ramp to $64{\times}16$, 2M identities, 4 epochs, $\varepsilon{=}8$). Loss per image, training accuracy in the group, norm of the sum of the clipped group gradients and this norm over $\sqrt{G_t}$ against the training step from eight synthetic starts.}
\label{fig:s-loss-signal}
\end{figure*}

\begin{figure*}[t]
\centering
\includegraphics[width=\textwidth]{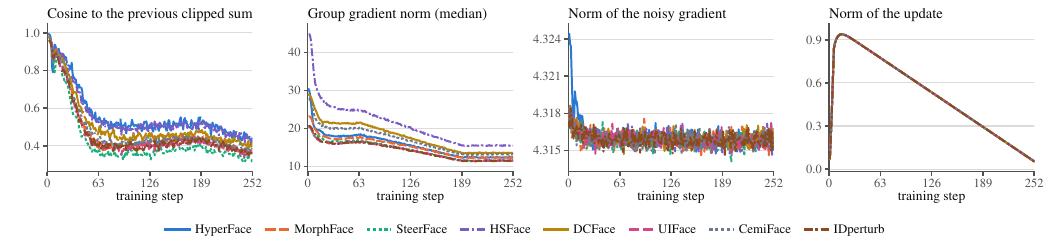}
\caption{\textbf{Gradients along the private stage} ($16{\times}16$ groups with the ramp to $64{\times}16$, 2M identities, 4 epochs, $\varepsilon{=}8$). Cosine between the clipped sums of consecutive steps, median norm of the group gradients before clipping, norm of the noisy gradient and norm of the update against the training step from eight synthetic starts.}
\label{fig:s-gradients}
\end{figure*}

\begin{figure*}[t]
\centering
\includegraphics[width=\textwidth]{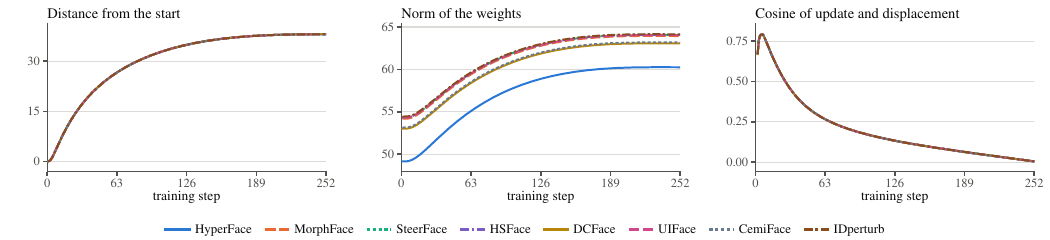}
\caption{\textbf{Weights along the private stage} ($16{\times}16$ groups with the ramp to $64{\times}16$, 2M identities, 4 epochs, $\varepsilon{=}8$). Distance of the weights from the start, norm of the weights and cosine between the update and the displacement from the start against the training step from eight synthetic starts.}
\label{fig:s-weights}
\end{figure*}

\begin{figure*}[t]
\centering
\includegraphics[width=\textwidth]{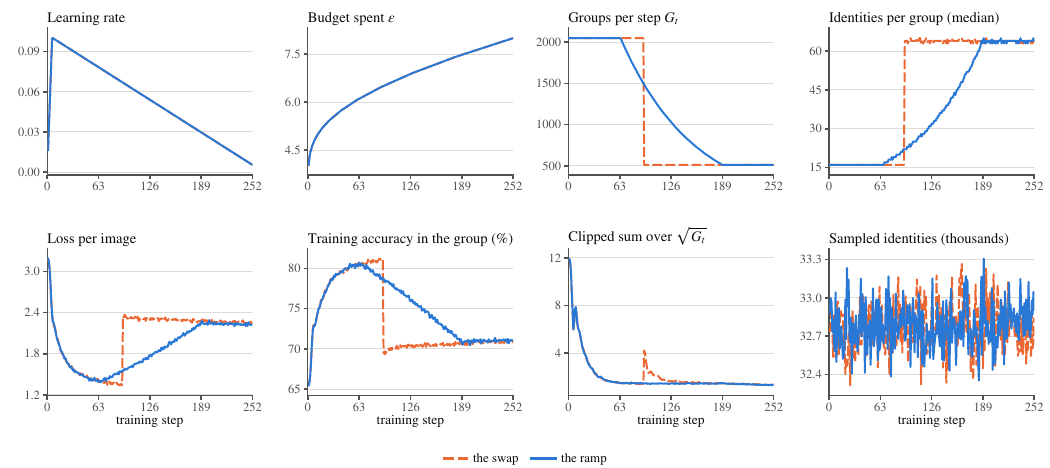}
\caption{\textbf{The ramp and the swap as run} (HyperFace start, $16{\times}16$ groups growing to $64{\times}16$, 2M identities, 4 epochs, $\varepsilon{=}8$). Learning rate, budget spent, number of groups, median number of identities per group, loss per image, training accuracy in the group, norm of the clipped sum over $\sqrt{G_t}$ and sampled identities against the training step. Dashed: the swap at step 92. Solid: the ramp over epochs 2 and 3.}
\label{fig:s-schedule}
\end{figure*}

\begin{figure*}[t]
\centering
\includegraphics[width=\textwidth]{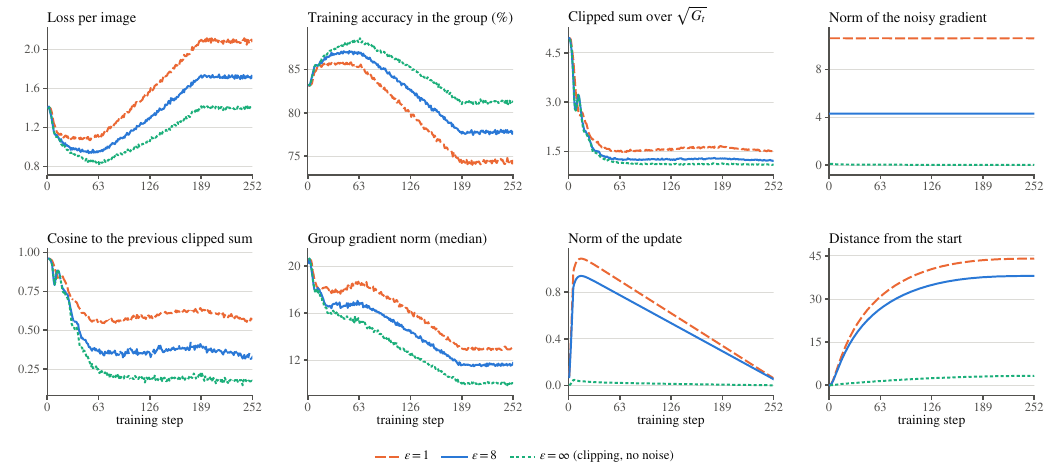}
\caption{\textbf{Loss, gradients and weights at three budgets} (SteerFace start, $16{\times}16$ groups with the ramp to $64{\times}16$, 2M identities, 4 epochs). Loss per image, training accuracy in the group, norm of the clipped sum over $\sqrt{G_t}$, norm of the noisy gradient, cosine between the clipped sums of consecutive steps, median norm of the group gradients before clipping, norm of the update and distance of the weights from the start against the training step at $\varepsilon{=}1$, $8$ and $\infty$.}
\label{fig:s-budget-records}
\end{figure*}

\begin{figure*}[t]
\centering
\includegraphics[width=\textwidth]{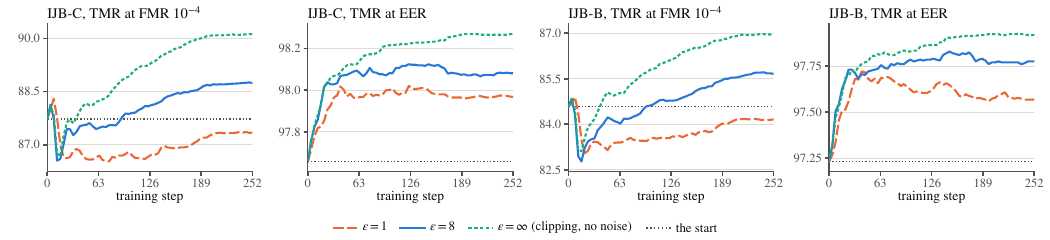}
\caption{\textbf{Accuracy along the private stage at three budgets} (SteerFace start, $16{\times}16$ groups with the ramp to $64{\times}16$, 2M identities, 4 epochs). TMR (\%) at FMR $10^{-4}$ and at the EER operating point ($1-$EER) on IJB-C and IJB-B against the training step at $\varepsilon{=}1$, $8$ and $\infty$. Dotted: the start.}
\label{fig:s-budget-tracks}
\end{figure*}

\begin{figure*}[t]
\centering
\includegraphics[width=\textwidth]{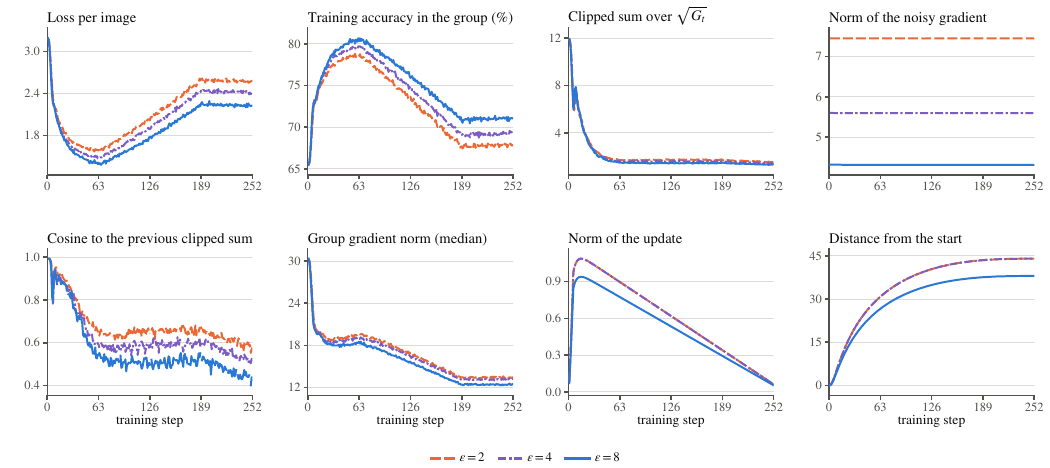}
\caption{\textbf{Loss, gradients and weights at smaller budgets} (HyperFace start, $16{\times}16$ groups with the ramp to $64{\times}16$, 2M identities, 4 epochs). Loss per image, training accuracy in the group, norm of the clipped sum over $\sqrt{G_t}$, norm of the noisy gradient, cosine between the clipped sums of consecutive steps, median norm of the group gradients before clipping, norm of the update and distance of the weights from the start against the training step at $\varepsilon{=}2$, $4$ and $8$.}
\label{fig:s-budget-records-hyper}
\end{figure*}

\begin{figure*}[t]
\centering
\includegraphics[width=\textwidth]{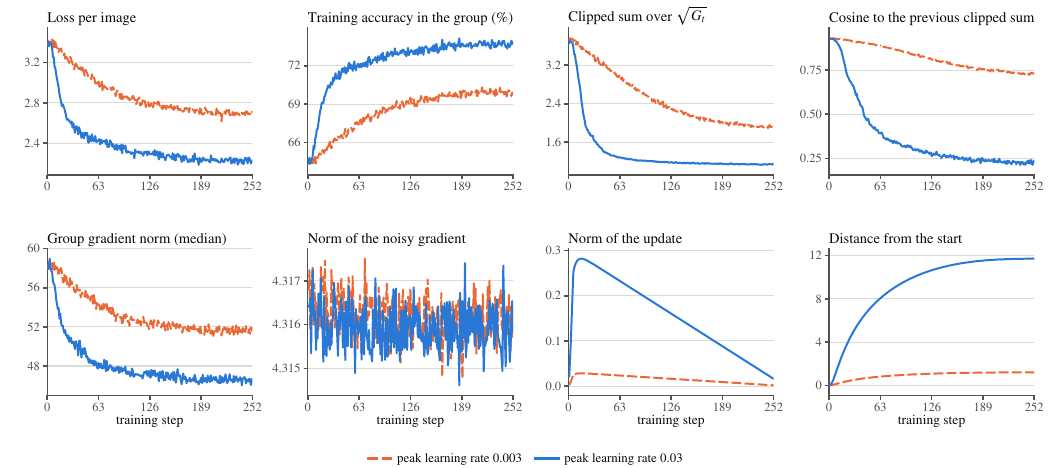}
\caption{\textbf{Loss, gradients and weights at two peak learning rates} (SteerFace start, $16{\times}4$ groups, 2M identities, 4 epochs, $\varepsilon{=}8$). Loss per image, training accuracy in the group, norm of the clipped sum over $\sqrt{G_t}$, norm of the noisy gradient, cosine between the clipped sums of consecutive steps, median norm of the group gradients before clipping, norm of the update and distance of the weights from the start against the training step at peak learning rates of 0.003 and 0.03.}
\label{fig:s-lr-records}
\end{figure*}

\begin{figure*}[t]
\centering
\includegraphics[width=\textwidth]{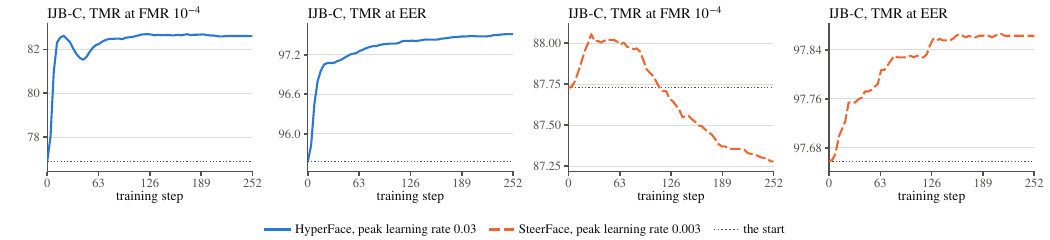}
\caption{\textbf{Accuracy along the private stage with $16{\times}4$ groups} (2M identities, 4 epochs, $\varepsilon{=}8$). TMR (\%) at FMR $10^{-4}$ and at the EER operating point ($1-$EER) on IJB-C against the training step, from the HyperFace start at a peak learning rate of 0.03 and from the SteerFace start at 0.003. Dotted: the start.}
\label{fig:s-base-tracks}
\end{figure*}

\begingroup\setlength{\parskip}{0pt}%
\noindent\textbf{Every benchmark.} We report the ablations of the training settings on every benchmark, together with three sets of runs that the main paper omits: the private identities from the SteerFace start, the two ViT backbones and the runs without pretraining (\cref{tab:s-ablations-setting}).

\noindent\textbf{Private identities.} From HyperFace, the private model exceeds the start in every column at 1M and 2M identities (\cref{tab:s-ablations-setting}). The private model ends below the start in 6 columns at 50k identities and in 3 columns at 200k identities. The run without noise gives nearly the same accuracy for every $N$, between 83.15\% and 83.53\% at FMR $10^{-4}$ on IJB-C. From the SteerFace start, the run without noise also gives nearly the same accuracy for every $N$. The gap between the private model and this run narrows with every larger $N$ in the EER. The TMR at FMR $10^{-4}$ of the $16{\times}4$ groups stays below this start at every $N$.

\noindent\textbf{Epochs.} The TMR at FMR $10^{-4}$ on IJB-C increases and the EER on IJB-B and IJB-C decreases with every doubling of the epochs (\cref{tab:s-ablations-setting}). The run of 2 epochs is below the start at FMR $10^{-5}$ on IJB-B and at FMR $10^{-6}$ on IJB-C.

\noindent\textbf{Trainable parameters.} The private model exceeds the start in every column when we train all layers or only the biases (\cref{tab:s-ablations-setting}). The private model ends below the start at every FMR on IJB-B and IJB-C when we train only the embedding layer, with or without the last stage. Training only the biases gives a higher TMR than training all layers at every FMR on IJB-B and IJB-C.

\noindent\textbf{Peak learning rate.} Each lower rate raises the TMR at FMR $10^{-4}$ on IJB-B and IJB-C from SteerFace with $16{\times}4$ groups (\cref{tab:s-ablations-setting}). The private model with $16{\times}4$ groups exceeds the start at this operating point only at the rate of 0.0003, whereas the ramp exceeds this start at our rate of 0.1. The EER on IJB-C is lowest at a rate of 0.03.

\noindent\textbf{Without pretraining.} To test whether the start is needed, we run the base configuration from a random start (\cref{tab:s-ablations-setting}). We find that pretraining is necessary, since the TMR at FMR $10^{-4}$ on IJB-C is 24.02\% from the random start against 81.54\% from HyperFace. The non-private run from the random start gives 55.21\% at this operating point.

\noindent\textbf{Backbone.} We compare every backbone with its own start (\cref{tab:s-ablations-setting}). The private stage raises the TMR at FMR $10^{-4}$ on IJB-C of all five backbones, by 2.15\% to 2.68\% for the three IResNets and by more than 11\% for the two ViTs.

\noindent\textbf{Normalization layer.} \method replaces batch normalization in the backbone with group normalization. To test whether this replacement reduces the accuracy of the start, we pretrain the IResNet-50 on HyperFace with batch normalization and with layer normalization, which is group normalization with one group (\cref{tab:s-pretrained-starts}). The start with group normalization is the most accurate in every column.
\par\endgroup

\section{Training dynamics of the private stage}
\label{sec:s-dynamics}
This section reports the loss, the gradients and the weights at every step of the private stage. The runs are the eight starts with the ramp, the two schedules of $p$, three budgets from SteerFace and HyperFace and two peak learning rates.

\begingroup\setlength{\parskip}{0pt}%
\noindent\textbf{Recorded quantities.} We record the loss per image and the training accuracy in the group at every step $t$. This accuracy is the share of the images whose own prototype has the highest score among the prototypes of the group. We record the norm of every group gradient $\mathbf{u}_{g,t}$ before clipping and the norm of the clipped sum $\sum_g \mathrm{clip}_C(\mathbf{u}_{g,t})$. We also record the cosine between the clipped sums of steps $t-1$ and $t$, the norm of the noise and the norm of the noisy gradient $\tilde{\mathbf{u}}_t$. We record the norm of the update, the norm of the weights $\theta_t$, the distance $\lVert\theta_t - \theta_0\rVert$ from the start and the cosine between the update and the displacement $\theta_{t-1} - \theta_0$. A clipped gradient has a norm of about $C{=}1$. The clipped sum of $G_t$ groups therefore has a norm of $G_t$ when all clipped gradients share one direction and of about $\sqrt{G_t}$ when their directions are independent. We therefore also report this norm over $\sqrt{G_t}$.

\noindent\textbf{Loss and training accuracy.} We first follow the ramp at $\varepsilon{=}8$ from the eight starts (\cref{fig:s-loss-signal}). From every start, the loss per image decreases and the training accuracy in the group increases over the first epoch. Both reverse over epochs 2 and 3, when $p$ grows from 16 to 64 and each image is scored against four times as many prototypes. The loss at $p{=}64$ is therefore not comparable with the loss at $p{=}16$. The TMR at FMR $10^{-4}$ increases over the same steps despite the higher loss (\mainfig{fig:tracks}).

\noindent\textbf{Clipped sum.} The norm of the clipped sum decreases along the private stage from every start (\cref{fig:s-loss-signal}). This norm is above 220 at the first step and below 31 at the last step. Over $\sqrt{G_t}$, this norm decreases from at least 4.9 at the first step to at most 1.34 at the last step. The group gradients therefore share a direction at the first steps, whereas their directions are close to independent at the last steps. The clipped sums of consecutive steps still share a direction, with a cosine above 0.3 at every recorded step of each of the eight runs (\cref{fig:s-gradients}). The median norm of a group gradient of the ramp before clipping also decreases from every start. This norm is at least 20.2 at the first step and at most 15.6 at the last step.

\noindent\textbf{Noise and updates.} The noise of a step has a norm of about 8{,}840 at $\varepsilon{=}8$, which is between 16 and 323 times the norm of the clipped sum. The noisy gradient therefore has nearly the same norm at every step and from every start, 4.32, which is the norm of the noise over the divisor $G{=}2{,}048$. The norm of the update and the distance of the weights from the start are therefore nearly the same from the eight starts at every step (\cref{fig:s-gradients,fig:s-weights}). The norm of the weights increases by 9.7 to 11.1 over the run from the eight starts. The norm of the update increases until step 15 or 16 and then decreases with the learning rate. The distance from the start is 38.1 at the end of the run. The noise of different steps is independent, whereas the clipped sums share a direction over the steps. Over $T$ steps, independent vectors add up to a norm that grows with $\sqrt{T}$, whereas vectors of one direction add up to a norm that grows with $T$. The share of the clipped sums in the displacement from the start therefore increases with the number of steps. The cosine between the update and the displacement from the start decreases from 0.79 at the end of the warm-up to 0.004 at the last step.

\noindent\textbf{Ramp and swap.} We compare the two schedules of $p$ as run from the HyperFace start (\cref{fig:s-schedule}). The learning rate, the budget spent and the sampling rate are the same for the two schedules, which differ only in the number of groups. The number of groups decreases from 2{,}048 to 512, after step 92 in the swap and over epochs 2 and 3 in the ramp. The median number of identities per group increases from 16 to 64 at the same steps. The loss per image increases from 1.34 to 2.35 in the first step after the swap, since each image is scored against four times as many prototypes. The training accuracy in the group decreases from 81.1\% to 69.4\% in the same step. The norm of the clipped sum over $\sqrt{G_t}$ increases from 1.4 to 4.2 in the same step and then decreases toward the level of the ramp. The clipped gradients of the groups of 64 identities are therefore more aligned than those of the groups of 16 identities at nearly the same weights. The budget spent is 4.04 after the first step, 6.11 after the first epoch and 8 after the last step. The last three epochs therefore add 1.89 to the budget. The cap of 96 identities per group removes 4 identities over the ramp and 8 over the swap.

\noindent\textbf{Privacy budget.} We fine-tune the SteerFace start with the ramp at $\varepsilon{=}1$, $8$ and $\infty$ (\cref{fig:s-budget-records,fig:s-budget-tracks}). The noisy gradient has a norm of 10.6 at $\varepsilon{=}1$. The rescaling to a norm of at most 5 therefore acts at every step of this run and at no step of the other two runs. The weights move by 44.1 from the start at $\varepsilon{=}1$ and by 3.3 without noise. A smaller budget gives a higher loss per image and a lower training accuracy in the group at the end of each epoch. A smaller budget also gives a larger clipped sum over $\sqrt{G_t}$ and a larger cosine between the clipped sums of consecutive steps at the end of each epoch. The median norm of the group gradients is also larger at a smaller budget. The norm of the update at the end of the first epoch is 0.02 without noise and 0.77 at $\varepsilon{=}8$. The TMR at FMR $10^{-4}$ on IJB-C decreases below the start in the first epoch at each of the three budgets. The minimum of this TMR over the run is at most 86.7\%, against 87.73\% for the start. This decrease also occurs without noise and therefore does not come from the noise. By the end of the run, this TMR has increased again at every budget. The model at $\varepsilon{=}1$ ends 0.39\% below the start, whereas the model at $\varepsilon{=}8$ ends 1.01\% above the start. The model without noise ends 2.40\% above the start. The TMR at FMR $10^{-4}$ on IJB-B follows the same course, with a minimum of at most 83.12\% against 84.58\% for the start. The TMR at the EER operating point increases in the first epoch at every budget and changes by at most 0.13\% afterwards.

\noindent\textbf{Smaller budgets from HyperFace.} We also record every step of the runs that fine-tune the HyperFace start with the ramp at $\varepsilon{=}2$, $4$ and $8$ (\cref{fig:s-budget-records-hyper}). The noisy gradient has a norm of 7.45 at $\varepsilon{=}2$ and of 5.60 at $\varepsilon{=}4$. The rescaling to a norm of at most 5 therefore acts at every step of these two runs. The two runs then have the same norm of the update and the same distance from the start, 44.0 at the last step. The distance from the start is 38.1 at $\varepsilon{=}8$, where the rescaling does not act. A smaller budget again gives a higher loss per image and a lower training accuracy in the group at the end of each epoch. The clipped sum over $\sqrt{G_t}$ and the median norm of the group gradients are larger at a smaller budget at the end of each epoch. The cosine between the clipped sums of consecutive steps is also larger at a smaller budget at the end of the first epoch and of the run. The accuracy of the final models of these runs is given in \cref{tab:s-main-config}.

\noindent\textbf{Peak learning rate.} We also record every step of two runs with $16{\times}4$ groups from the SteerFace start at peak learning rates of 0.003 and 0.03 (\cref{fig:s-lr-records}). These two runs repeat the runs of \cref{tab:s-ablations-setting} at these rates and save the model every 4 steps. The noisy gradient has the same norm at both rates. The norm of the update and the distance from the start are therefore nearly proportional to the rate. The distance is 1.2 at the lower rate and 11.7 at the higher rate. The loss decreases more slowly at the lower rate, where the clipped sums of consecutive steps keep a cosine above 0.7 until the last step. The training accuracy in the group ends at 69.9\% at the lower rate and at 73.8\% at the higher rate. The clipped sum over $\sqrt{G_t}$ and the median norm of the group gradients decrease less at the lower rate. We also evaluate the run from SteerFace at 0.003 and a run from HyperFace at 0.03 along the private stage (\cref{fig:s-base-tracks}). The run from HyperFace repeats the base configuration at a peak learning rate of 0.03 in place of 0.1 and is not a row of a table. From SteerFace, the TMR at FMR $10^{-4}$ on IJB-C increases to 88.06\% in the first epoch and then decreases to 87.28\%, below the start. This value is within 0.06\% of the run of \cref{tab:s-ablations-setting}. From HyperFace, this TMR is above the start at every evaluated step. The TMR at the EER operating point increases along the private stage in both runs.
\par\endgroup

\section*{LLM Usage Statement}
In addition to the declarations of the main paper, Claude helped substantially with the formatting and the editing of this document. Claude also prepared the ordering of the tables and audited the precision of the text and the tables.

\end{document}